\documentclass[10pt]{article}
\usepackage{paperlayout}
\usepackage[table]{xcolor}
\usepackage{multirow}
\usepackage{placeins}
\usepackage{titletoc}
\definecolor{randomLossHighlight}{RGB}{218,237,247}
\definecolor{synthBlue}{HTML}{2A78D6}
\definecolor{synthOrange}{HTML}{EB6834}
\definecolor{synthGreen}{HTML}{1BAF7A}
\definecolor{synthPink}{HTML}{E87BA4}
\newsavebox{\findingsboxcontent}
\newenvironment{findingsbox}{%
  \par\medskip\noindent\begingroup
  \setlength{\fboxsep}{8pt}%
  \setlength{\fboxrule}{0.5pt}%
  \begin{lrbox}{\findingsboxcontent}%
  \begin{minipage}{\dimexpr\linewidth-2\fboxsep-2\fboxrule\relax}%
  \setlength{\parindent}{0pt}\ignorespaces
}{%
  \unskip\end{minipage}\end{lrbox}%
  \fcolorbox{synthBlue!40}{randomLossHighlight!35}{\usebox{\findingsboxcontent}}%
  \endgroup\par\medskip
}

\usepackage{amsmath,amsfonts,bm}

\def\eqref#1{equation~\ref{#1}}

\def\1{\bm{1}}

\DeclareMathAlphabet{\mathsfit}{\encodingdefault}{\sfdefault}{m}{sl}
\SetMathAlphabet{\mathsfit}{bold}{\encodingdefault}{\sfdefault}{bx}{n}

\usepackage{hyperref}
\usepackage{url}
\usepackage{graphicx}

\usepackage{booktabs}
\usepackage{tikz}
\usetikzlibrary{arrows.meta,positioning,fit,calc}

\title{Between Randomness and Meaning - Random projections are 
better than Self-Supervised Pretraining more often than you think.}
\author{\name Arina Bazukina, Shirokikh Polina, Georgy Mamarin, Egor Surkov,\\
Andrey Savochkin, Aleksei Shestov, and Egor Shvetsov}
\date{}
\hypersetup{hidelinks}

\begin{document}
\maketitle

\begin{abstract}
We demonstrate that randomly initialized encoders can outperform self-supervised pretrained models across five data domains, spanning vision, language, tabular data, time series, and event sequences. The extent to which self-supervised learning (SSL) improves downstream performance depends on the task, encoder architecture, and pretraining objective. Even when pretraining is beneficial, the gains are often modest. We further investigate what makes random representations competitive, examining the roles of feature dimensionality, task complexity, and architectural design. We find that random features are particularly competitive in classification tasks with few classes. However, their limitations become apparent when prediction requires capturing relationships within or between inputs, as illustrated by grammatical acceptability judgments and natural language inference. We also find that skip connections can substantially improve downstream performance at initialization. Controlled experiments further demonstrate how SSL can reduce the accessibility of task-relevant features and how skip connections can mitigate this effect. Finally, we show that neither SSL loss nor effective rank reliably identifies the best checkpoint for downstream tasks. Taken together, our findings suggest that the search for the best representation should begin at epoch zero.
\end{abstract}

\section{Introduction}
\label{sec:introduction}

Self-supervised learning (SSL) learns a nonlinear projection of the
input without requiring labels for the downstream task. Such a
projection may benefit some tasks while offering no advantage for
others. Morever, it may loose some information initially present in the input signal.  For example, projecting an image into
a lower-dimensional space may discard fine details or a single
embedding may fail to capture all aspects of a word's meaning.
Which information is lost and which is retained depends in part on
the SSL objective, the augmentations, and the encoder
architecture~\citep{lit11,lit13}. From an information-theoretic
perspective, a projection of the input alone can preserve or discard
information about the target, but it cannot create additional
information about it~\citep{tishby2015}. Layer-wise  transformations in a model may therefore reorganize task-relevant
information without increasing its content. However, neither the
SSL objective nor the choice of augmentations guarantees that the
encoder will preserve the information relevant to a particular
downstream task. This complicates checkpoint selection when the
downstream task is unknown or labeled data are unavailable. In an extreme case, a randomly initialized encoder may provide more useful features for a downstream task than a pretrained one. Demonstrating this phenomenon and assessing its extent are the central aims of this work. 

Random projections and randomly initialized encoders have a long
history in machine learning~\citep{gamba1961,mehta2004,wieting2019training}.
The Johnson--Lindenstrauss lemma shows that random projections can
reduce dimensionality while approximately preserving pairwise
distances~\citep{mehta2004,vempala2005}. Random Fourier features
can approximate shift-invariant kernels~\citep{lit07}. In practice,
random features can be competitive in both image
classification~\citep{jarrett2009,lit05} and time-series
classification~\citep{lit08}.

In this work, we investigate
\emph{whether and to what extent self-supervised pretraining
improves upon the representations provided by a randomly
initialized encoder.}  We emphasize that a decline in downstream performance does not necessarily
imply a loss of task-relevant information. Such information may
still be present in the representation but become less accessible
to a particular downstream probe. Since we cannot disentangle
these two effects, we measure \emph{downstream utility} by training
supervised probes on frozen representations and evaluating their
performance on anomalous and non-anomalous objects in classification
and regression tasks. Our interest
in anomalous targets is motivated by previous studies suggesting
that contrastive learning may struggle to capture features
associated with underrepresented samples \citep{jiang2021self}  and may suppress certain predictive
information due to simplicity bias \citep{xue2023which}.
This issue may be particularly relevant to anomaly detection,
where subtle and infrequently observed patterns can be essential
for distinguishing anomalous and non-anomalous objects
\citep{lit50}.

In the absence of downstream labels during SSL pretraining,
it is difficult to determine when task-relevant information
is lost or becomes accessible to a downstream probe.
To address this challenge, recent studies have proposed
label-free checkpoint-selection criteria
\citep{lit20,lit22,lit23}.
We evaluate three such criteria: (1) SSL loss,
(2) effective rank (ERank), and (3) centered effective rank (CER).

To assess the generality of our findings, we conduct experiments
across five main data domains: vision, language, tabular data,
time series, and event sequences. In four of these domains,
excluding language, we pretrain models ourselves to track the
evolution of downstream utility throughout training and evaluate
checkpoint-selection strategies. We additionally evaluate
publicly released pretrained vision and language models to
assess whether our findings extend to established models
trained independently of our experimental setup. A complementary
single-cell analysis tracks classification performance across
pretraining epochs on held-out donors.

\paragraph{Findings and contributions:}
\begin{itemize}
    \setlength{\itemsep}{0pt}
    \setlength{\parsep}{0pt}

    \item \textbf{Cross-domain comparison of pretrained and randomly
    initialized encoders.} We quantify how much pretraining improves
    downstream performance across models and datasets.  We demonstrate that in some settings, SSL yields  little improvement, and in others, randomly initialized encoders
    outperform their pretrained counterparts. 

  \item \textbf{Effective rank and functional target complexity.}
    In controlled regression experiments, we show that the centered
    effective rank of the final hidden layer increases with the
    degree of the polynomial scalar target. Although these
    findings on synthethic taks suggest that effective rank may serve as a proxy for
    target complexity in regression, we find that it is not a
    consistently reliable criterion for checkpoint selection on
    real-world datasets. 

\item \textbf{Role of skip connections in preserving downstream
    utility.} We find that, in regression and forecasting tasks,
    residual encoders generally outperform plain encoders both
    at initialization and after pretraining. However, their stronger
    initial performance often translates into smaller incremental
    gains from SSL. In controlled synthetic experiments, skip
    connections mitigate the decline in probe performance when
    features relevant to the downstream task vary across SSL views.
    A plausible explanation is that the residual stream allows
    the preservation of task-relevant information present in the
    original input.
\end{itemize}

Our experiments also reveal several factors that should be
considered when evaluating the benefits of SSL. First, the
observed benefit of pretraining depends on the checkpoint-selection
strategy. We demosntrate that SSL loss, ERank, and CER do not consistently
select checkpoints that outperform random initialization.
On VisA, selecting checkpoints based on downstream validation
performance substantially reduces the frequency of such losses,
highlighting the importance of model selection in SSL evaluation.

Second, contrary to our initial hypothesis, we find no consistent
evidence that predictive performance declines more severely for
rare or anomalous targets than for common targets. 

Finally, our complementary classification experiments show that
random features can achieve high accuracy even without pretraining,
particularly on tasks with few classes. This observation further
emphasizes the importance of establishing a randomly initialized
baseline when assessing the contribution of SSL.

\emph{Taken together, our findings suggest that the most useful
representation for a downstream task may lie somewhere between
randomness and meaning.}

\paragraph{Paper organization.}
\S\ref{sec:related-work} reviews related work, and \S\ref{sec:methods}
describes the datasets and experimental methods. \S\ref{sec:results}
compares models we pretrain and open-weight models with their randomly
initialized counterparts. It then examines feature dimensionality,
class count, skip connections, and checkpoint selection.
\S\ref{sec:synthetic-results} investigates feature suppression and
the relationship between target complexity and effective rank.
\S\ref{sec:limitations} discusses limitations. Technical details and
extended results, including probing mechanisms
(Appendix~\ref{sec:probing-mechanisms}) and raw and random Fourier feature
comparisons (Appendix~\ref{app:raw-rff-comparison}), are provided in the appendix.

\section{Related Work}
\label{sec:related-work}

\paragraph{Limitations of self-supervised pretraining.}
Although SSL has demonstrated considerable success across a
variety of downstream tasks, the representations it learns are
not universally beneficial. Contrastive methods rely on
augmentations that encourage invariance, potentially suppressing
features relevant to downstream tasks \citep{lit13,lit11}.
A geometric interpretation of this invariance is provided in~\citep{viacheslav2026neural},
the authors hypothesize that, during classification training,
neural networks progressively map intra-class variations into
their null spaces. In contrastive learning, however, variations
suppressed during pretraining may be essential for distinguishing
classes in a downstream task.

Moreover, improvements in the SSL objective do not necessarily
translate into improvements in downstream performance
\citep{lit20,lit21,lit22}. Previous work has also identified
distinct phases of SSL training, where intermediate checkpoints
provide stronger out-of-domain transfer, while further pretraining
primarily benefits in-domain performance \citep{lit06}.
These observations motivate our investigation of whether,
and at which point during training, SSL improves upon the
representations provided by an untrained encoder.

\paragraph{Random features and their theoretical foundations.}
Random Fourier features approximate a shift-invariant kernel by
mapping inputs to a finite-dimensional space in which inner products
approximate kernel values~\citep{lit07}. This allows a linear predictor
to exploit nonlinear similarities between inputs. Related approaches
include random kitchen sinks~\citep{rahimi2008} and kernel methods
based on doubly stochastic gradients~\citep{dai2014}.

What can a linear probe learn from fixed random features?
\citet{dirksen2022separation} show that a sufficiently wide random
two-layer ReLU network can make two sets separated by a positive
distance with high probability. The required
width depends on the geometry and relative arrangement of the sets.
However, they only proved existance of such separator,
 learning one that generalizes from
a limited number of labeled examples is a different problem.
For ridge regression, \citet{rudi2017generalization} show that,
under their assumptions, $O(\sqrt{n}\log n)$ random features suffice
to match the $O(n^{-1/2})$ excess risk bound of kernel ridge
regression with $n$ training examples.

\paragraph{Randomly initialized neural encoders.}
As reviewed by \citet{wieting2019training}, early examples of neural
networks with fixed random weights include multilayer perceptrons
with a randomly initialized first layer that remains fixed during
training~\citep{gamba1961,borsellino1961,baum1988}.
\citet{minsky2017} refer to these models as Gamba perceptrons.
Later work explored training only a subset of a network's
weights~\citep{schmidt1992,pao1994}. Extreme learning machines
follow this principle by fitting output weights to the features
of a fixed random hidden layer~\citep{huang2006}.

In computer vision, \citet{lit05} found that even relatively shallow
convolutional networks with random weights could provide competitive
features. They proposed using performance at random initialization
to compare architectures before training. For time-series
classification, ROCKET extracts features from the responses of
random convolutional kernels and trains a linear classifier on
these features~\citep{lit08}. In our experiments, we compare each
encoder with its pretrained counterpart to isolate the contribution
of SSL. We also compare plain and residual encoders to assess how
skip connections affect both initial performance and gains from SSL.

For sequential data, the use of fixed random recurrent networks
as feature extractors developed into a research area in its own
right. The term \emph{reservoir computing} came to encompass
approaches such as echo state networks (ESNs) and liquid state
machines~\citep{lukosevicius2009reservoir}. In a typical ESN, the
input and recurrent weights are randomly initialized and held
fixed. The resulting hidden states serve as random features that
encode both the current input and its history. Only the linear
readout is trained.

In natural language processing, \citet{frank2006learn,frank2006strong}
investigated whether ESNs could generalize systematically to new
combinations of familiar words. Other studies examined how ESNs
learn grammatical structure~\citep{tong2007,hinaut2012}.
\citet{daubigney2013} used ESNs to learn teaching strategies in
tutoring systems.

For sentence classification, \citet{wieting2019training} found that
random sentence encoders could compete with trained encoders on
several benchmarks. Their random encoders operated on pretrained
word embeddings, so the comparison isolates the contribution of
learning how to combine word representations. In contrast, for
our language baselines, we randomly initialize the entire encoder,
including its token embeddings. Each baseline uses the same
tokenizer and architecture as its pretrained counterpart.
On CLINC150 and BANKING77, we also evaluate a simpler baseline
that averages randomly initialized token embeddings directly,
without passing them through a sequence encoder.

\paragraph{Self-supervised representations for anomalous and rare targets.}
The usefulness of learned representations is particularly relevant
to anomaly detection, where the information needed to identify
anomalous observations may differ from that captured by the
pretraining objective. Previous work has shown that overly
expressive representations can impair anomaly detection
\citep{lit03}, while learned tabular representations may introduce
irrelevant features that reduce the effectiveness of anomaly
detectors \citep{lit01}. Motivated by these observations, we
examine whether SSL affects common and rare targets differently,
extending our analysis beyond anomaly detection to classification,
regression, and forecasting.

\paragraph{Checkpoint selection and representation geometry.}
As SSL loss does not necessarily reflect downstream performance,
several studies have explored the geometry of learned
representations as an alternative basis for model selection.
RankMe uses effective rank \citep{roy2007effective} to evaluate
joint-embedding representations without labels \citep{lit20},
IdEst relies on their intrinsic dimensionality \citep{lit23},
and LiDAR incorporates pseudo-label information into a
discriminant-based measure of representation quality
\citep{lit22}.

While these approaches provide useful insights into representation
geometry, a diverse representation is not necessarily informative
for a particular downstream task. For example, embeddings sampled independently
from a normal distribution may have a high rank but contain no useful task information. Furthermore, the
relationship between spectral measures and downstream performance
has been studied primarily in the context of classification.
We extend this analysis to regression and forecasting, investigate
the relationship between effective rank and the functional
complexity of regression targets, and assess whether spectral
metrics can reliably identify checkpoints that outperform
random features.

\section{Experimental Design, Methods, and Datasets}
\label{sec:methods}
We evaluate several encoder architectures across a range of downstream
tasks. For each architecture, we compare representations produced by
a pretrained encoder with those produced by a randomly initialized
encoder. We keep the encoder weights fixed and train a separate
supervised probe on each set of representations. 

For models we pretrain, we use each encoder's initial weights (epoch
zero) as the baseline and track downstream performance throughout
training. For publicly released models, we compare a single pretrained
checkpoint with random initializations of the same architecture.
Table~\ref{tab:experiment-overview} summarizes both sets of experiments.

\begin{table}[ht]
\centering
\caption{Encoder architectures, downstream datasets, and pretraining
methods by domain. Parentheses give class counts. Each event dataset
also has a binary anomaly detection task.}
\label{tab:experiment-overview}
\small
\setlength{\tabcolsep}{0.011\linewidth}
\renewcommand{\arraystretch}{1.15}
\begin{tabular}{@{}>{\raggedright\arraybackslash}p{0.13\linewidth}
                  >{\raggedright\arraybackslash}p{0.27\linewidth}
                  >{\raggedright\arraybackslash}p{0.27\linewidth}
                  >{\raggedright\arraybackslash}p{0.264\linewidth}@{}}
\toprule
\textbf{Domain} & \textbf{Encoder architecture} &
\textbf{Downstream datasets} & \textbf{Pretraining} \\
\midrule
\rowcolor{black!6}
\multicolumn{4}{c}{\textbf{(a) Models pretrained in this study}} \\
\addlinespace
\textbf{Vision}
& ResNet-18~\citep{lit43}, DeiT-Tiny~\citep{touvron2021deit}
& VisA~\citep{lit50}, six categories (2 each)
& SimCLR~\citep{lit30}, VICReg~\citep{lit31}, masked reconstruction~\citep{lit32} \\
\midrule
\textbf{Event sequences}
& GRU~\citep{cho2014gru}, causal Transformer~\citep{vaswani2017attention}
& 30Music (4)~\citep{turrin2015music},
AGE (4)~\citep{sberbank2020age},
Taobao (4)~\citep{alibabaTaobao}
& Next-event prediction~\citep{kang2018sasrec},
JEPA~\citep{lit33}, SimCLR, CoLES~\citep{lit40} \\
\midrule
\textbf{Tabular}
& \multirow[t]{4}{=}{\raggedright Plain and residual MLPs~\citep{lit43}}
& Superconductivity~\citep{hamidieh2018superconductivity},
C-MAPSS FD001~\citep{saxena2008turbofan}
& \multirow[t]{4}{=}{\raggedright SimCLR, VICReg, denoising
reconstruction~\citep{vincent2010denoising}} \\
\cmidrule(r){1-1}\cmidrule(lr){3-3}
\textbf{Time series} & & UCR001 and UCR150~\citep{lit46} & \\
\midrule
\textbf{Single-cell RNA-seq}
& MLP
& Tabula Sapiens v2 (50)~\citep{tabulasapiens2026},
BMMC (9)~\citep{luecken2021sandbox}
& SimCLR, VICReg, Barlow Twins~\citep{zbontar2021barlow},
masked autoencoding~\citep{lit32} \\
\midrule
\rowcolor{black!6}
\multicolumn{4}{c}{\textbf{(b) Publicly released pretrained models}} \\
\addlinespace
\textbf{Vision}
& ResNet-50~\citep{lit43}
& Same six VisA categories (2 each)
& ImageNet~\citep{deng2009imagenet} with
\href{https://huggingface.co/lightly-ai/simclrv1-imagenet1k-resnet50-1x}{SimCLR}~\citep{lit30},
\href{https://github.com/facebookresearch/vicreg}{VICReg}~\citep{lit31},
and \href{https://github.com/facebookresearch/moco}{MoCo~v2}~\citep{chen2020mocov2}. \\
\midrule
\textbf{Language} &
\href{https://huggingface.co/google-bert/bert-base-uncased}{BERT}~\citep{devlin2019bert},
\href{https://huggingface.co/FacebookAI/roberta-base}{RoBERTa}~\citep{liu2019roberta},
\href{https://huggingface.co/answerdotai/ModernBERT-base}{ModernBERT}~\citep{warner2024modernbert},
\href{https://huggingface.co/distilbert/distilbert-base-uncased}{DistilBERT}~\citep{sanh2019distilbert},
\href{https://huggingface.co/google/electra-small-discriminator}{ELECTRA-small}~\citep{clark2020electra},
\href{https://huggingface.co/microsoft/deberta-v3-base}{DeBERTa-v3-base}~\citep{he2023debertav3},
\href{https://huggingface.co/HuggingFaceTB/SmolLM2-135M}{SmolLM2-135M}~\citep{benallal2025smollm2}
& CLINC150 (150)~\citep{larson2019clinc},
BANKING77 (77)~\citep{casanueva2020banking},
and GLUE~\citep{wang2019glue} tasks SST-2 (2), CoLA (2),
MNLI (3), and STS-B.
& Released checkpoints listed in Table~\ref{tab:frozen-language-checkpoints}. \\
\bottomrule
\end{tabular}
\end{table}

\paragraph{Models pretrained in this study.}
We compare checkpoint-selection strategies across four domains
covering vision, event sequences, tabular data, and time series.
For vision experiments, we use
the official VisA data split~\citep{lit50}. For event sequences,
we adopt the models, datasets, downstream targets, and training and
validation protocols of \citet{surkov2026universalsequenceembeddingmultidomain}.
We report the single-cell classification trajectories separately
from these checkpoint-selection comparisons.
Table~\ref{tab:experiment-overview}a summarizes the datasets,
model architectures, and SSL objectives,
while Appendix~\ref{app:technical-details} provides additional
experimental and implementation details for each domain.

\paragraph{Publicly released pretrained models.}
For vision, we evaluate three ResNet-50 checkpoints pretrained on
ImageNet with different SSL objectives. For language, we evaluate
six BERT-style encoders and one decoder-only Transformer.
We use each released checkpoint without fine-tuning or checkpoint
selection. Table~\ref{tab:experiment-overview}(b) lists all models
and downstream datasets. Appendices~\ref{app:technical-details}
and~\ref{app:frozen-language-models} describe the evaluation protocols
for vision and language, respectively.

\paragraph{Downstream probes and metrics.}
Unless otherwise specified, we evaluate frozen representations
using two supervised probes: a linear model - logistic regression
for classification and Ridge regression for continuous targets
and a nonlinear model - LightGBM~\citep{lit29}.

For vision tasks, we report balanced accuracy and anomaly average
precision (AP). For event sequences, we report macro-F1 and
anomaly ROC-AUC. For regression and forecasting, we report mean
absolute error (MAE) separately for common and rare targets.
For language tasks, we report accuracy, Matthews correlation
coefficient (CoLA), or MAE (STS-B).

\paragraph{Random Fourier features and raw-input baselines.}
To assess the contribution of neural architectures to the
usefulness of random representations, we additionally evaluate
random Fourier features (RFF)~\citep{lit07} on vision, tabular,
and time-series tasks. For tabular data and time series, we
also evaluate raw inputs using the same downstream probes,
motivated by previous findings that SSL representations may
offer limited improvements over raw features~\citep{lit01}.
Implementation details are provided in
Appendix~\ref{app:technical-details}.

\paragraph{Checkpoint-selection strategies.}
We compare six strategies for selecting a checkpoint. The first four
require no downstream labels.
\begin{itemize}
    \setlength{\itemsep}{2pt}
    \setlength{\parsep}{0pt}
    \item \emph{Final} uses the last checkpoint.
    \item \emph{Loss} selects the checkpoint with the lowest SSL loss.
    \item \emph{ERank} selects the checkpoint with the highest effective rank.
    \item \emph{CER} selects the checkpoint with the highest centered effective rank.
    \item \emph{ValBest} selects the checkpoint with the best downstream
    validation performance and reports its test performance.
    \item \emph{Oracle} selects the checkpoint with the best test performance.
    It uses test labels and serves only as a diagnostic reference.
\end{itemize}

We evaluate Final and Loss in all four domains and the other four
strategies on VisA, tabular regression, and time-series forecasting.
For ERank and CER, we consider checkpoints from epoch 10 onward to allow
the spectral metrics to stabilize.

For ValBest and Oracle, we select among saved checkpoints after epoch
zero separately for each run and probe. On VisA, we select separately
for each metric. For regression and forecasting, ValBest minimizes
overall validation MAE and uses the same checkpoint for common and
rare test targets. Neither UCR validation split contains rare targets.
Oracle minimizes test MAE separately for each target group.
We break ties by choosing the earliest checkpoint and average test
gains across seeds after selection.

\paragraph{Counting random wins.}
We average gains within each setting over three runs for vision,
three repetitions for event sequences, and five runs for regression.
For classification scores on a 0--1 scale, we report the absolute
difference $100(S_{\mathrm{SSL}}-S_{\mathrm{random}})$ using the
symbol \%. For regression, \% denotes the relative reduction in MAE.
We count a random win when the mean SSL gain is below $-1\%$.
VisA has 108 settings (six categories, two architectures,
three objectives, and three augmentations). Each regression domain
has 12 settings (two datasets, three objectives, and two augmentations)
with plain encoders. We evaluate five methods on each of three event
datasets.

\paragraph{Effective rank and centered effective rank.}
We compute effective rank~\citep{roy2007effective} on the original
and mean-centered embeddings. Higher values indicate
that the singular-value spectrum is spread across more directions,
potentially useful for classification or regression, and can be
interpreted as representation diversity~\citep{smirnov2026eranklatentspaceimagecomplexity}.
ERank is the exponentiated Shannon entropy of the normalized singular
values of the embedding matrix $Z\in\mathbb{R}^{N\times K}$. Let
$\sigma_1\geq\dots\geq\sigma_{\min(N,K)}\geq0$ be its singular values and
$p_k=(\sigma_k+\varepsilon)/\sum_i(\sigma_i+\varepsilon)$ for a small
numerical constant $\varepsilon$. Then
\begin{equation}
\mathrm{ERank}(Z)=\exp\left(-\sum_k p_k\log p_k\right).
\label{eq:rankme}
\end{equation}
ERank equals $\min(N,K)$ when all singular values are equal and approaches
one when a single direction dominates.  For the centered version (CER), we apply the same formula
to $Z_c=Z-\mathbf{1}\bar z^\top$, where
$\bar z=N^{-1}\sum_{i=1}^{N}z_i$, subtracting the feature mean before the
singular-value decomposition.

\section{Results}
\label{sec:results}

In each of the four domains where we tracked checkpoint selection,
we found settings in which a randomly initialized encoder outperformed
its final SSL checkpoint. How often this happened varied even across
tasks evaluated with the same probe and metric. We also analyzed how
much publicly released vision and language checkpoints improved upon
random initialization. Although pretraining improved performance in
most comparisons, we found cases in both domains where it offered
little or no benefit.

We first examine when random encoders outperform SSL, how checkpoint
selection affects the comparison, and whether the same pattern holds
for open-weight vision and language models (\S\ref{sec:random-vs-ssl}).
We also ask whether rare or anomalous targets are particularly
vulnerable to pretraining. To understand what makes random features
competitive, we examine the roles of feature dimensionality, class
count, and encoder architecture (\S\ref{sec:random-feature-performance}).
Finally, we ask whether SSL loss and effective rank track downstream
performance during training (\S\ref{sec:selection-rank}).
Controlled experiments explore how pretraining affects access to
predictive features and how effective rank varies with target complexity
(\S\ref{sec:synthetic-results}). Appendix~\ref{sec:probing-mechanisms}
examines the role of the downstream probe.

\subsection{When do random encoders outperform SSL?}
\label{sec:random-vs-ssl}

In each of the five main domains---vision, language, tabular data,
time series, and event sequences---we find settings in which randomly
initialized encoders outperform their pretrained counterparts
(Tables~\ref{tab:grouped-main},~\ref{tab:visa-released-linear},
and~\ref{tab:released-text-gains}). This includes open-weight image and
text encoders. We observe this pattern across different
probes and metrics, both in conventional classification and regression
tasks and in tasks involving rare or anomalous targets.

\begin{figure}[ht]
\centering
\includegraphics[width=0.85\linewidth]{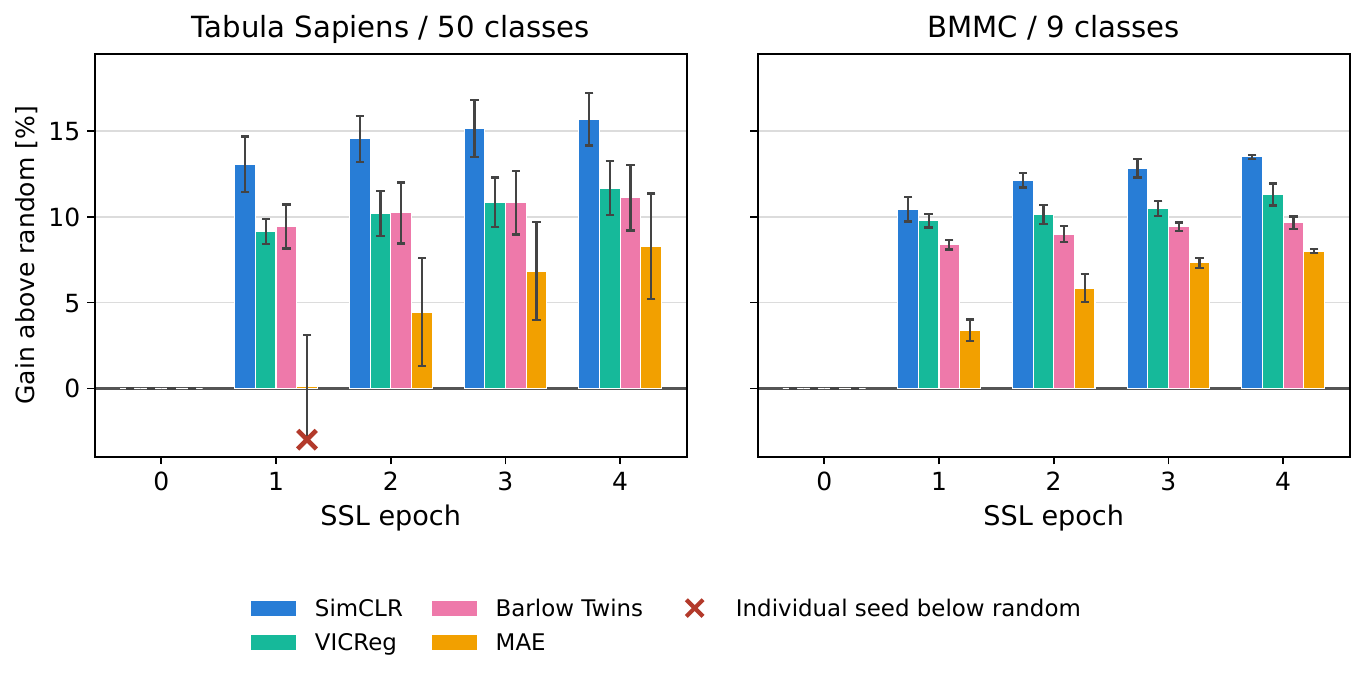}
\caption{Change in test balanced accuracy (\%) from random initialization
at each training epoch on Tabula Sapiens v2 and BMMC. Bars show the
mean across three seeds and whiskers show one sample SD. The red cross
marks the one run in which accuracy fell below its initial value.
See Appendix~\ref{app:cell-classification} for evaluation details.}
\label{fig:polina-epoch-gains}
\end{figure}

Single-cell RNA-seq classification was the only domain in which SSL
consistently outperformed random initialization on average across
seeds. On both datasets, all evaluated SSL objectives improved mean
balanced accuracy, although some gains were below $10\%$
(Figure~\ref{fig:polina-epoch-gains}).

\paragraph{How much does checkpoint selection matter?}
Random encoders generally outperform SSL more often when we select
checkpoints using label-free criteria such as SSL loss or effective
rank than when we use downstream validation labels
(Table~\ref{tab:grouped-main}). Validation labels help us identify
better checkpoints, but they do not guarantee an improvement over
random initialization. Even the checkpoint with the best downstream
test score (Oracle) falls short of random initialization on average
across seeds in some VisA and forecasting settings.

Appendix~\ref{app:expanded-counts}
reports the counts by dataset and encoder, and
Appendix~\ref{app:performance} gives absolute scores and mean gains.

\begin{table}[!tp]
\centering
\caption{Frequency of random features outperforming SSL by checkpoint
selection strategy. A random win requires an advantage of more than
$1\%$ for classification or more than 1\% in relative
MAE for regression. Light blue marks at least one random win.
For regression, ValBest minimizes overall validation MAE.}
\label{tab:grouped-main}
\label{tab:sequential-counts}
\small
\setlength{\tabcolsep}{3pt}
\renewcommand{\arraystretch}{1.10}
\begin{tabular*}{\linewidth}{@{\extracolsep{\fill}}lllrrrrrr@{}}
\toprule
\multicolumn{9}{l}{\textbf{(a) Random wins in vision, tabular regression, and time-series forecasting}} \\
 & & & \multicolumn{4}{c}{Without downstream labels} & \multicolumn{2}{c}{With labels} \\
\cmidrule(lr){4-7}\cmidrule(l){8-9}
Domain & Metric & Probe & Final & Loss & ERank & CER & ValBest & Oracle \\
\midrule
\textbf{VisA} & Balanced accuracy & Linear & \cellcolor{randomLossHighlight} 40/108 & \cellcolor{randomLossHighlight} 42/108 & \cellcolor{randomLossHighlight} 40/108 & \cellcolor{randomLossHighlight} 43/108 & \cellcolor{randomLossHighlight} 17/108 & 0/108 \\
 &  & LightGBM & \cellcolor{randomLossHighlight} 46/108 & \cellcolor{randomLossHighlight} 42/108 & \cellcolor{randomLossHighlight} 46/108 & \cellcolor{randomLossHighlight} 46/108 & \cellcolor{randomLossHighlight} 17/108 & \cellcolor{randomLossHighlight} 1/108 \\
\addlinespace[2pt]
 & Anomaly AP & Linear & \cellcolor{randomLossHighlight} 45/108 & \cellcolor{randomLossHighlight} 37/108 & \cellcolor{randomLossHighlight} 38/108 & \cellcolor{randomLossHighlight} 28/108 & \cellcolor{randomLossHighlight} 23/108 & \cellcolor{randomLossHighlight} 7/108 \\
 &  & LightGBM & \cellcolor{randomLossHighlight} 47/108 & \cellcolor{randomLossHighlight} 44/108 & \cellcolor{randomLossHighlight} 39/108 & \cellcolor{randomLossHighlight} 33/108 & \cellcolor{randomLossHighlight} 23/108 & \cellcolor{randomLossHighlight} 3/108 \\
\midrule
\textbf{Tabular} & MAE (common) & Linear & \cellcolor{randomLossHighlight} 2/12 & \cellcolor{randomLossHighlight} 2/12 & \cellcolor{randomLossHighlight} 2/12 & \cellcolor{randomLossHighlight} 2/12 & 0/12 & 0/12 \\
 &  & LightGBM & \cellcolor{randomLossHighlight} 5/12 & \cellcolor{randomLossHighlight} 5/12 & \cellcolor{randomLossHighlight} 5/12 & \cellcolor{randomLossHighlight} 5/12 & \cellcolor{randomLossHighlight} 1/12 & 0/12 \\
\addlinespace[2pt]
 & MAE (rare) & Linear & \cellcolor{randomLossHighlight} 3/12 & \cellcolor{randomLossHighlight} 3/12 & \cellcolor{randomLossHighlight} 3/12 & \cellcolor{randomLossHighlight} 3/12 & 0/12 & 0/12 \\
 &  & LightGBM & \cellcolor{randomLossHighlight} 4/12 & \cellcolor{randomLossHighlight} 4/12 & \cellcolor{randomLossHighlight} 5/12 & \cellcolor{randomLossHighlight} 5/12 & \cellcolor{randomLossHighlight} 2/12 & 0/12 \\
\midrule
\textbf{Time series} & MAE (common) & Linear & \cellcolor{randomLossHighlight} 8/12 & \cellcolor{randomLossHighlight} 8/12 & \cellcolor{randomLossHighlight} 8/12 & \cellcolor{randomLossHighlight} 8/12 & \cellcolor{randomLossHighlight} 4/12 & \cellcolor{randomLossHighlight} 4/12 \\
 &  & LightGBM & \cellcolor{randomLossHighlight} 8/12 & \cellcolor{randomLossHighlight} 8/12 & \cellcolor{randomLossHighlight} 8/12 & \cellcolor{randomLossHighlight} 8/12 & \cellcolor{randomLossHighlight} 6/12 & \cellcolor{randomLossHighlight} 3/12 \\
\addlinespace[2pt]
 & MAE (rare) & Linear & \cellcolor{randomLossHighlight} 8/12 & \cellcolor{randomLossHighlight} 8/12 & \cellcolor{randomLossHighlight} 9/12 & \cellcolor{randomLossHighlight} 8/12 & \cellcolor{randomLossHighlight} 8/12 & 0/12 \\
 &  & LightGBM & \cellcolor{randomLossHighlight} 6/12 & \cellcolor{randomLossHighlight} 6/12 & \cellcolor{randomLossHighlight} 6/12 & \cellcolor{randomLossHighlight} 6/12 & \cellcolor{randomLossHighlight} 6/12 & 0/12 \\
\bottomrule
\end{tabular*}
\par\medskip
\begin{tabular*}{\linewidth}{@{\extracolsep{\fill}}lcccccccc@{}}
\toprule
\multicolumn{9}{l}{\textbf{(b) Event sequences with LightGBM}} \\
 & \multicolumn{4}{c}{Random wins} & \multicolumn{4}{c}{Ties (within $1\%$)} \\
\cmidrule(lr){2-5}\cmidrule(l){6-9}
 & \multicolumn{2}{c}{Macro-F1} & \multicolumn{2}{c}{ROC-AUC} & \multicolumn{2}{c}{Macro-F1} & \multicolumn{2}{c}{ROC-AUC} \\
\cmidrule(lr){2-3}\cmidrule(lr){4-5}\cmidrule(lr){6-7}\cmidrule(l){8-9}
Dataset & Final & Loss & Final & Loss & Final & Loss & Final & Loss \\
\midrule
30Music & \cellcolor{randomLossHighlight} 2/5 & \cellcolor{randomLossHighlight} 2/5 & \cellcolor{randomLossHighlight} 1/5 & 0/5 & 0/5 & 0/5 & 0/5 & 0/5 \\
AGE & 0/5 & \cellcolor{randomLossHighlight} 1/5 & 0/5 & 0/5 & 1/5 & 0/5 & 0/5 & 1/5 \\
Taobao & \cellcolor{randomLossHighlight} 1/5 & \cellcolor{randomLossHighlight} 1/5 & \cellcolor{randomLossHighlight} 1/5 & \cellcolor{randomLossHighlight} 1/5 & 2/5 & 2/5 & 0/5 & 0/5 \\
\midrule
All sequences & \cellcolor{randomLossHighlight} 3/15 & \cellcolor{randomLossHighlight} 4/15 & \cellcolor{randomLossHighlight} 2/15 & \cellcolor{randomLossHighlight} 1/15 & 3/15 & 2/15 & 0/15 & 1/15 \\
\bottomrule
\end{tabular*}
\end{table}
\begin{findingsbox}
\textbf{Finding.} Randomly initialized encoders outperform their
SSL-pretrained counterparts in a substantial fraction of settings.
On VisA, random features outperform the final SSL checkpoint in
$37$--$44\%$ of settings, depending on the probe and evaluation
metric. In time-series forecasting, this fraction reaches $67\%$.
\end{findingsbox}

\paragraph{How big is the gap?}
Even when SSL outperforms random initialization, the improvement is
often modest. The size of the gain varies across tasks and depends
in part on how well the encoder performs at initialization. We
examine these differences by each domain below.

\begin{figure}[ht]
\centering
\includegraphics[width=0.8\linewidth]{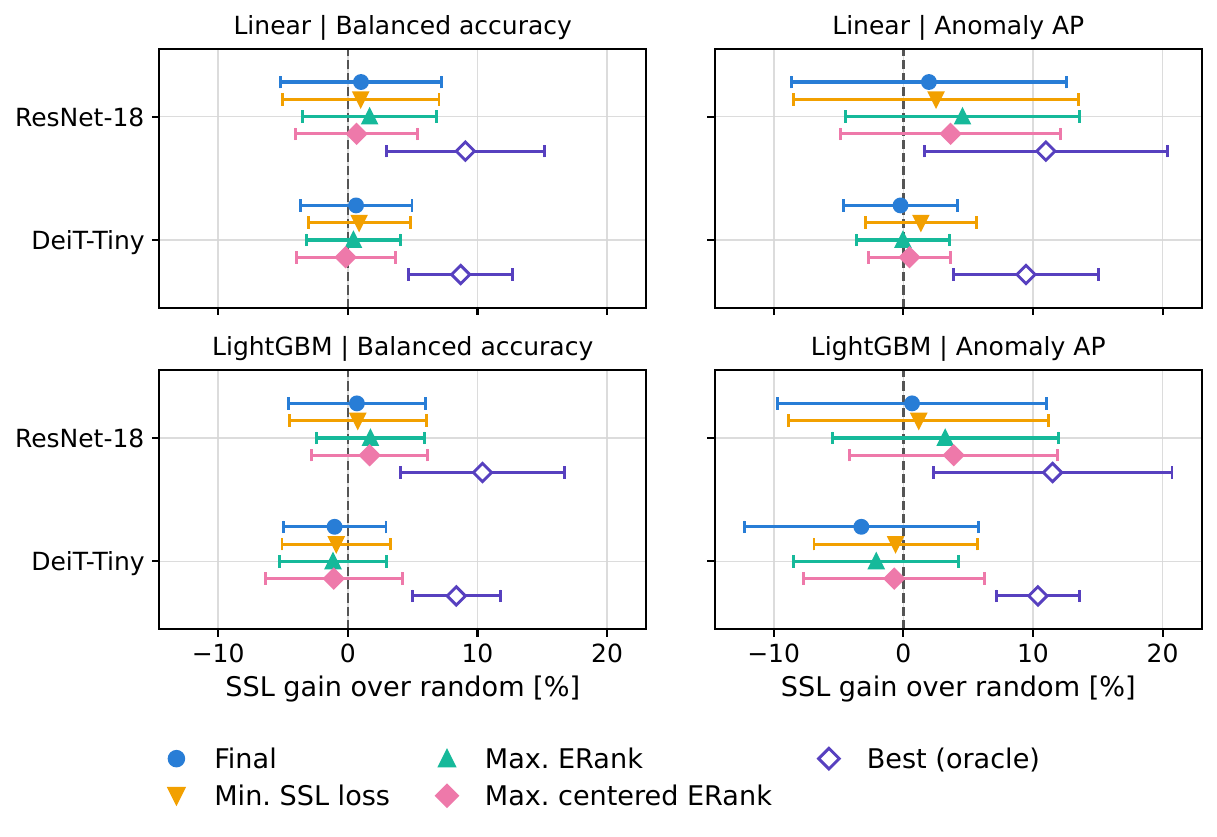}
\caption{SSL gains on vision tasks over random features. Points show mean gains (\%) with SD across six categories after averaging over SSL objectives, augmentations, and seeds. Positive gains favor SSL. Gains by factor are presented in Figure~\ref{fig:factor-vision-heatmap}.}
\label{fig:vision-gains}
\end{figure}

\emph{Vision.}
Figure~\ref{fig:vision-gains} shows how the gains on VisA depend on
checkpoint selection. For the encoders we pretrain, the final
checkpoint performs close to random initialization on average.
Selecting checkpoints by downstream validation performance yields
larger gains for both balanced accuracy and anomaly AP
(Table~\ref{tab:vision-performance}).

\begin{figure}[htbp]
\centering
\includegraphics[width=0.82\linewidth]{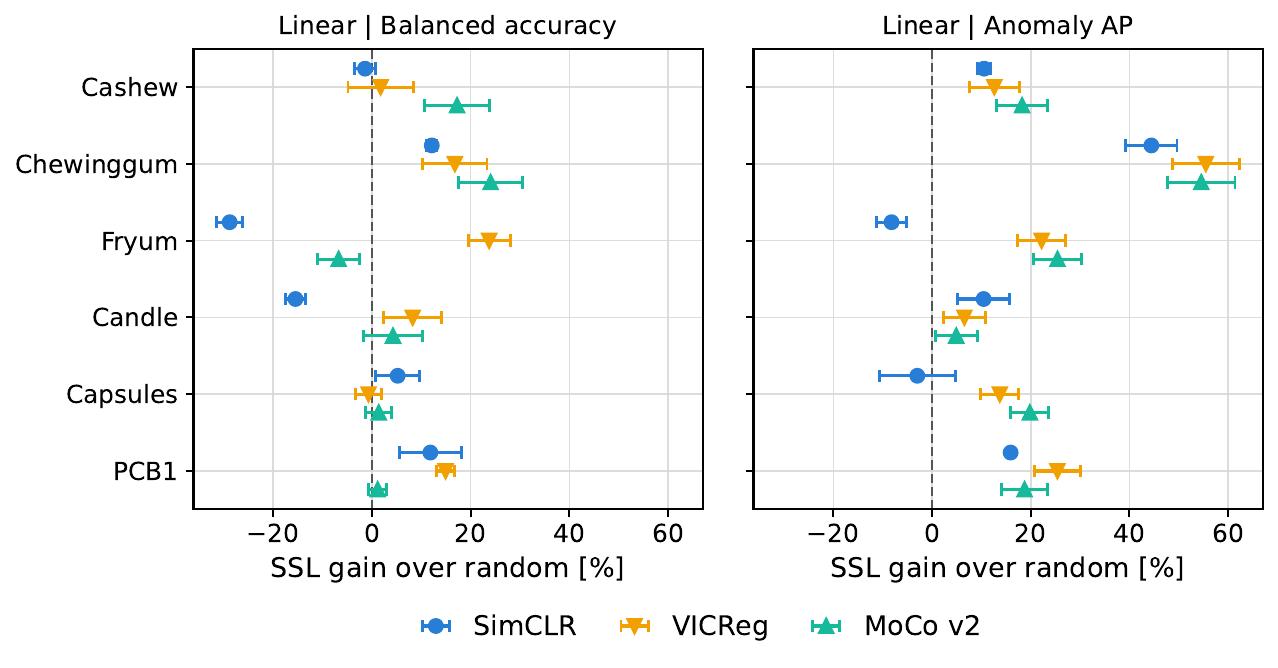}
\caption{Linear-probe gains by VisA category for released ImageNet
checkpoints. Each point compares one frozen ResNet-50 checkpoint
with the mean of three randomly initialized ResNet-50 encoders using
the same preprocessing. Whiskers show one sample standard deviation
across random initializations. Positive gains favor SSL.}
\label{fig:visa-released-linear}
\end{figure}

\label{sec:released-models}
Among the three ImageNet-pretrained ResNet-50 checkpoints, SimCLR
yields the smallest mean gain in anomaly AP and is the only one
to reduce mean balanced accuracy (Table~\ref{tab:visa-released-linear}).
Figure~\ref{fig:visa-released-linear} shows how much the gains vary
across VisA categories. On Chewinggum all three models have substantially larger
 gains compared to other classes, reaching $55.5\%$ with VICReg. Interestingly, on Fryum,
MoCo~v2 improves anomaly AP but reduces balanced accuracy.

\begin{table}[htbp]
\centering
\caption{ImageNet-pretrained ResNet-50 versus random initialization on
VisA. Gains are mean differences (\%) across six
categories. Differences within $1\%$ count as ties. Light blue
marks at least one random win.}
\label{tab:visa-released-linear}
\small\setlength{\tabcolsep}{3pt}
\renewcommand{\arraystretch}{1.10}
\begin{tabular*}{\linewidth}{@{\extracolsep{\fill}}lrrrrrrrr@{}}
\toprule
 & \multicolumn{4}{c}{\textbf{Balanced accuracy}} & \multicolumn{4}{c}{\textbf{Anomaly AP}} \\
\cmidrule(lr){2-5}\cmidrule(l){6-9}
Method & Gain (\%) & Random wins & Ties & SSL wins & Gain (\%) & Random wins & Ties & SSL wins \\
\midrule
SimCLR & $-2.76$ & \cellcolor{randomLossHighlight} 3/6 & 0/6 & 3/6 & $+11.70$ & \cellcolor{randomLossHighlight} 2/6 & 0/6 & 4/6 \\
VICReg & $+10.79$ & 0/6 & 1/6 & 5/6 & $+22.67$ & 0/6 & 0/6 & 6/6 \\
MoCo v2 & $+6.89$ & \cellcolor{randomLossHighlight} 1/6 & 0/6 & 5/6 & $+23.62$ & 0/6 & 0/6 & 6/6 \\
\bottomrule
\end{tabular*}
\end{table}

\begin{figure}[ht]
\centering
\includegraphics[width=0.8\linewidth]{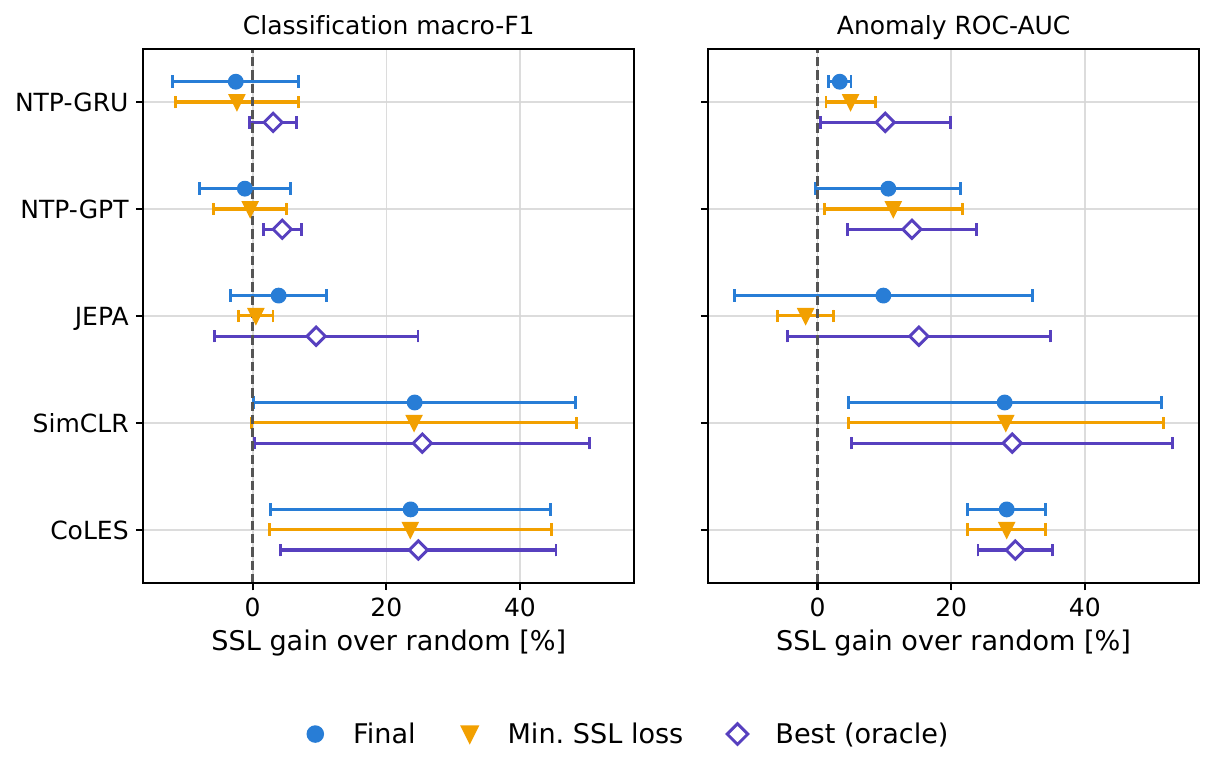}
\caption{SSL gains over random encoder features on event sequences with LightGBM probing. Gains (\%) are averaged across three datasets. Positive gains favor SSL. The oracle uses downstream validation scores.}
\label{fig:sequential-method-gains}
\end{figure}

\emph{Event sequences.}
The contrastive methods SimCLR and CoLES yield the largest mean
gains in both classification and anomaly detection at the final
checkpoint (Figure~\ref{fig:sequential-method-gains}). SimCLR thus
ranks among the strongest methods on event sequences despite its
weaker performance among the released ResNet-50 checkpoints on VisA.

\begin{figure}[ht]
\centering
\includegraphics[width=0.8\linewidth]{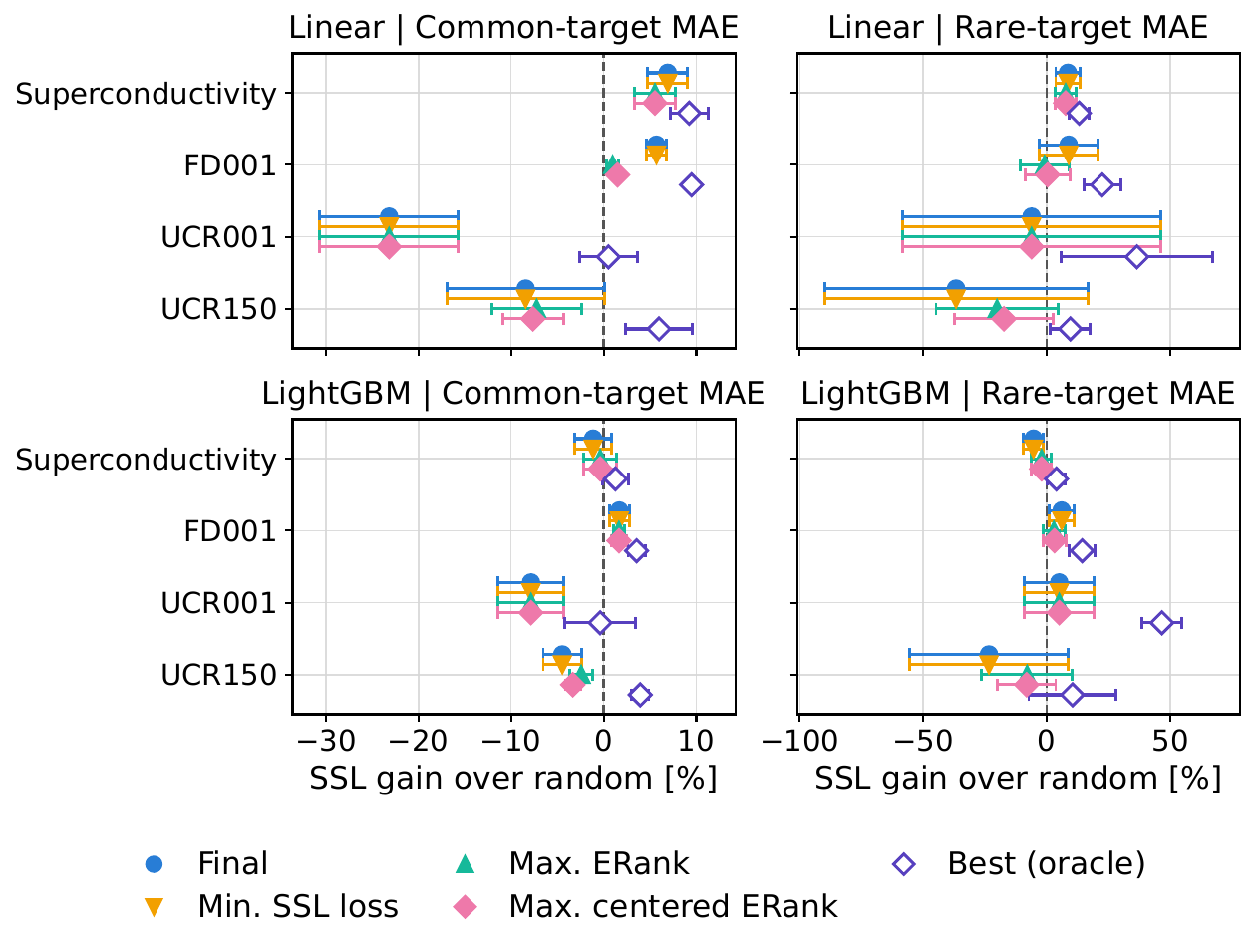}
\caption{SSL gains on regression tasks over random features. Points are mean relative MAE reductions across five seeds and different training objectives and augmentations. Positive gains favor SSL.}
\label{fig:regression-gains}
\end{figure}

\emph{Tabular regression and time-series forecasting.}
Figure~\ref{fig:regression-gains} shows that pretraining generally
reduces prediction errors on FD001. On both forecasting datasets,
however, the final checkpoint increases mean prediction errors
for common targets with both probes.

\emph{Text embeddings.}
\label{sec:language-models}
Pretrained open-weight text encoders yield the smallest mean
gains over random initialization on the two intent classification
datasets, CLINC150 and BANKING77
(Table~\ref{tab:released-text-gains}). Even simple averaging of randomly
initialized token embeddings yields high accuracy on both datasets
(Figures~\ref{fig:random-class-count-clinc150}
and~\ref{fig:random-class-count-banking77}).

\begin{figure}[htbp]
\centering
\includegraphics[width=\linewidth]{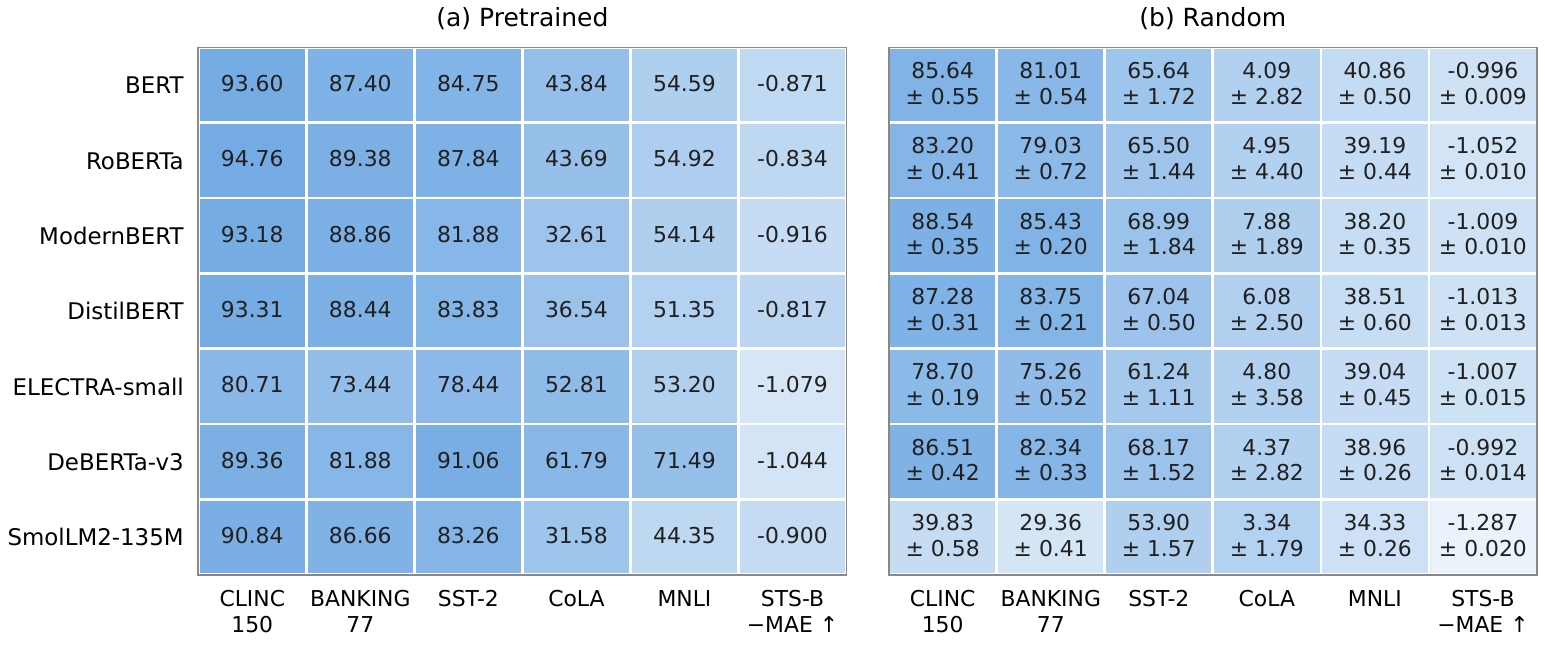}
\caption{Frozen language-model probes with mean-pooled final-layer features.
Released checkpoints are on the left and architecture-matched random encoders
on the right. Cells show accuracy (\%) except for CoLA (MCC $\times100$)
and STS-B ($-\mathrm{MAE}$). Higher is better. Random scores are mean $\pm$
sample SD across five initializations. Colors are comparable within each
metric across both figures, not across metrics.}
\label{fig:language-models-mean}
\end{figure}

\begin{figure}[htbp]
\centering
\includegraphics[width=\linewidth]{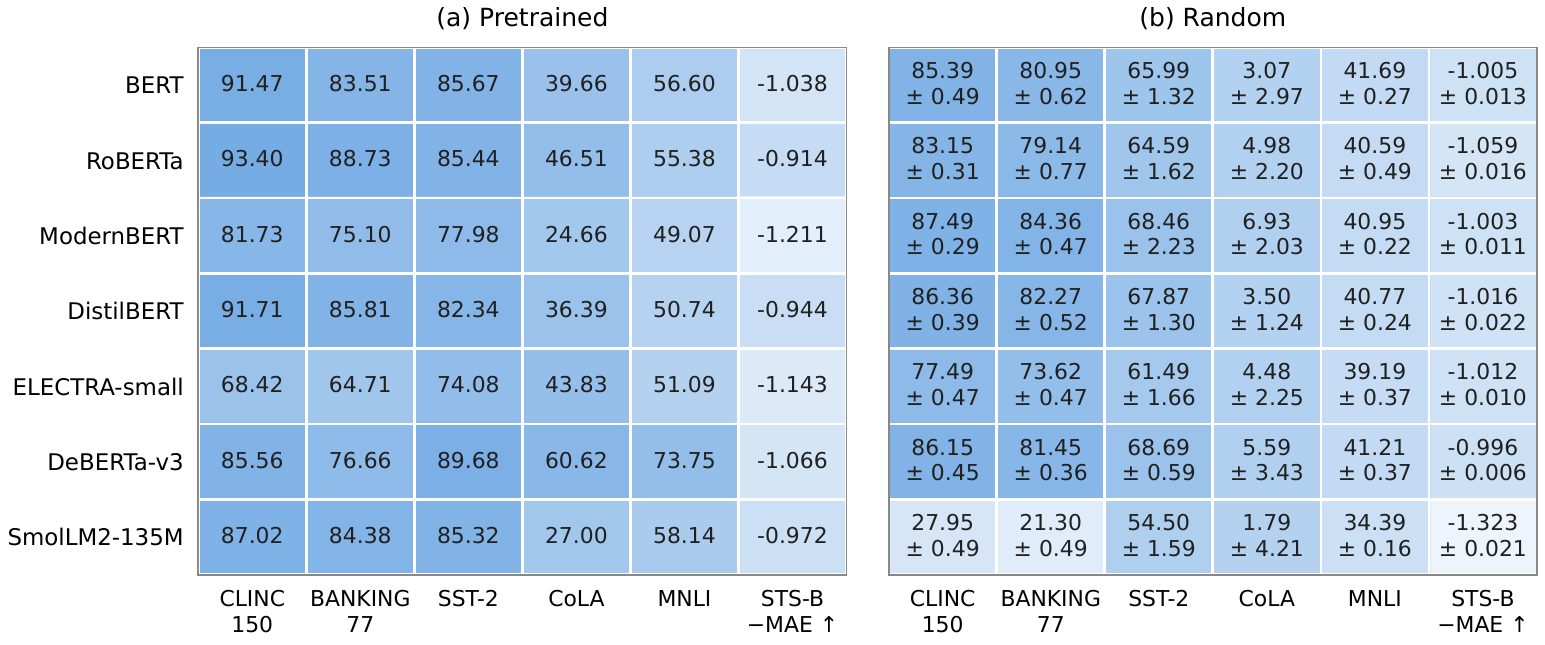}
\caption{Frozen language-model probes using the final-layer special-token
state, or the last content token for SmolLM2. Released and random encoders
use the same extraction rule. Layout, metrics, and color scales match
Figure~\ref{fig:language-models-mean}. Random scores are mean $\pm$ sample SD
across five initializations.}
\label{fig:language-models-special}
\end{figure}

By contrast, random encoders struggle on CoLA and MNLI.
CoLA involves distinguishing linguistically acceptable sentences
from unacceptable ones. In MNLI, the task is to determine whether
the second sentence follows from the first, contradicts it, or
neither. Figures~\ref{fig:language-models-mean}
and~\ref{fig:language-models-special} show that with either pooling
strategy, random encoders achieve a mean Matthews correlation
coefficient close to zero on CoLA and perform only modestly above
uniform chance on MNLI.

\begin{findingsbox}
\textbf{Finding.} Our results suggest that random embeddings may
suffice for classification when individual features
provide strong clues to the class. However, a  probe may struggle when
the task depends on relationships within an input, such as word order
in a sentence, or between inputs, such as whether one sentence
contradicts another.
\end{findingsbox}

Interestingly, our results also show that pretrained models perform
better on average with mean pooling than with the special or last
token on every task except MNLI.

\begin{table}[htbp]
\centering
\caption{Mean gains over random initialization across seven language
models and counts of random wins. Each model contributes equally.
We average differences over five random initializations, using relative
MAE reduction for STS-B. A random win requires a gain below $-1$ in
the displayed units. Light blue marks at least one random win.}
\label{tab:released-text-gains}
\small\setlength{\tabcolsep}{4pt}
\renewcommand{\arraystretch}{1.10}
\begin{tabular*}{\linewidth}{@{\extracolsep{\fill}}llrrrr@{}}
\toprule
 & & \multicolumn{2}{c}{\textbf{Mean pooling}} & \multicolumn{2}{c}{\textbf{Special or last token}} \\
\cmidrule(lr){3-4}\cmidrule(l){5-6}
Dataset & Metric & Gain & Random wins & Gain & Random wins \\
\midrule
CLINC150 & Accuracy (\%) & $+12.30$ & 0/7 & $+9.33$ & \cellcolor{randomLossHighlight} 2/7 \\
BANKING77 & Accuracy (\%) & $+11.41$ & \cellcolor{randomLossHighlight} 1/7 & $+7.97$ & \cellcolor{randomLossHighlight} 3/7 \\
SST-2 & Accuracy (\%) & $+20.08$ & 0/7 & $+18.42$ & 0/7 \\
MNLI & Accuracy (\%) & $+16.42$ & 0/7 & $+16.57$ & 0/7 \\
CoLA & MCC $\times 100$ & $+38.19$ & 0/7 & $+35.47$ & 0/7 \\
STS-B & MAE reduction (\%) & $+11.37$ & \cellcolor{randomLossHighlight} 2/7 & $+0.48$ & \cellcolor{randomLossHighlight} 4/7 \\
\bottomrule
\end{tabular*}
\end{table}

\emph{Single-cell RNA-seq.}
Figure~\ref{fig:polina-epoch-gains} shows that all four SSL objectives
improve mean balanced accuracy on both datasets. SimCLR yields the
largest gain, reaching $15.68\%$ on Tabula Sapiens. However,  one run on
this dataset, with masked autoencoding falls below the random baseline
after the first epoch but recovers during in later training.

\FloatBarrier

\paragraph{Are rare and anomalous targets more vulnerable?}
Do the cases in which SSL hurts performance disproportionately
involve rare or anomalous targets? In regression and forecasting,
we can compare MAE directly between target groups. For example,
with a linear probe on UCR001, the final checkpoint increases MAE
more for common targets than for rare ones. On UCR150, the pattern
reverses (Table~\ref{tab:regression-performance}).

For vision and event sequences, we compare overall classification
metrics with anomaly detection metrics. As the Fryum example
illustrates, the two can move in opposite directions. Across settings,
we find no consistent tendency for pretraining to hurt anomaly detection
more often than classification (Table~\ref{tab:grouped-main} and
Figures~\ref{fig:vision-gains} and~\ref{fig:sequential-method-gains}).

\begin{findingsbox}
\textbf{Finding.} Contrary to our initial hypothesis, we find no
consistent evidence that SSL pretraining degrades downstream
performance more severely for rare or anomalous targets than for
common targets.
\end{findingsbox}

\begin{figure}[ht!]
\centering
\includegraphics[width=0.8\linewidth]{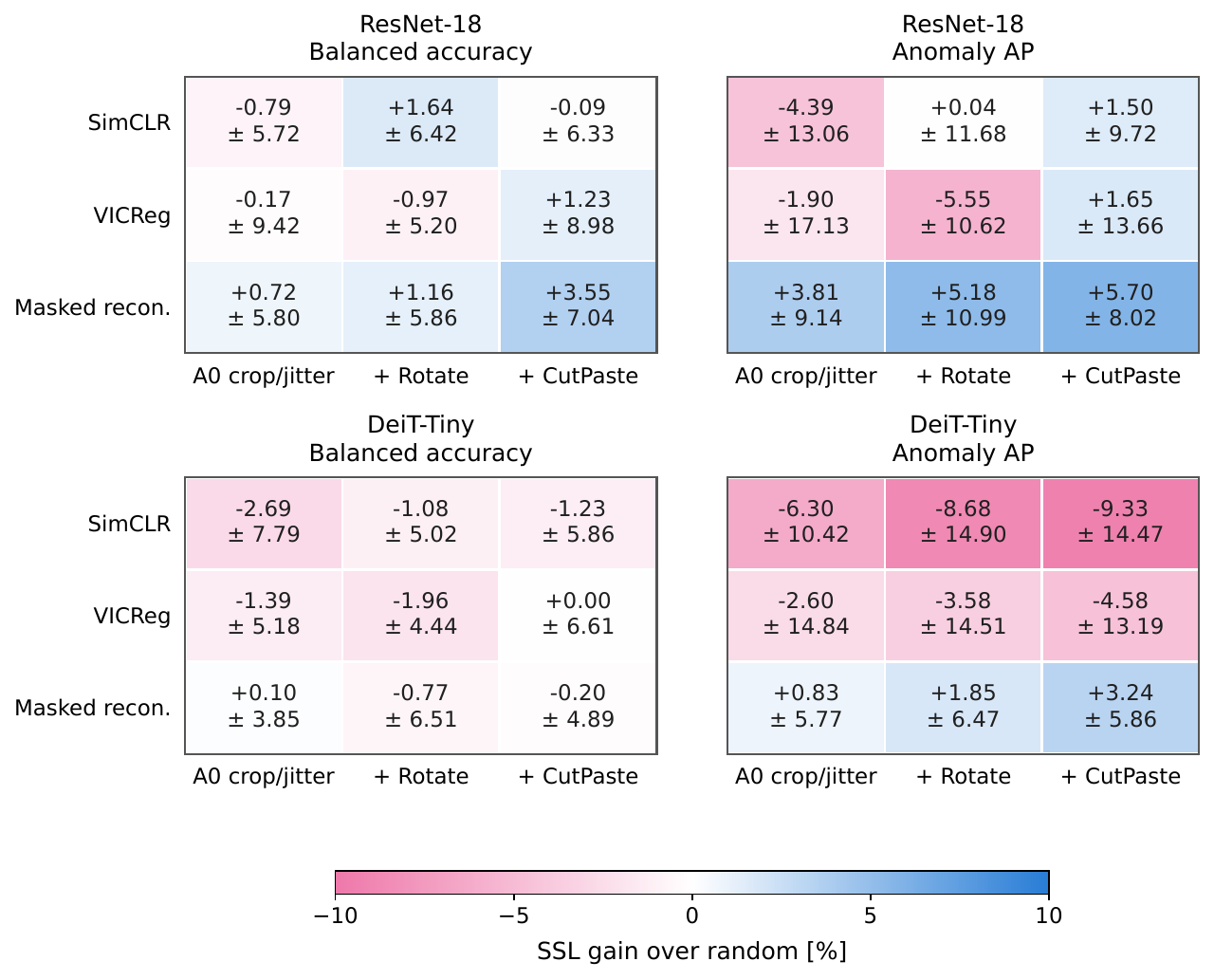}
\caption{Final-versus-random checkpoint gains on VisA. Each cell reports mean gain and SD across six categories. Blue indicates improvement over random features and pink indicates deterioration. Results use LightGBM probing.}
\label{fig:factor-vision-heatmap}
\end{figure}

\begin{figure}[th!]
\centering
\includegraphics[width=0.8\linewidth]{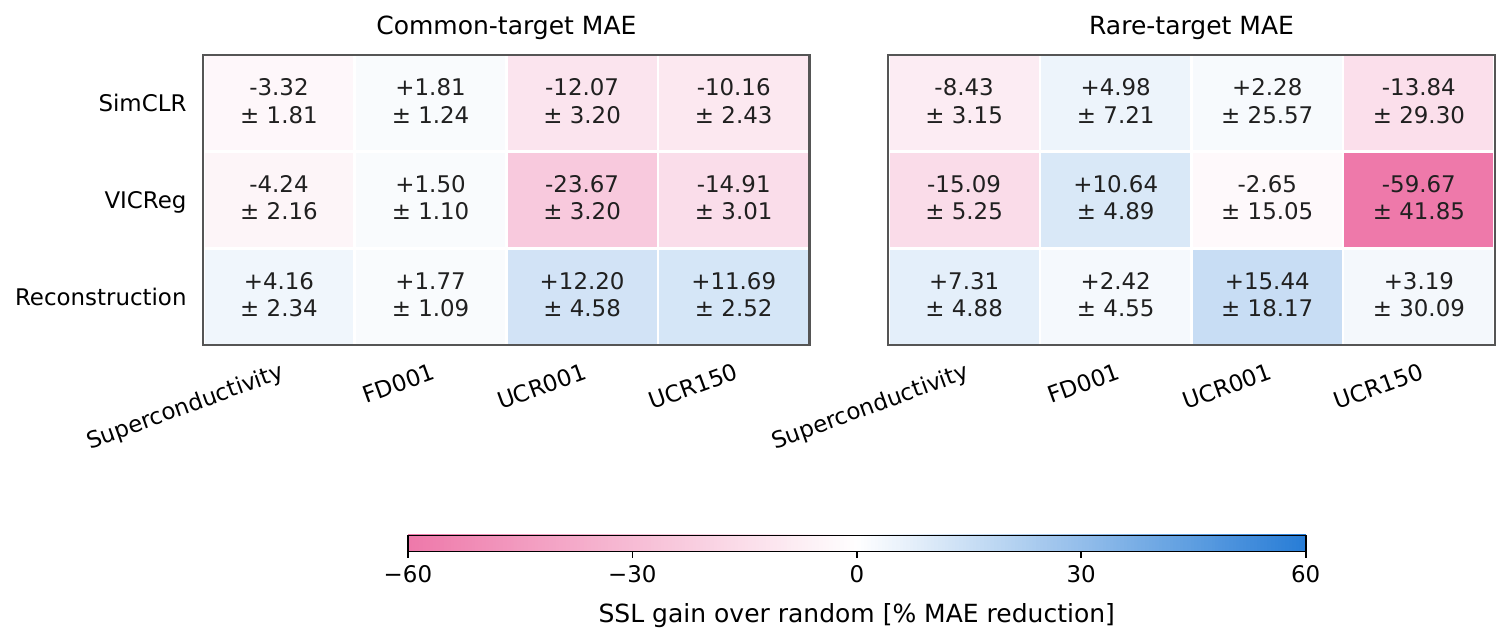}
\caption{Final-versus-random gains for tabular regression and time-series forecasting. Each cell reports mean gain and SD across five paired seeds and two augmentations. Positive values favor SSL. Results use LightGBM probing.}
\label{fig:factor-regression-heatmap}
\end{figure}

\begin{figure}[th!]
\centering
\includegraphics[width=0.8\linewidth]{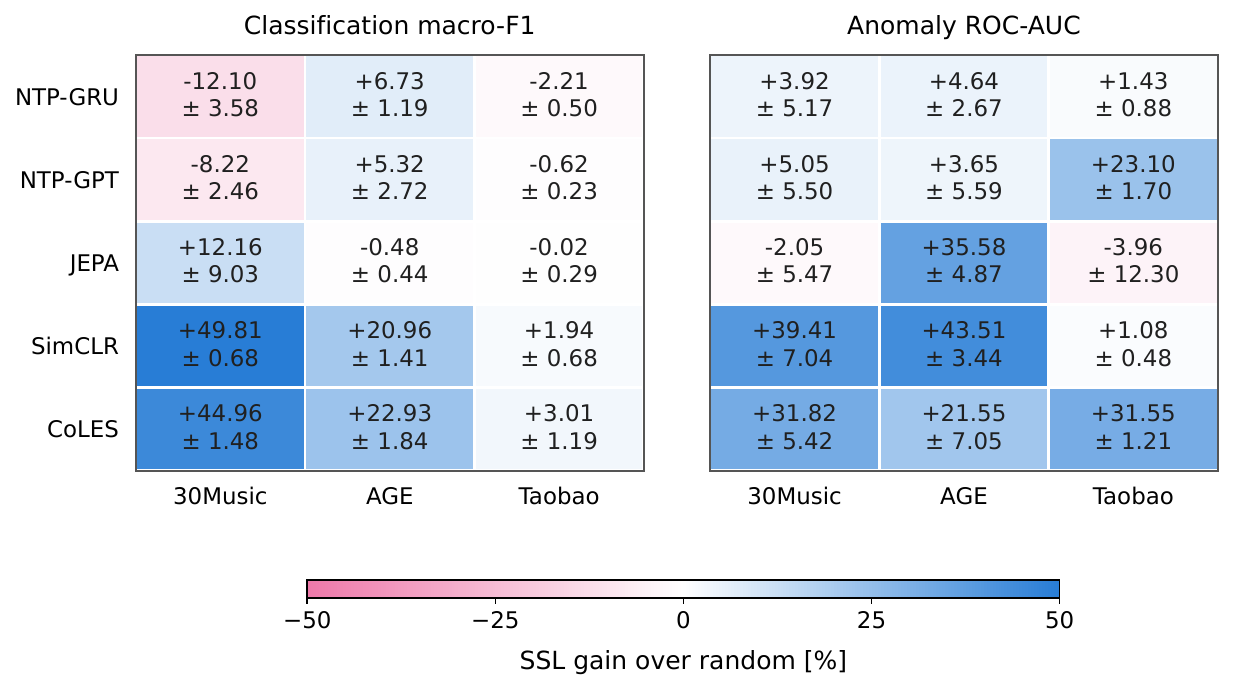}
\caption{Final-versus-random gains for event sequences. Each cell reports mean gain and SD across three repetitions. Blue favors SSL. Results use LightGBM probing.}
\label{fig:factor-sequences-heatmap}
\end{figure}

\paragraph{Dependence on SSL objective, augmentation, and backbone.}
\label{sec:ablations}
\label{sec:configuration}
Figures~\ref{fig:factor-vision-heatmap},~\ref{fig:factor-regression-heatmap},
and~\ref{fig:factor-sequences-heatmap} show final-versus-random gains
by objective, augmentation, and encoder. On VisA, the effect of
augmentation depends on the objective, encoder, and metric.
CoLES, NTP-GRU, and SimCLR use the same RNN-based backbone but different
pretraining objectives, while JEPA and NTP-GPT use Transformer-based backbones.
Next-event prediction provides the smallest gains over random features in these results.

\FloatBarrier

\subsection{How do encoder design, feature dimensionality, and class count affect performance?}
\label{sec:random-feature-performance}

The results of the previous section show that SSL pretraining
often yields only modest improvements over randomly initialized
encoders. In this section, we investigate whether the performance
of random encoders can be improved to narrow or even close this
gap. To this end, we examine how feature dimensionality, the
number of classes, and the presence of skip connections affect
downstream performance. Alongside random neural encoders, we
evaluate simpler random and statistical baselines, including
random Fourier features (RFF), averaged random token embeddings,
and TF--IDF.
\begin{figure*}[htbp]
\centering
\includegraphics[width=\textwidth]{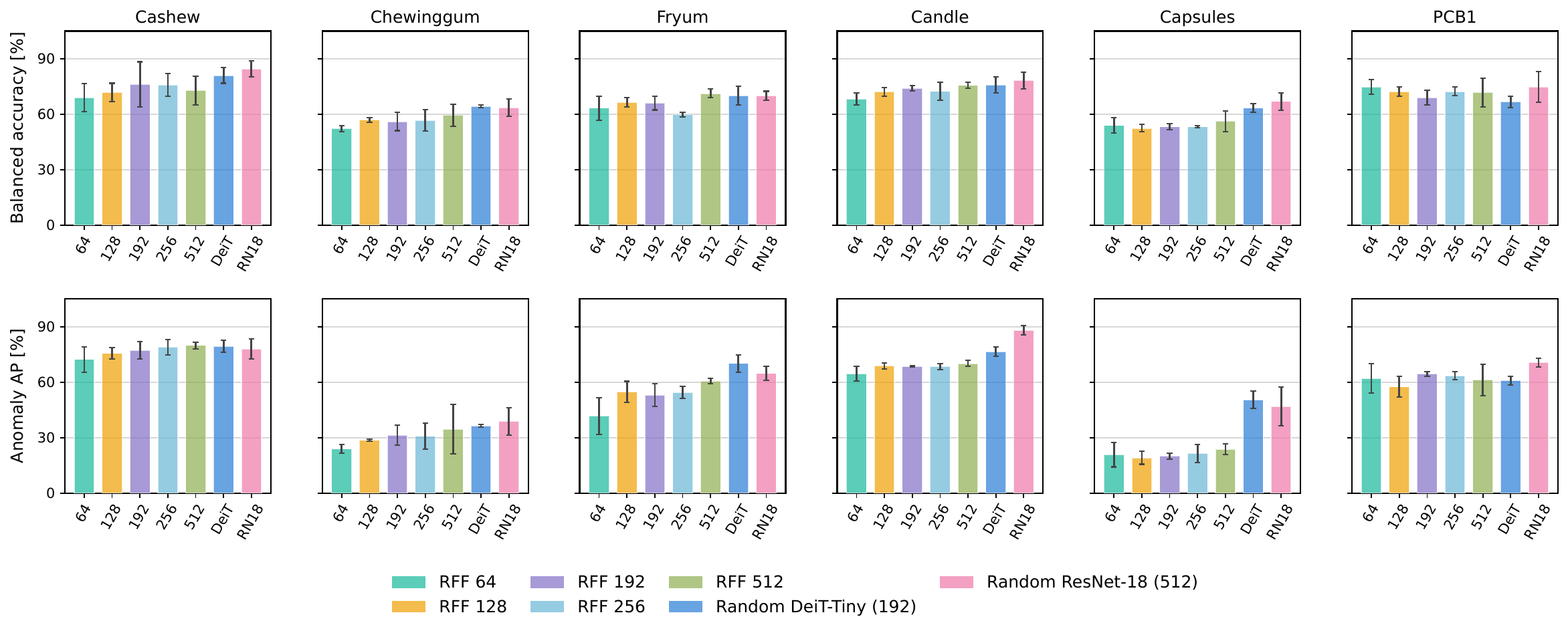}
\caption{Test performance of logistic regression on six VisA categories.
The first five bars in each panel show random Fourier features (RFF).
The last two show randomly initialized DeiT-Tiny (192 features) and
ResNet-18 (512 features). Bars show means and error bars show one
sample standard deviation across three seeds.}
\label{fig:vision-random-bars-linear}
\end{figure*}
\subsubsection{Feature dimensionality}
\label{sec:feature-dimensionality}

Higher dimensionality can itself help explain why random features
are useful. As \citet{cover1965geometrical} showed, a nonlinear
mapping into a higher-dimensional space can make a classification
problem more likely to be linearly separable, provided that the
patterns are sufficiently sparse in that space.

We examine how the number of random Fourier features
(RFF)~\citep{lit07} affects the performance of a logistic regression
probe on six VisA categories. We vary the number of features from
64 to 512. Within each seed, we use the first $d$ projections from
the same random draw for each dimension $d$. We select the kernel
bandwidth and probe hyperparameters on the validation set separately
for each dimension.

As Figure~\ref{fig:vision-random-bars-linear} shows, balanced accuracy
and anomaly AP generally improve as the number of random Fourier
features increases across all VisA categories except PCB1.
Appendix~\ref{app:raw-rff-comparison} reports the corresponding
results with LightGBM probes.

\FloatBarrier
\begin{figure*}[ht]
\centering
\includegraphics[width=\textwidth,height=0.20\textheight,keepaspectratio]{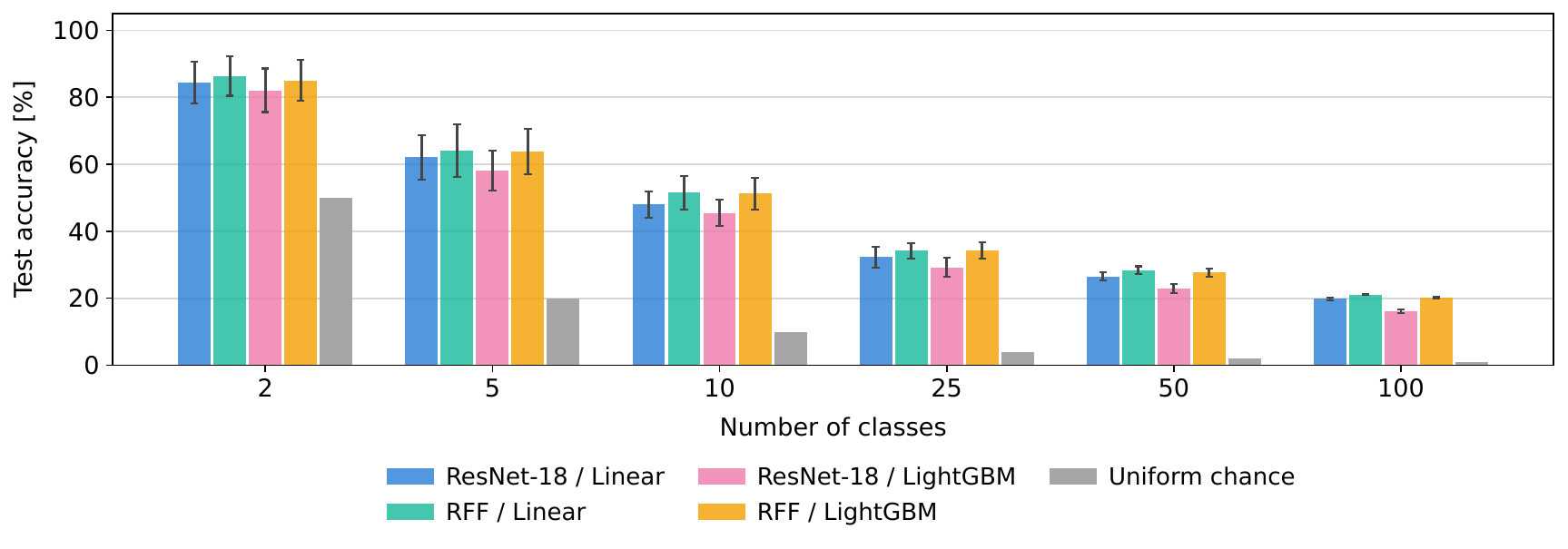}
\caption{CIFAR-100 class-count comparison using frozen random ResNet-18 and 512-dimensional RFF. Bars show mean test accuracy across three initializations and five subsets per reduced class count. RFF scale and logistic regularization are validation-selected. Grey bars show expected uniform-chance accuracy.}
\label{fig:random-class-count-cifar100}
\par\medskip
\includegraphics[width=\textwidth,height=0.20\textheight,keepaspectratio]{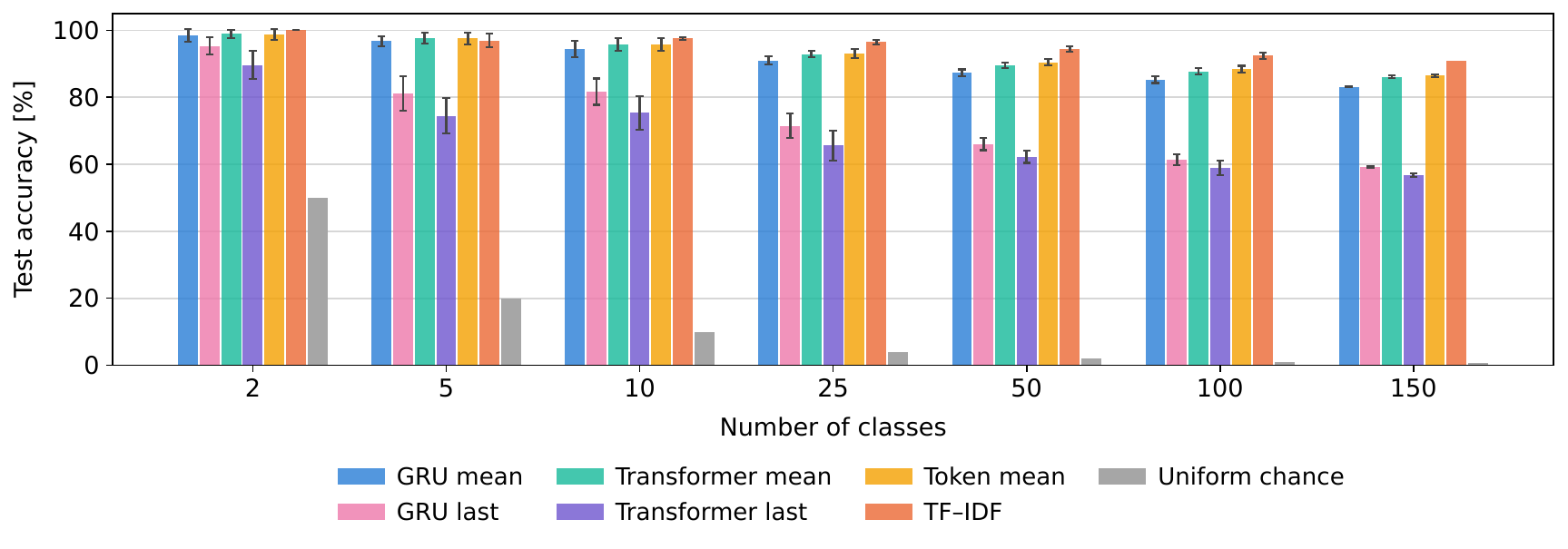}
\caption{CLINC150 test accuracy as the number of intent classes increases. Random representations have 256 dimensions. Grey bars indicate uniform chance.}
\label{fig:random-class-count-clinc150}
\par\medskip
\includegraphics[width=\textwidth,height=0.20\textheight,keepaspectratio]{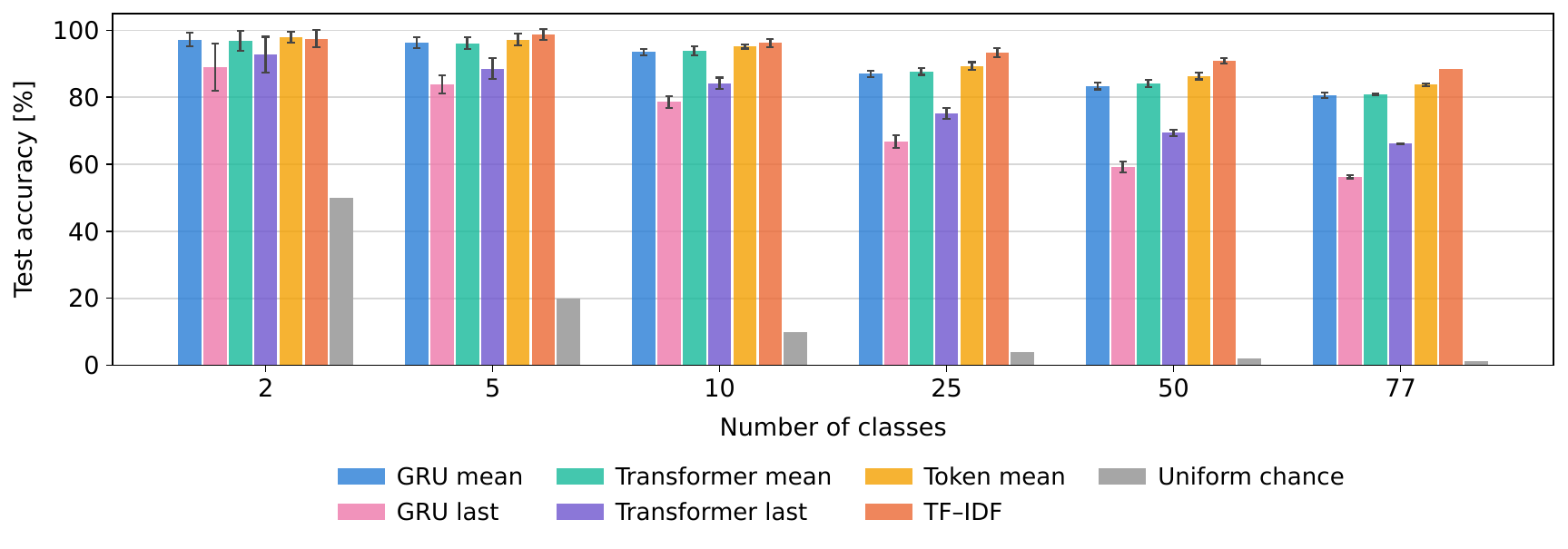}
\caption{BANKING77 test accuracy as the number of intent classes increases. Random representations have 256 dimensions. Grey bars indicate uniform chance.}
\label{fig:random-class-count-banking77}
\end{figure*}

\subsubsection{Number of classes}
\label{sec:class-count}
The VisA and event-sequence tasks involve at most four classes.
To examine how well random features support classification as the
number of classes increases, we vary the size of the class subset
on three datasets.
\vspace{-1em}
\begin{itemize}
    \setlength{\itemsep}{0pt}
    \setlength{\parsep}{0pt}

    \item Image classification on CIFAR-100~\citep{krizhevsky2009learning},
    which has 100 classes. We use a random ResNet-18 encoder and RFF.
    Both produce 512-dimensional features.

    \item Text intent classification on CLINC150~\citep{larson2019clinc},
    with 150 classes, and BANKING77~\citep{casanueva2020banking}, with
    77 classes. We evaluate two random neural encoders, a one-layer GRU
    and a one-layer causal Transformer, using last-state and mean pooling.
    We also evaluate mean-pooled randomly initialized token embeddings
    and include TF--IDF as a reference baseline.
\end{itemize}

For each reduced class count, we sample five class subsets and evaluate
three random feature initializations per subset. Only the full class set uses
one subset. TF--IDF is deterministic and evaluated once per subset.
Only downstream probes are trained, random encoders and token embeddings
remain frozen. Further technical details are provided in
Appendices~\ref{app:cifar-class-count} and~\ref{app:text-class-count}.

Figures~\ref{fig:random-class-count-cifar100}--\ref{fig:random-class-count-banking77}
show that accuracy generally declines as the number of classes increases.
On CIFAR-100, the accuracy of a logistic regression probe on random
ResNet-18 features falls from $84.33\%$ with 2 classes to $19.79\%$
with 100 classes. With mean-pooled random GRU features, accuracy
on CLINC150 falls from $98.56\%$ with 2 classes to $83.16\%$ with
150 classes. On BANKING77, it falls from $97.25\%$ with 2 classes
to $80.60\%$ with 77 classes.
These results suggest that distinguishing more classes may require
representations that better preserve class-specific structure, possibly
through greater within-class compactness~\citep{11482430}, whereas random features may
suffice for some tasks with few classes. This further highlights the importance
of evaluating random encoder features as baselines for SSL, especially
when the number of downstream classes is small.

\begin{findingsbox}
\textbf{Finding.} Random features can achieve high classification
accuracy even without pretraining, particularly when the number of
classes is small. In both image and text classification, accuracy
generally declines as the number of classes increases.
\end{findingsbox}

\paragraph{Other observations.}
Interestingly, mean pooling outperforms last-state pooling in our text
experiments. Simpler baselines, including token averaging for text and
RFF for images, also often outperform random neural encoders.
One possible explanation is that deep random neural transformations lose
useful input information through sequential random projections and asymmetric activation functions such as ReLU.

\FloatBarrier
\subsubsection{Encoder design and skip connections}
\label{sec:skip}
In this section we investigate whether skip connections help preserve task-relevant
information in both randomly initialized and pretrained encoders.
Our hypothesis is that useful input information may be lost or
become less accessible as it propagates through successive layers
of a neural network. Skip connections may mitigate this effect by
providing a direct path for the input signal.

\begin{figure*}[ht!]
\centering
\resizebox{\textwidth}{!}{%
\begin{tikzpicture}[
  >=Stealth,
  block/.style={draw=black!65, rounded corners=2pt, text width=1.35cm,
    minimum height=1.25cm, inner xsep=3pt, align=center,
    font=\small, line width=0.8pt},
  flow/.style={->, draw=black!75, line width=1pt},
  feature/.style={font=\small},
  sum/.style={circle, draw=black!65, minimum size=0.48cm,
    inner sep=0pt, line width=0.8pt, font=\large}
]
\begin{scope}
  \node[font=\bfseries] at (4.1,2.15) {(a) Plain encoder};
  \node[feature] (px) at (0,0) {$x$};
  \node[block, fill=blue!7] (ps) at (1.45,0)
    {Linear\\$d\to64$\\GELU};
  \node[block, fill=blue!7] (p1) at (3.85,0)
    {Linear\\$64\to64$\\GELU};
  \node[block, fill=blue!7] (p2) at (6.25,0)
    {Linear\\$64\to64$};
  \node[feature] (pz) at (8.35,0) {$z$};
  \draw[flow] (px.east) -- (ps.west);
  \draw[flow] (ps.east) -- node[below=3pt, font=\small] {$h$} (p1.west);
  \draw[flow] (p1.east) -- (p2.west);
  \draw[flow] (p2.east) -- (pz.west);
\end{scope}
\begin{scope}[xshift=9.7cm]
  \node[font=\bfseries] at (4.1,2.15) {(b) Residual encoder};
  \node[feature] (rx) at (0,0) {$x$};
  \node[block, fill=blue!7] (rs) at (1.45,0)
    {Linear\\$d\to64$\\GELU};
  \coordinate (rh) at (2.65,0);
  \node[block, fill=blue!7] (r1) at (3.85,0)
    {Linear\\$64\to64$\\GELU};
  \node[block, fill=blue!7] (r2) at (6.25,0)
    {Linear\\$64\to64$};
  \node[sum, fill=white] (add) at (7.65,0) {$+$};
  \node[feature] (rz) at (8.55,0) {$z$};
  \draw[flow] (rx.east) -- (rs.west);
  \draw[flow] (rs.east) -- node[below=3pt, font=\small] {$h$} (r1.west);
  \fill[black!75] (rh) circle (1.5pt);
  \draw[flow] (r1.east) -- (r2.west);
  \draw[flow] (r2.east) -- (add.west);
  \draw[flow, draw=green!40!black] (rh) -- (2.65,1.35)
    -- node[above=3pt, font=\small, text=black] {} (7.65,1.35) -- (add.north);
  \draw[flow] (add.east) -- (rz.west);
\end{scope}
\end{tikzpicture}%
}
\caption{Plain and residual encoders used for the regression experiments.}
\label{fig:skip-encoder-architectures}
\end{figure*}
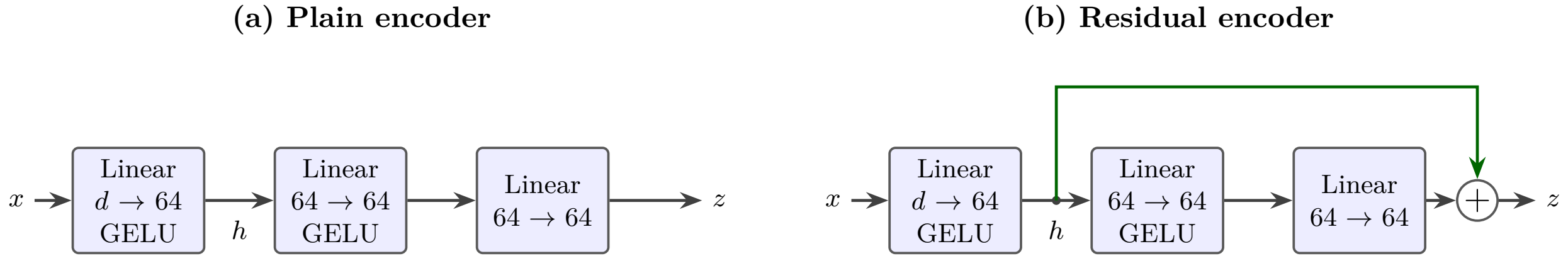

To test this hypothesis, we compare plain and residual MLP encoders
(Figure~\ref{fig:skip-encoder-architectures}) on four regression tasks.
For each architecture, we evaluate downstream performance at
initialization and after 100 epochs of SSL pretraining, using three
SSL objectives, two augmentation strategies, and five random seeds.

\begin{figure*}[ht!]
\centering
\includegraphics[width=\textwidth]{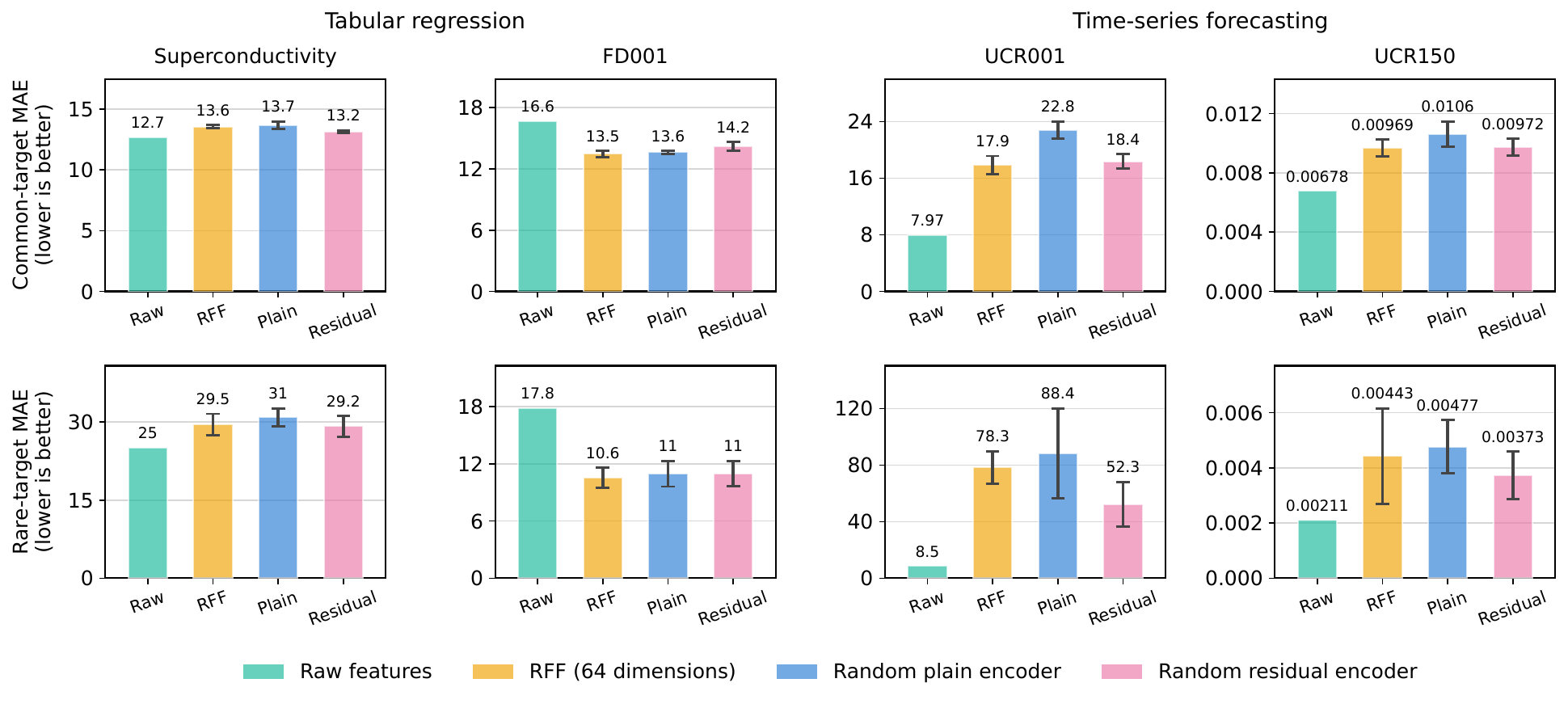}
\caption{Raw features and RFF versus random plain and residual neural
encoders with linear Ridge probes. Mean MAE is computed for each SSL
objective, two augmentations, and five seeds.}
\label{fig:random-skip-comparison-linear}
\end{figure*}

\begin{figure}[ht!]
\centering
\includegraphics[width=\linewidth]{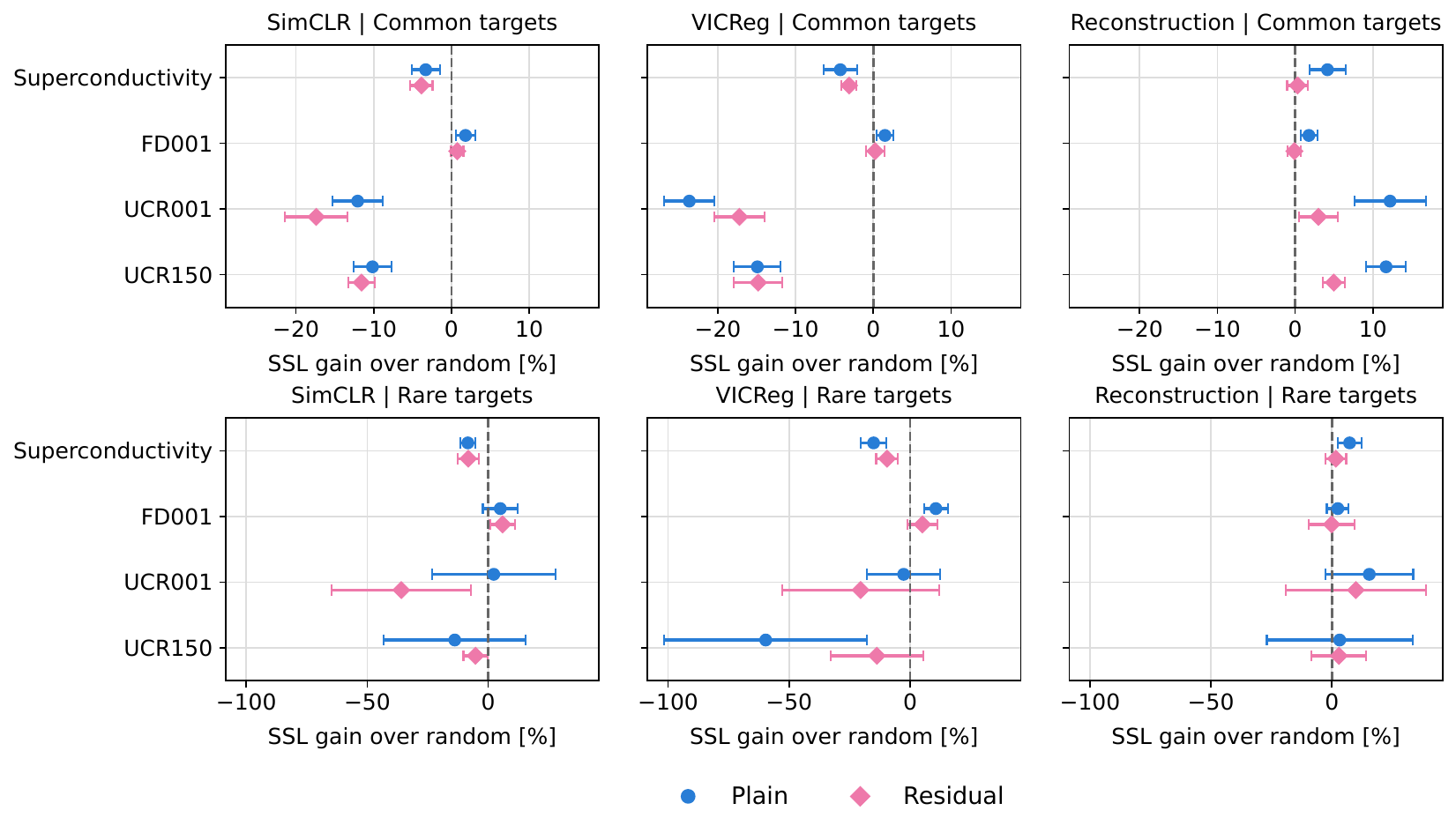}
\caption{SSL gains over random plain and residual encoders.
Gains quantify performance changes relative to randomly initialized
encoders. Residual models demonstrate smaller changes.
Each point shows the relative MAE reduction from that architecture's
own random baseline to epoch 100, using LightGBM probing.
Positive values indicate improvement over random features.}
\label{fig:skip-interactions}
\end{figure}

\begin{figure}[th!]
\centering
\includegraphics[width=\linewidth]{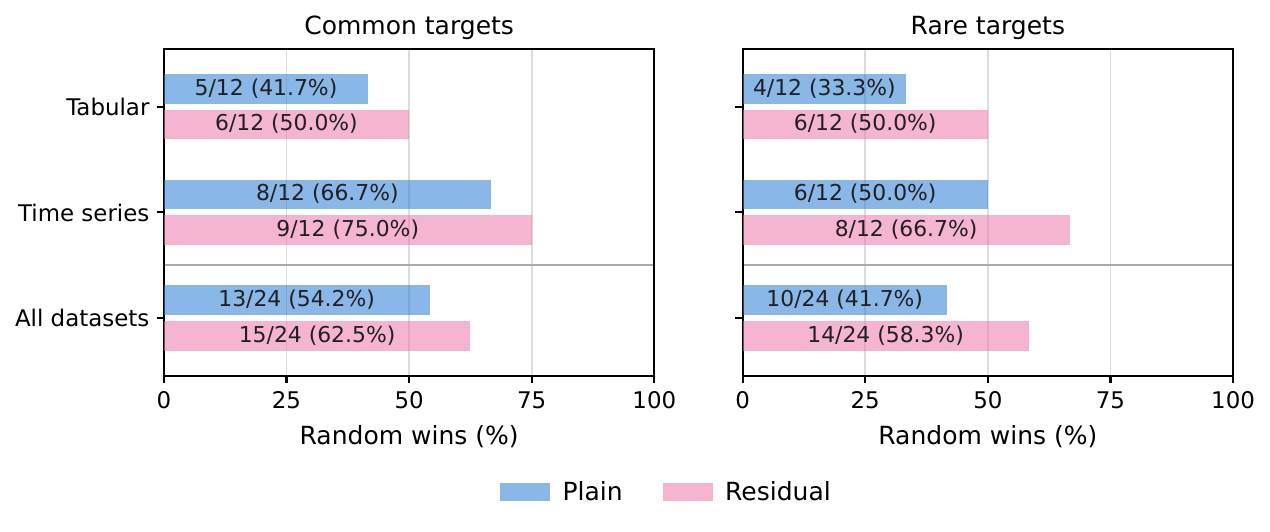}
\caption{Frequency of random features outperforming final SSL.
Blue bars represent plain encoders and pink bars represent residual
encoders. A loss means that final SSL has more than 1\% higher MAE
than the same architecture's random baseline.
Counts are computed after averaging over five seeds and aggregated
across SSL objectives and augmentations.}
\label{fig:skip-random-frequency}
\end{figure}

\begin{figure}[ht!]
\centering
\includegraphics[width=\linewidth]{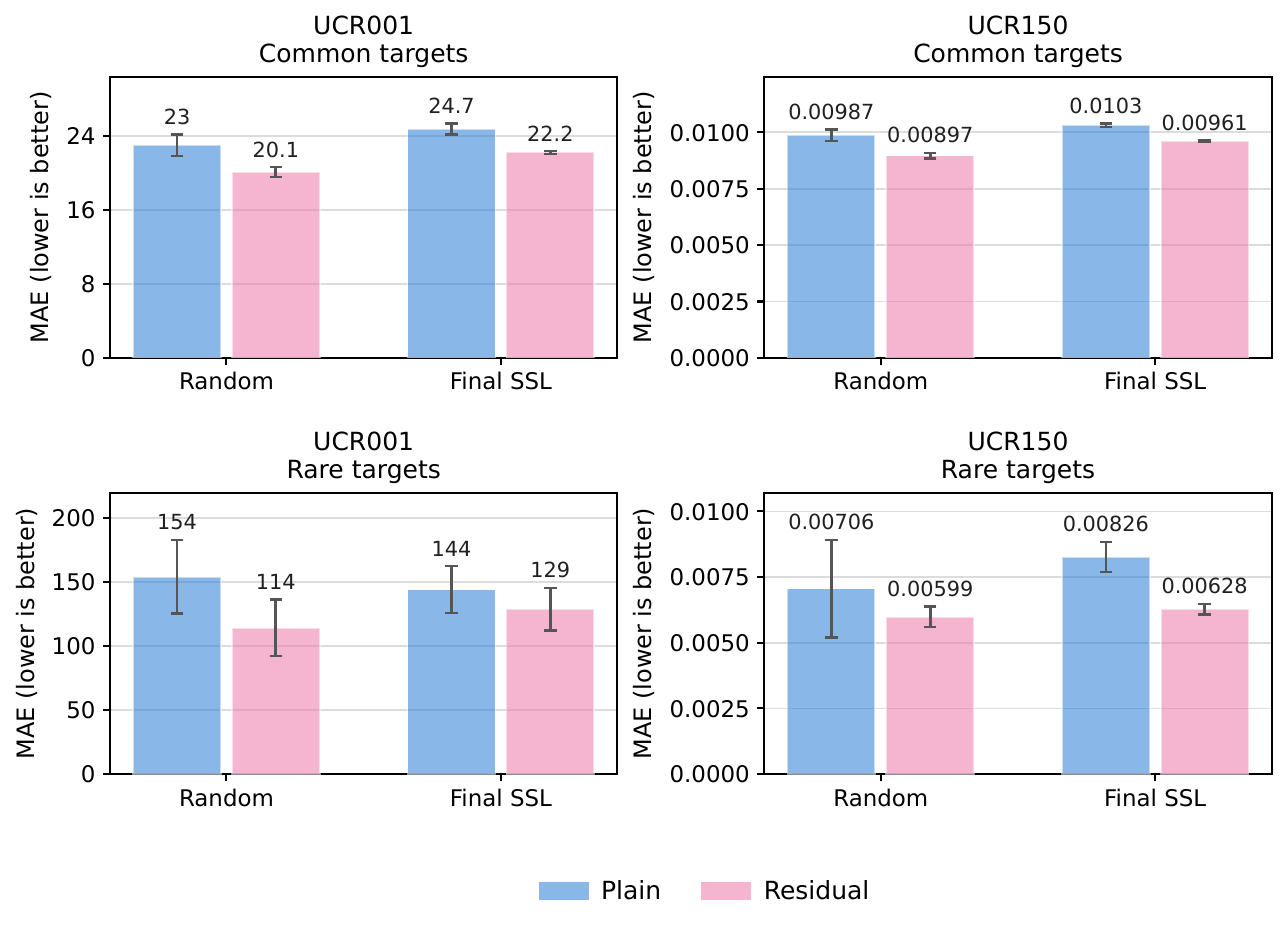}
\caption{MAE for plain and residual encoders on UCR001 and UCR150.
Results are averaged over seeds and SSL objectives. Corresponding results
for the tabular datasets Superconductivity and FD001 are presented in
Appendix Figure~\ref{fig:skip-absolute-tabular}.}
\label{fig:skip-absolute-time-series}
\end{figure}

\paragraph{Do skip connections help at initialization?}
As Figure~\ref{fig:random-skip-comparison-linear} shows, randomly
initialized residual encoders outperform their plain counterparts
in six of eight dataset--target groups. This observation is consistent
with our hypothesis that skip connections help preserve task-relevant
information even before pretraining.

Nevertheless, on three of the four datasets, linear probes trained
directly on raw features outperform all random encoders for both
common and rare targets. On FD001, the only dataset where random
transformations improve over raw features, dimension-matched RFF
achieve the lowest MAE.
These results suggest that some of the gains from SSL may reflect
the recovery of information already present in the input but made
less accessible by a randomly initialized encoder.
Table~\ref{tab:input-baselines-absolute} reports absolute MAEs
for both linear and LightGBM probes.
\paragraph{Do skip connections reduce the gains from SSL?}
Given the stronger performance of randomly initialized residual
encoders, we investigate whether skip connections also affect
the gains from pretraining. As Figure~\ref{fig:skip-interactions}
shows, residual encoders often benefit less from SSL than plain
encoders. Moreover, pretraining increases MAE by more than $1\%$
relative to random initialization more frequently for residual
encoders, both in tabular regression and time-series forecasting,
for common and rare targets alike
(Figure~\ref{fig:skip-random-frequency}).

\paragraph{Do skip connections improve performance after pretraining?}
Despite smaller gains from SSL, pretrained residual encoders
achieve lower mean MAE than their plain counterparts in seven
of eight dataset--target groups
(Figure~\ref{fig:skip-absolute-time-series} and
Appendix Figure~\ref{fig:skip-absolute-tabular}).
These results suggest that the smaller gains from SSL may
partly reflect the stronger performance of residual encoders
at initialization.

\begin{findingsbox}
\textbf{Finding.} Skip connections generally improve the
performance of both random and pretrained encoders.
However, their stronger performance at initialization leaves
less room for improvement through SSL. Consequently, larger
gains from pretraining do not necessarily translate into
better downstream performance.
\end{findingsbox}

\subsection{Do SSL loss and effective rank track downstream performance?}
\label{sec:selection-rank}
The comparisons in \S\ref{sec:random-vs-ssl} evaluate a single checkpoint
per selection strategy. We now ask whether changes in SSL loss, ERank,
or CER track changes in downstream performance over the course of
training. Figures~\ref{fig:vision-dynamics}--\ref{fig:sequential-dynamics}
in the appendix show examples selected retrospectively to illustrate
different training trajectories.

For each run, we compute Spearman's $\rho$ between each proxy and
the downstream LightGBM test metric across saved checkpoints
(Table~\ref{tab:main-target-correlations}). To limit the influence of
early changes in the spectral metrics, we start at epoch 10. This leaves
six checkpoints per VisA run and four per regression or forecasting run,
so individual correlations can take only a limited range of values.

On VisA, higher balanced accuracy is better, so we expect a useful
proxy to correlate negatively with accuracy for SSL loss and positively
for ERank and CER. For common-target MAE, lower values are better,
so the expected signs reverse. On VisA, all median correlations are
close to zero ($-0.09$ to $+0.14$). On Superconductivity, all three
medians have the expected signs, whereas on FD001 all three have the
opposite signs. On both forecasting datasets, the middle 50\% of
run-level correlations spans zero for every proxy.

We summarize these associations descriptively. With three seeds for
vision and five for regression and forecasting, even unanimous agreement
in the signs of the seed-level mean correlations would yield minimum
two-sided exact sign-test $p$-values of $0.25$ and $0.0625$, respectively.

\begin{table}[ht]
\centering
\caption{Within-run Spearman correlations with LightGBM test balanced
accuracy on VisA and common-target test MAE on the other datasets.
Each cell gives the median $\rho$ and the 25th and 75th percentiles
in brackets. Runs combine 54 settings with three seeds per VisA encoder
and six settings with five seeds per regression or forecasting dataset.
Runs sharing seeds or settings are dependent.}
\label{tab:main-target-correlations}
\vspace{1em}
\small\setlength{\tabcolsep}{3pt}
\resizebox{\linewidth}{!}{%
\begin{tabular}{lrrrr}
\toprule
Encoder / dataset & Runs & SSL loss & ERank & CER \\
\midrule
VisA: ResNet-18 & 162 & $+0.14\,[-0.20, 0.49]$ & $-0.09\,[-0.37, 0.26]$ & $+0.06\,[-0.31, 0.36]$ \\
VisA: DeiT-Tiny & 162 & $-0.03\,[-0.43, 0.37]$ & $-0.09\,[-0.47, 0.26]$ & $-0.06\,[-0.43, 0.37]$ \\
\midrule
Superconductivity & 30 & $+0.80\,[0.10, 1.00]$ & $-0.80\,[-1.00, -0.25]$ & $-0.80\,[-1.00, -0.10]$ \\
FD001 & 30 & $-0.60\,[-0.80, 0.15]$ & $+0.40\,[0.20, 0.80]$ & $+0.40\,[0.00, 0.80]$ \\
UCR001 & 30 & $+0.40\,[-0.40, 0.80]$ & $-0.40\,[-0.80, 0.40]$ & $-0.40\,[-0.80, 0.40]$ \\
UCR150 & 30 & $+0.40\,[-1.00, 1.00]$ & $-0.20\,[-0.80, 0.80]$ & $-0.40\,[-1.00, 1.00]$ \\
\bottomrule
\end{tabular}
}
\end{table}
\FloatBarrier
\section{Synthetic experiments on information suppression and effective rank in regression}
\label{sec:synthetic-results}

In this section, we revisit the previous results under controlled conditions
using synthetic data. We first construct a scenario in which SSL may erase
useful signals and analyze whether models with skip connections preserve
them better. We then evaluate spectral metrics. While these metrics have
primarily been studied for classification~\cite{lit20}, 
we focus on regression tasks, provide an intuitive connection to regression,
and demonstrate that, in controlled experiments, effective rank tracks
the complexity of the downstream regression target. We then briefly
discuss why this relationship does not necessarily translate into
consistent tracking of downstream performance on the real-world tasks
presented in \S\ref{sec:selection-rank}. 

Throughout these experiments, we use four-layer MLP encoders with
64 hidden units per layer and GELU activations. For the SSL experiments,
we compare plain encoders with residual variants that add identity skips
around hidden layers 2--4, using SimCLR and VICReg objectives.

\begin{figure}[ht!]
\centering
\resizebox{0.6\linewidth}{!}{%
\begin{tikzpicture}[
  pool/.style={draw, rounded corners, minimum width=3.2cm, minimum height=3.2cm},
  classdot/.style={circle, fill=synthBlue, inner sep=1.6pt},
  distdot/.style={circle, fill=synthGreen, inner sep=1.2pt},
  arrow/.style={-{Latex[length=2.5mm]}, thick},
  box/.style={draw, minimum height=0.9cm, align=center, font=\small}
]
\node[pool] (classpool) at (0,0) {};
\node[above=0.05cm of classpool.north, align=center, font=\small]
  {\textbf{Class pool}\\$10$ prototypes $p_1,\dots,p_{10}\in\mathbb{R}^2$};
\foreach \i in {1,...,10} {
  \pgfmathsetmacro{\ang}{360/10*\i}
  \node[classdot] at ($(classpool)+(\ang:1.1cm)$) {};
}
\node[classdot, draw=synthPink, line width=0.6pt] (psampled) at ($(classpool)+(36:1.1cm)$) {};

\node[pool] (distpool) at (6.5,0) {};
\node[above=0.05cm of distpool.north, align=center, font=\small]
  {\textbf{Distractor pool}\\$16$ codes $c_0,\dots,c_{15}\in\mathbb{R}^2$};
\foreach \i in {0,...,15} {
  \pgfmathsetmacro{\ang}{360/16*\i}
  \node[distdot] at ($(distpool)+(\ang:1.1cm)$) {};
}
\node[distdot, draw=synthPink, line width=0.6pt] (da) at ($(distpool)+(0:1.1cm)$) {};
\node[distdot, draw=synthBlue, line width=0.6pt] (db) at ($(distpool)+(202.5:1.1cm)$) {};

\node[box, fill=synthBlue!10] (x2d) at (0,-3.2)
  {$x_{2d}=p_c+\varepsilon$\\[1pt]$\varepsilon\sim\mathcal N(0,0.07^2 I)$};
\node[box, fill=synthGreen!10] (dista) at (5.2,-3.2)
  {$\mathrm{dist}_a$\\\scriptsize sampled or fixed to $c_0$};
\node[box, fill=synthGreen!10] (distb) at (7.8,-3.2)
  {$\mathrm{dist}_b$\\\scriptsize sampled};
\draw[arrow] (psampled) -- (x2d.north);
\draw[arrow] (da) -- (dista.north);
\draw[arrow] (db) -- (distb.north);

\node[box, minimum width=2.4cm, fill=synthBlue!10] (vx2d) at (2,-5.5)
  {$x_{2d}\in\mathbb{R}^2$\\{\scriptsize signal}};
\node[box, minimum width=2.4cm, fill=synthGreen!10, right=0cm of vx2d] (vdista)
  {$\mathrm{dist}_a\in\mathbb{R}^2$\\{\scriptsize nuisance}};
\node[box, minimum width=2.4cm, fill=synthGreen!10, right=0cm of vdista] (vdistb)
  {$\mathrm{dist}_b\in\mathbb{R}^2$\\{\scriptsize nuisance}};
\node[draw, fit=(vx2d)(vdista)(vdistb), inner sep=0pt] (fullvec) {};
\node[below=0.15cm of fullvec]
  {$x=[x_{2d},\mathrm{dist}_a,\mathrm{dist}_b]\in\mathbb{R}^6$};
\draw[arrow] (x2d.south) -- ++(0,-0.4) -| (vx2d.north);
\draw[arrow] (dista.south) -- ++(0,-0.4) -| (vdista.north);
\draw[arrow] (distb.south) -- ++(0,-0.4) -| (vdistb.north);
\end{tikzpicture}%
}
\caption{Synthetic data construction. The class-bearing coordinate
$x_{2d}$ is a noisy draw around one of ten fixed prototypes. Both distractors are sampled from the 
same 16-code pool. In the sampled condition, $\mathrm{dist}_a$ is drawn
independently for every point and in the constant condition it is always fixed to a specific code $c_{0}$. $\mathrm{dist}_b$ is independently
sampled in both conditions.}
\label{fig:synthetic-distractor-construction}
\end{figure}
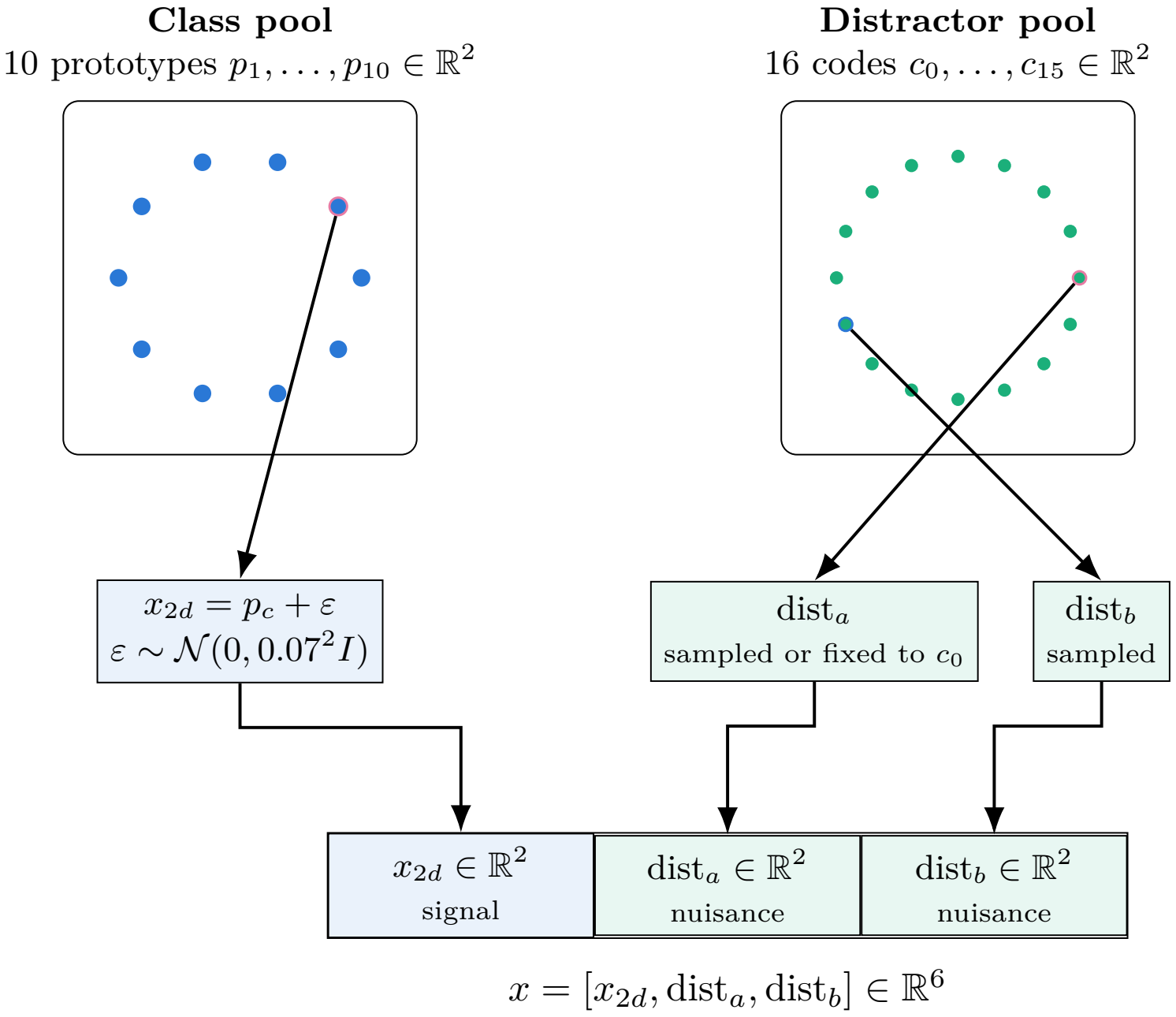

\subsection{Synthetic examples of SSL pretraining degrading downstream performance}
\label{sec:synthetic-construction}
The data construction procedure is presented in Figure~\ref{fig:synthetic-distractor-construction} and described below.

\paragraph{General data construction.}
All examples have three two-dimensional blocks,
$x=[s,a,b]\in\mathbb R^6$. The signal block $s$ carries the ordinary
class or regression target. The other two blocks use a fixed codebook
$q_k=(\cos(2\pi k/16),\sin(2\pi k/16))$, $k=0,\ldots,15$. Unless stated
otherwise, the code indices for $a$ and $b$ are drawn uniformly and
independently of each other and of $s$. These codes are nuisance variables
for the ordinary target and their values are still observable in the input.
We use independent samples for training and held-out evaluation.

\paragraph{Non anomaly targets.}
\textit{Normal class.} We draw $c$ uniformly from ten classes and set
$s=p_c+\varepsilon$, where
$p_c=(\cos(2\pi c/10),\sin(2\pi c/10))$ and
$\varepsilon\sim\mathcal N(0,0.07^2I_2)$. Then downstream target
is the cluster label $c$. In the \emph{sampled} condition, every normal
point draws both $a$ and $b$ independently from the codebook. In the
\emph{constant} condition,  $a$ is fixed, while $b$
is still drawn independently.

\paragraph{Anomaly class.} Starting from a normal point, we make an anomalous
copy by replacing $a$ with $a/2$. Thus the anomaly changes only the radius
of the first nuisance block, from one to one half.  $s$, $b$, and the code
direction of $a$ stay fixed; only the magnitude changes. A separate binary downstream probe is fitted
to distinguish these copies from normal points. In the sampled
condition, normal $a$ has any of the 16 unit-radius codes; in the constant
condition it always equals $c_0$. We evaluate whether a constant signal is
suppressed during SSL pretraining. We also examine views that use different
codes for $a$, in which case we expect pretraining to suppress this coordinate.

\paragraph{Regression targets.}
\textit{Normal-class inputs.} For the polynomial-rank experiment, the
first block $s$ is drawn from the same ten Gaussian clusters as above,
and $a,b$ are independently sampled from the 16-code pool. The response
is a random bivariate Chebyshev polynomial of $s$. 
Coefficients on the highest-degree terms with magnitude below $0.5$ are
clamped to magnitude $0.5$ so that degree $d$ is represented. We vary polynomial degree
$d$ from 1 to 20 and draw a new polynomial for each seed and degree.
Here ``normal class'' describes the clustered input distribution, this is
a continuous regression task, not ten-class prediction. As a support control, we replace only the
distribution of $s$ with a uniform draw from the unit disk, sample
$U\sim\mathrm{Uniform}(0,1)$ and $\theta\sim\mathrm{Uniform}(0,2\pi)$,
then let $s=\sqrt U(\cos\theta,\sin\theta)$. 

\begin{figure}[ht!]
\centering
\includegraphics[width=0.76\linewidth]{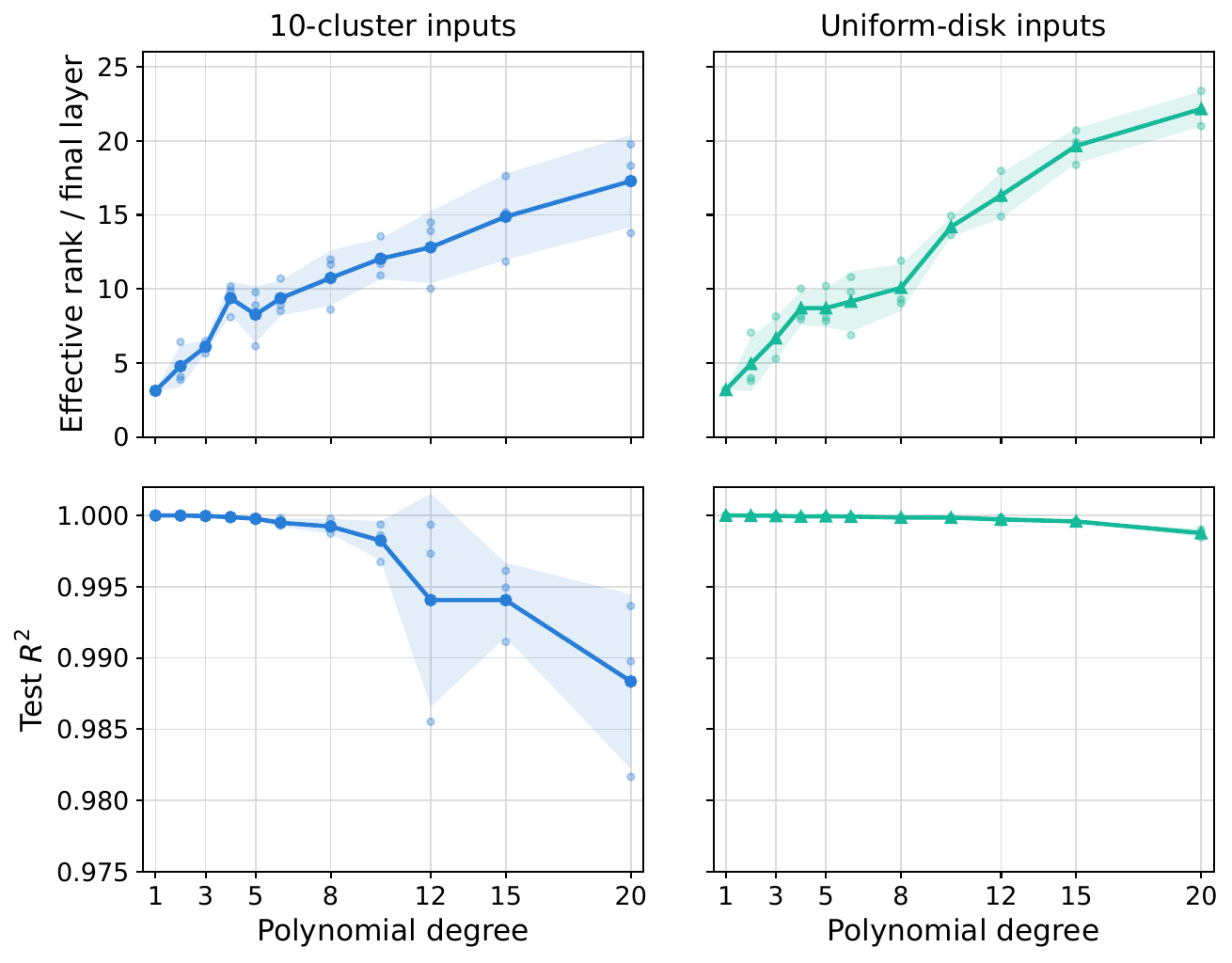}
\caption{Polynomial degree and final-layer centered effective rank in the
supervised synthetic regression task.  Rank rises
with degree for both input distributions, while
test $R^2$ starts to decrease as degree increases.}
\label{fig:polynomial-rank}
\end{figure}
\begin{figure}[ht!]
\centering
\includegraphics[width=0.76\linewidth]{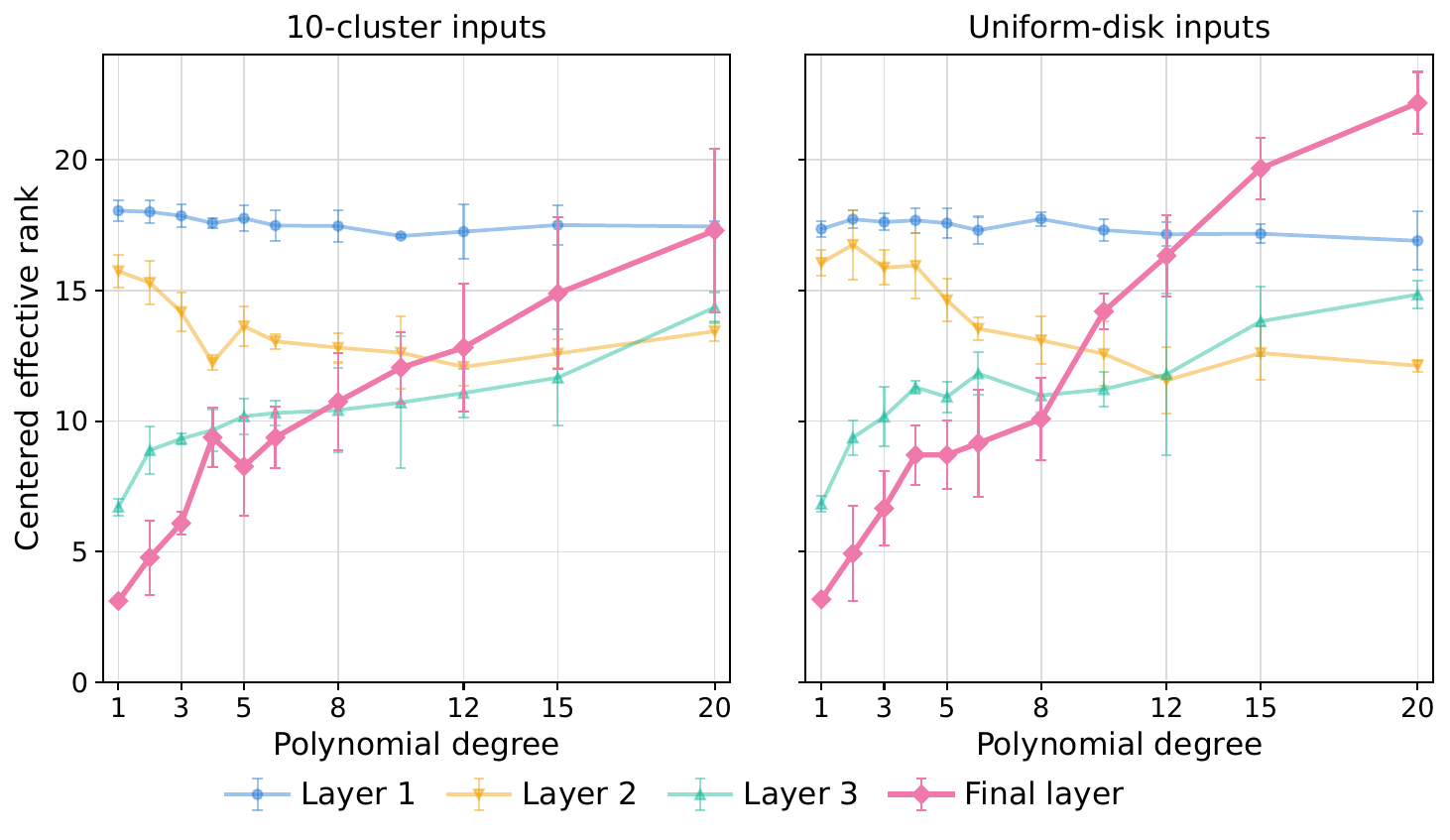}
\caption{Centered effective rank by hidden layer for the same supervised
polynomial-regression runs. Earlier layers are shown with lower opacity to emphasize the
final layer, where rank rises most clearly with target degree.}
\label{fig:polynomial-rank-layers}
\end{figure}

\begin{figure}[th!]
\centering
\includegraphics[width=0.9\linewidth]{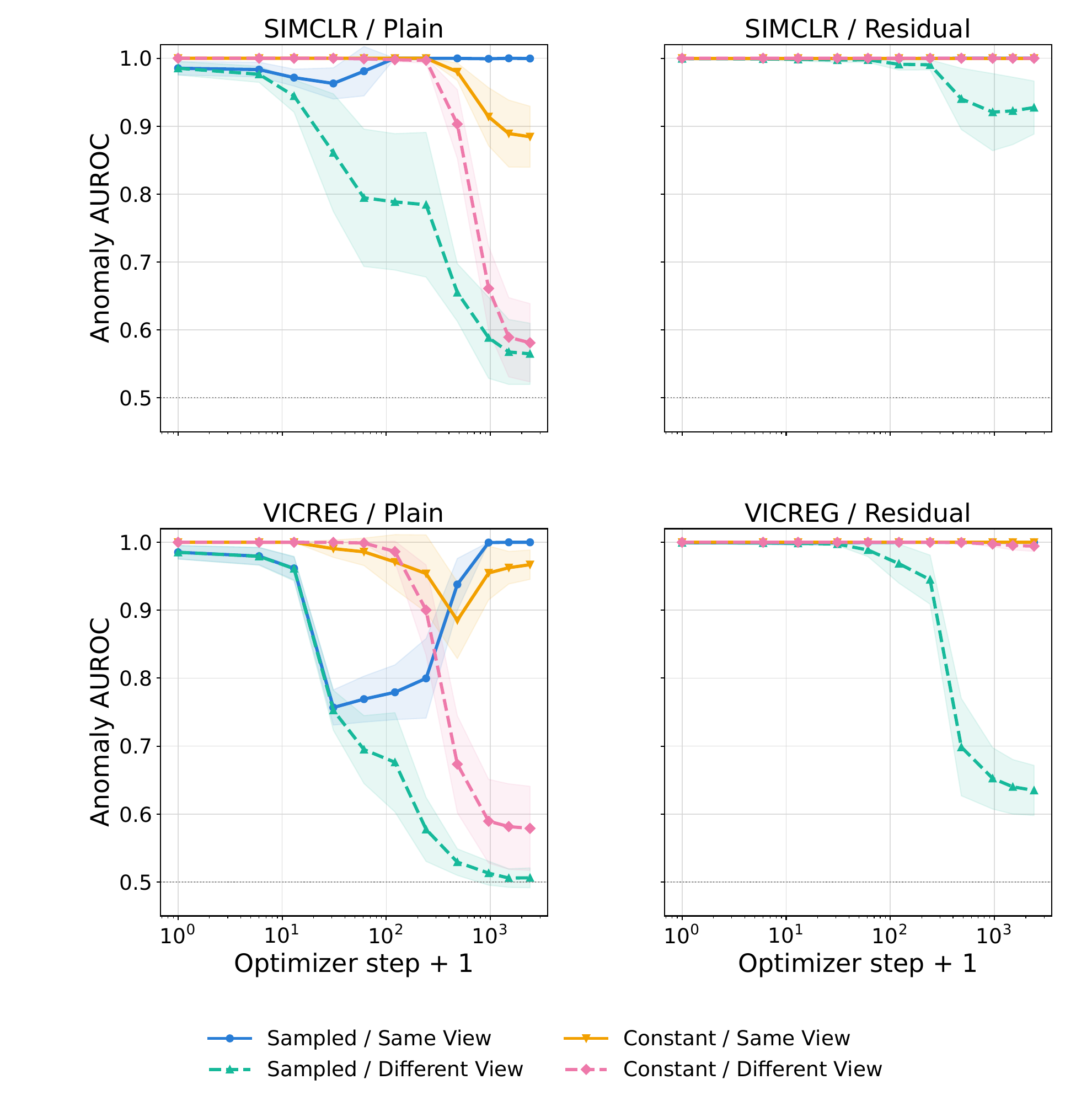}
\caption{Held-out linear-probe anomaly AUROC over SSL training averaged across
five seeds. In plain encoders,
redrawing $a$ lowers final anomaly AUROC, including when $a$ is constant
across normal training points. Residual encoders reduce this decline.}
\label{fig:synthetic-distractor-trajectories}
\end{figure}
\subsection{Polynomial target complexity and effective rank}
\label{sec:polynomial-rank}
RankMe~\citep{lit20} motivates the importance of representation rank
in regression through the Eckart--Young--Mirsky theorem, which bounds
rank-constrained approximation error using the singular values of the
target matrix. While this argument explains why rank constraints can
limit prediction accuracy, it offers limited insight into scalar
regression, where nonzero targets have rank one regardless of the
complexity of the underlying function.

We propose an interpretation based on the functional complexity of
the regression target. Consider an arbitrary polynomial of total
degree $d$ in two signal variables $s=(s_1,s_2)$:
\begin{equation}
    y_d(s)=\sum_{i+j\leq d}\beta_{ij}\phi_{ij}(s),
\end{equation}
where $\phi_{ij}$ are polynomial basis functions. The choice of basis
is not essential to our argument: monomials, Chebyshev polynomials,
or other polynomial bases span the same space of functions of
degree at most $d$. The dimension of this space is
\begin{equation}
    M(d,2)=\binom{d+2}{2}
          =\frac{(d+1)(d+2)}{2},
\end{equation}
including the constant term.

These basis functions are linearly independent and, under an
appropriate choice of basis and weighting measure, mutually
orthogonal. Each component therefore represents a distinct
functional direction. We hypothesize that, as
the polynomial degree increases, the network captures a
richer subset of these directions in its representation,
leading to an increase in effective rank. One possible way for a neural network to approximate these targets
is to represent multiple components in its hidden
features and combine them through a linear probe.

We test this interpretation by training models
with supervised regression on Chebyshev targets of
total degree 1--20. The target depends on two signal coordinates,
sampled either around ten Gaussian-cluster centers or uniformly
within the unit disk.

Figures~\ref{fig:polynomial-rank} and~\ref{fig:polynomial-rank-layers} show that mean last-layer centered rank
rises as polynomial degree grows. At the same time, $R^2$ starts to degrade at higher degrees. The within-seed Spearman
correlations between degree and rank range from $0.91$ to $0.989$.

\begin{findingsbox}
\textbf{Finding.} The effective rank of the final hidden layer
tracks the functional complexity of the regression target,
even when the target dimensionality remains fixed.
\end{findingsbox}

Why does effective rank track target complexity in our synthetic
experiments but fail to consistently predict downstream performance
in \S\ref{sec:selection-rank}?
One possible explanation is that in our synthetic experiments,
the encoder is trained directly to predict the target. Consequently,
the learned representation is explicitly shaped by the complexity
of the target function. In SSL, however, the pretraining objective
may encourage the encoder to preserve information unrelated to
the downstream task. A representation may therefore exhibit high
effective rank while discarding features essential for downstream
prediction. Conversely, a low-dimensional representation may
suffice if it preserves the relevant information.

\subsection{Results on feature loss during SSL pretraining}
\label{sec:synthetic-distractors}
Figure~\ref{fig:synthetic-distractor-trajectories} shows that when a target
depends on variables that are not consistently shared across contrastive
views, predictive performance degrades during SSL pretraining.
More importantly, we observe that useful predictive information is lost
more slowly when skip connections are used, which is qualitatively
consistent with our observations in \S\ref{sec:skip}.
We also observe degradation in the constant-distractor condition,
although its magnitude depends on the SSL objective and view construction.

\begin{findingsbox}
\textbf{Finding.} In our synthetic experiments, when predictive features
are not consistently shared across augmented views, SSL pretraining
can reduce their accessibility to a downstream linear probe.
Skip connections can mitigate this effect.
\end{findingsbox}

\section{Conclusion}
\label{sec:conclusion}

How much does self-supervised pretraining add to the representations
an encoder already provides at initialization? In vision, tabular
regression, time-series forecasting, and event-sequence classification,
we found settings in which a randomly initialized encoder outperformed
its final SSL checkpoint. Open-weight vision and language models
outperformed their random counterparts in most comparisons, although
we observed exceptions in both domains. Contrary to our initial
hypothesis, we found no consistent evidence that pretraining hurts
rare or anomalous targets more than common ones.

The strength of the random baseline also depends on the encoder
architecture. In regression, skip
connections generally improved performance both at initialization
and after pretraining. As a result, residual encoders often gained
less from SSL yet achieved lower prediction errors after pretraining
than plain encoders.

Our synthetic experiments illustrate how pretraining can make useful
information less accessible. When augmented views did not consistently
share features needed for prediction, a linear probe could lose access
to those features as SSL progressed. Skip connections mitigated this
effect. These experiments suggest one reason why the choice of
augmentation can affect downstream performance even when the
downstream task remains fixed.

Checkpoint selection explains some of the losses we observed.
Selecting checkpoints using downstream validation labels generally
reduced the frequency with which random encoders outperformed SSL
compared with selection by SSL loss or effective rank. Yet in some
VisA and forecasting settings, even the best saved checkpoint chosen
using test labels fell short of random initialization. In controlled
regression experiments, effective rank tracked the complexity of
the function the encoder was trained to predict. During SSL, however,
effective rank alone cannot tell us whether the representation retains
the features a downstream task requires.

\subsection{When random encoders do not work}
In image and text classification, random features were competitive
when the probe had few classes to distinguish, but accuracy generally
declined as the number of classes increased. The nature of the task
also mattered. Among the language tasks, the smallest mean gains from
pretraining occurred on the two intent classification datasets.
Yet even on CoLA, a binary task, probes trained on random features
struggled to judge whether a sentence was linguistically acceptable.
They also struggled to determine whether one sentence implied or
contradicted another on MNLI. One possible explanation is that
random features preserve lexical cues useful for identifying intent
while making relationships within and between sentences harder for
a linear probe to recover.

Pretraining also yielded substantial gains on some event-sequence
classification tasks. The most consistent gains occurred in single-cell
RNA-seq classification, where every SSL objective we evaluated improved
mean balanced accuracy over random initialization on both datasets.

\subsection{Practical implications}
We recommend including the randomly initialized encoder (epoch zero)
as a baseline in SSL evaluations and as a candidate during checkpoint
selection. When downstream labels are available, we recommend
comparing checkpoints on a held-out validation set using the same
probe and metric. When comparing architectures, report both absolute
downstream performance and the gain over each architecture's own
random initialization. This distinction matters whenever the encoder
that benefits most from pretraining differs from the one that
performs best after pretraining.

\FloatBarrier
\section{Limitations}
\label{sec:limitations}

Our experiments evaluate frozen representations using supervised
probes. Consequently, our findings concern the accessibility of
task-relevant information to the evaluated probes. A decrease in
downstream performance does not necessarily imply that the underlying
information has been irreversibly lost. More expressive probes or
end-to-end fine-tuning may yield different results.

Although our experiments span several domains, we consider a limited
set of datasets, architectures, SSL objectives, augmentation strategies,
and training budgets. Many of the classification tasks involve relatively
few classes, where random encoders are particularly competitive.
Furthermore, differences in architecture, embedding dimensionality,
pretraining data, and computational budgets make it difficult to
isolate the factors responsible for the stronger performance of
publicly released models.

Our synthetic experiments illustrate possible mechanisms of
information suppression during SSL pretraining. Further investigation
is needed to establish how these mechanisms generalize to real-world
datasets and whether skip connections consistently mitigate their
effects. Finally, most experiments use three or five random seeds.
Some observed performance differences are small, and the reported
frequencies of random encoders outperforming pretrained models
should be interpreted as descriptive statistics rather than evidence
of statistical significance.

\clearpage
\appendix
\startcontents[appendix]
\section*{Appendix contents}
\printcontents[appendix]{}{1}{\setcounter{tocdepth}{2}}
\clearpage
\section{Technical details and reproducibility}
\label{app:technical-details}

\subsection{Scope and provenance}
The real-data experiments comprise six VisA categories, two tabular
regression datasets, two time-series forecasting datasets, and three
event-sequence datasets. We also evaluate two single-cell datasets.

\subsection{Vision data and training}
We use the official two-class high-shot split of VisA~\citep{lit50}
(\texttt{2cls\_highshot.csv}). For each of the six categories in
Table~\ref{tab:technical-vision-splits}, we reserve 20\% of the
official training partition for validation using split seed 20261030.
Each category contains 48 training, 12 validation, and 40 test
anomalies. We keep the splits fixed across all runs.

We pretrain a separate encoder for each category using all images
in its probe-training partition, including anomalous images, without
using class labels or rebalancing the classes. The six categories
together contain 2,261 training images, but each encoder sees only
288--530 distinct images. We exclude validation and test images
from pretraining.

\begin{table}[th]
\centering
\caption{VisA split sizes. The training partition is shared by
in-domain SSL pretraining and supervised probe fitting.}
\label{tab:technical-vision-splits}
\small
\begin{tabular}{lrrrr}
\toprule
Category & Train & Validation & Test & Test normal \\
\midrule
Cashew & 288 & 72 & 240 & 200 \\
Chewinggum & 290 & 72 & 241 & 201 \\
Fryum & 288 & 72 & 240 & 200 \\
Candle & 528 & 132 & 440 & 400 \\
Capsules & 337 & 84 & 281 & 241 \\
PCB1 & 530 & 132 & 442 & 402 \\
\bottomrule
\end{tabular}
\end{table}

\begin{table}[th]
\centering
\caption{In-domain SSL training hyperparameters for vision,
tabular regression, and forecasting. Learning rates remain constant.}
\label{tab:technical-training}
\small
\begin{tabular}{lll}
\toprule
Setting & Vision & Tabular / forecasting \\
\midrule
Optimizer & AdamW & AdamW \\
Learning rate & $10^{-3}$ & $10^{-3}$ \\
Weight decay & $10^{-4}$ & $10^{-4}$ \\
Batch size & 64 & 256 \\
Epochs & 100 & 100 \\
Seeds & 6101, 6102, 6103 & 11, 22, 33, 44, 55 \\
SimCLR temperature & 0.5 & 0.2 \\
VICReg weights & $(25,25,1)$ & $(25,25,1)$ \\
Reconstruction mask & $75\%$ of image patches & $20\%$ mean masking or noise \\
\bottomrule
\end{tabular}
\end{table}

\paragraph{Backbones and representations.}
We evaluate two architectures with different inductive biases:
ResNet-18 and DeiT-Tiny. ResNet-18 retains its original stem and
produces a 512-dimensional representation through global average
pooling. DeiT-Tiny uses $16\times16$ patches, a hidden width of 192,
12 transformer blocks, and three attention heads. Its representation
is obtained by averaging the patch tokens after the final LayerNorm,
excluding the class token. The distillation head is not used.
We initialize both architectures from scratch. For each architecture
and seed, we reuse the same initial encoder weights across objectives
and augmentation regimes. The three seeds vary the initialization,
minibatch order, augmentations, and reconstruction masks. We train
with automatic mixed precision for 100 epochs using the optimizer
settings in Table~\ref{tab:technical-training}.

\paragraph{Data augmentation.}
To examine how the choice of augmentation affects the usefulness
of learned representations, we consider three augmentation regimes:
baseline augmentation, rotation, and CutPaste.
The baseline (A0) applies a random resized crop with area scale
$[0.395,1]$ and aspect ratio $[3/4,4/3]$, resized to $224\times224$
with bilinear interpolation and antialiasing. We always apply color
jitter after cropping, with strengths of $0.275$ for brightness,
contrast, and saturation and $0.1375$ for hue.

The other two regimes each add one transformation after A0.
For rotation, we sample uniformly from $0^\circ$, $90^\circ$,
$180^\circ$, and $270^\circ$. For CutPaste~\citep{lit34}, we copy
a rectangular patch to another location in the same image on every
application. We sample its area fraction uniformly from $[0.02,0.15]$
and its aspect ratio from an equal mixture of uniform distributions
on $[0.3,1]$ and $[1,3.3]$. Before pasting, we apply color jitter
to the patch with strength $0.1$ for each of the four components.
The rotation and patch transformations follow the
\href{https://github.com/jaeminyoo/SSL-AD/tree/0249fa7d6460dbbf1c5db29ef87c771a9b6a3a61}{SSL-AD implementation}.

SimCLR and VICReg receive two independently augmented views under
the same regime. Masked reconstruction uses one augmented image
and an independently sampled mask. The reconstruction target retains
all augmentations, including the pasted patch when applicable.
For evaluation, we use deterministic resizing and ImageNet channel
normalization, with mean $(0.485,0.456,0.406)$ and standard
deviation $(0.229,0.224,0.225)$.

\paragraph{Self-supervised objectives.}
We consider three SSL objectives: SimCLR, VICReg, and masked
reconstruction. For SimCLR and VICReg, the projection head consists
of two width-512 hidden layers with BatchNorm and ReLU activations,
followed by a 128-dimensional output layer. SimCLR uses NT-Xent
with negatives drawn from the current minibatch. The VICReg weights
in Table~\ref{tab:technical-training} correspond to invariance,
variance, and covariance, respectively. VICReg uses a variance
stabilizer of $10^{-4}$ and a target standard deviation of one.

For masked reconstruction, we hide exactly 147 of the 196
$16\times16$ patches by setting their normalized pixels to zero.
The reconstruction target is the augmented image before masking,
and the objective minimizes MSE over masked RGB pixels in $[0,1]$.
To accommodate the different backbone architectures, we use
architecture-specific decoders. DeiT processes all tokens and
decodes each spatial token through a
$192\rightarrow512\rightarrow768$ network with GELU activation.
The ResNet spatial feature map is decoded using five transposed
convolutions with channels
$512\rightarrow128\rightarrow64\rightarrow32\rightarrow16\rightarrow3$.
These adaptations implement masked image reconstruction rather
than exactly reproducing the token-dropping MAE architecture.

\paragraph{Experimental protocol and downstream probes.}
Combining six image categories, two backbones, three SSL objectives,
three augmentation regimes, and three initialization seeds yields
$6\times2\times3\times3\times3=324$ training runs.
To track how representation quality evolves during pretraining,
we evaluate checkpoints at epochs
$0,1,2,5,10,20,30,50,75,100$, where epoch zero corresponds to
the randomly initialized encoder.

At each checkpoint, we freeze the encoder and extract features
before the projection head or reconstruction decoder. We compute
ERank and CER from the unnormalized probe-training embeddings,
centering them only for CER. We fit new probes at each checkpoint.

For logistic regression, we standardize features using probe-training
statistics and use L-BFGS for at most 3,000 iterations. We search
$C\in\{0.01,0.1,1,10\}$. For LightGBM, we fix the learning rate at
$0.05$ and the $L_2$ penalty at one. We evaluate four configurations
of (maximum leaves, minimum samples per leaf, number of trees):
$(7,10,100)$, $(15,10,100)$, $(7,20,200)$, and $(15,20,200)$.

\paragraph{Model selection and evaluation metrics.}
For both probe families, hyperparameters are selected by maximizing
validation anomaly average precision (AP). Ties favor the first
configuration in the order listed above.
Classification thresholds are selected to maximize validation
anomaly precision subject to recall of at least $0.5$.
Ties favor higher recall and then the smaller threshold.
This recall constraint applies only to the validation set.

We report balanced accuracy and anomaly AP on the fixed test set,
without further threshold adjustment. AP refers to the
noninterpolated average-precision statistic rather than the
trapezoidal area under the precision--recall curve.
For supplementary partial ROC-AUC, we use scikit-learn's
standardization with \texttt{max\_fpr=0.05}, yielding a chance
value of $0.5$ and a perfect score of one.

\paragraph{Training regimes and ROC-AUC reference.}
For the two-class high-shot benchmark, \citet[Appendix~C]{lit50}
fine-tune an ImageNet-pretrained ResNet-50 for 80 epochs using
SGD with a fixed learning rate of $10^{-4}$ and focal loss.
These settings govern supervised adaptation on VisA. Our 100 epochs
of AdamW training at $10^{-3}$ instead apply to self-supervised
training from scratch on 288--530 images per category. We use a
common optimizer, batch size, and schedule across objectives
(Table~\ref{tab:technical-training}) to compare them under the same
training budget. This design leaves open whether tuning each
objective separately would improve its performance.

For the transfer comparison, we extract 2,048-dimensional features
after global average pooling from frozen ResNet-50 checkpoints
for SimCLR~\citep{lit30}, VICReg~\citep{lit31}, MoCo~v2~\citep{chen2020mocov2},
and supervised ImageNet training. We use the
\href{https://huggingface.co/lightly-ai/simclrv1-imagenet1k-resnet50-1x}{Lightly conversion of SimCLR v1},
the authors' \href{https://github.com/facebookresearch/vicreg}{VICReg}
and \href{https://github.com/facebookresearch/moco}{800-epoch MoCo~v2}
weights, and Torchvision's ImageNet-1K V2 supervised weights.
SimCLR and its random control receive RGB values in $[0,1]$.
The other models and their random controls use ImageNet normalization.
We retain the same VisA splits and validation procedure for both
probes. The transfer runs use LightGBM 4.5.0, compared with 4.6.0
in the in-domain experiments.

\begin{table}[htbp]
\centering
\caption{Mean test ROC-AUC (\%) across six VisA categories with frozen
encoders. Parentheses in the first column give feature dimensions.
DeiT-Tiny and ResNet-18 results average the final checkpoint across
three augmentation regimes and three seeds per objective. ResNet-50
results use one released ImageNet checkpoint per method. Random
baselines average three initializations.}
\label{tab:visa-roc-reference}
\small
\begin{tabular}{llrr}
\toprule
Encoder & Pretraining & Logistic regression & LightGBM \\
\midrule
DeiT-Tiny (192) & Random & 88.83 & 85.43 \\
DeiT-Tiny (192) & SimCLR & 87.10 & 81.37 \\
DeiT-Tiny (192) & VICReg & 88.76 & 84.17 \\
DeiT-Tiny (192) & Masked reconstruction & 89.38 & 86.15 \\
\midrule
ResNet-18 (512) & Random & 88.35 & 86.55 \\
ResNet-18 (512) & SimCLR & 87.74 & 84.88 \\
ResNet-18 (512) & VICReg & 87.55 & 84.79 \\
ResNet-18 (512) & Masked reconstruction & 90.41 & 88.13 \\
\midrule
ResNet-50 (2,048) & Random & 88.10 & 86.62 \\
ResNet-50 (2,048) & VICReg & 95.87 & 95.56 \\
ResNet-50 (2,048) & MoCo v2 & 96.87 & 95.11 \\
ResNet-50 (2,048) & Supervised & 92.07 & 92.80 \\
ResNet-50 (2,048) & Random (unstandardized RGB) & 89.72 & 87.33 \\
ResNet-50 (2,048) & SimCLR (unstandardized RGB) & 93.75 & 94.39 \\
\bottomrule
\end{tabular}
\end{table}

For context, the six corresponding categories in
\citet[Table~9]{lit50} yield a mean ROC-AUC of 97.17\% for
ImageNet-pretrained SimSiam with supervised fine-tuning.
Their SimCLR result of 98.5\% averages all twelve categories
\citep[Table~3]{lit50}. Neither score measures frozen-feature
performance. In our frozen comparison, MoCo~v2 improves linear-probe
ROC-AUC from 88.10\% to 96.87\%. Differences between the in-domain
and transfer experiments also reflect changes in architecture,
feature dimensionality, data, and optimization, so they cannot
isolate the effect of pretraining scale.

\subsection{Tabular regression and time-series forecasting}
\label{app:regression-encoders}
\paragraph{Data preparation and preprocessing.}
We evaluate four regression datasets covering two settings:
tabular regression and time-series forecasting.
All preprocessing statistics, including feature means, scales,
and constant-column removal, are determined using training data only.
To control computational costs, we cap the training set at
20,000 examples using a fixed subsample, which affects only UCR001.
Table~\ref{tab:technical-regression-splits} summarizes the
resulting dataset sizes and the number of rare targets.

\begin{table}[t]
\centering
\caption{Regression and forecasting datasets after preprocessing.
Parentheses indicate the number of rare targets in the test set.
Time-series counts refer to forecasting windows.}
\label{tab:technical-regression-splits}
\small
\begin{tabular}{lrrrr}
\toprule
Dataset & Input dim. & Train & Validation & Test (rare) \\
\midrule
Superconductivity & 81 & 12,797 & 4,250 & 4,216 (228) \\
FD001 & 17 & 15,402 & 5,229 & 13,096 (123) \\
UCR001 & 64 & 20,000 & 10,436 & 44,731 (621) \\
UCR150 & 64 & 4,836 & 2,036 & 22,795 (231) \\
\bottomrule
\end{tabular}
\end{table}

\paragraph{Tabular regression datasets.}
For Superconductivity, the task is to predict the critical
temperature of a material. We split the data approximately
$60/20/20$ by material formula, ensuring that material groups
do not overlap across partitions. Rare targets correspond to
temperatures at or above the 95th percentile of the training
targets ($94$ K).

For FD001, the task is to predict the remaining useful life
(RUL) of an engine from operating settings and sensor measurements.
We divide the 100 official training engines into 75 training
and 25 validation engines and retain the official test partition.
After excluding engine identifiers, cycle indices, and constant
features, each input contains 17 features.
Following the RUL formulation used in our experiments, we cap
regression targets at 125 cycles and define rare targets as
observations with an uncapped RUL of at most 20 cycles.
Evaluation is performed across all observed cycles rather than
only the final cycle of each engine.

\paragraph{Time-series forecasting datasets.}
For UCR001 and UCR150, we predict the next observation from a
window of 64 preceding values. We use the first $70\%$ of the
official normal training prefix for training and the remainder
for validation, with a 64-sample gap between the two partitions.
The official test suffix is retained for evaluation.

Rare targets correspond to observations within the annotated
anomaly intervals. Common targets exclude windows whose history
overlaps an anomaly interval. Since previously observed anomalous
values may appear in the input window, rare-target MAE measures
forecasting performance within anomalous intervals rather than
the ability to detect anomalies.

\paragraph{Encoder architectures and SSL objectives.}
To isolate the effect of skip connections, we compare two
parameter-matched MLP encoders that differ only in the presence
of an identity connection. Both compute
\[
    h = \mathrm{GELU}(W_0x+b_0),
    \qquad
    b(h) = W_2\mathrm{GELU}(W_1h+b_1)+b_2,
\]
with all hidden widths equal to 64.
The plain encoder produces $b(h)$, while the residual encoder
produces $h+b(h)$.
We pair initialization, data, and random draws across the two
architectures to ensure a controlled comparison.

We evaluate SimCLR, VICReg, and denoising reconstruction.
The SSL projection head follows a $64\rightarrow128\rightarrow64$
architecture with GELU, while the reconstruction head follows
$64\rightarrow128\rightarrow d$, where $d$ is the input dimension.
SimCLR uses normalized projected embeddings and symmetric NT-Xent.

We consider two augmentation strategies: additive Gaussian noise
with standard deviation $0.1$ in standardized coordinates,
and independent feature masking with probability $0.2$,
replacing selected features with their training means.
The reconstruction objective minimizes MSE over all clean
standardized input features.

\paragraph{Training and downstream evaluation.}
Combining four datasets, three SSL objectives, two augmentation
strategies, two encoder architectures, and five initialization
seeds yields 240 training runs.
We evaluate representations at initialization, at fractional
epochs between zero and one, and at epochs
$1,2,5,10,20,50,100$.
Effective rank is computed on frozen encoder representations
before the SSL projection head, using a fixed training subset
of at most 2,048 examples.

At each checkpoint, we evaluate frozen representations using
Ridge regression and LightGBM. Ridge uses training-only feature
standardization and selects its regularization parameter from
$\alpha\in\{0.01,0.1,1,10,100,1000\}$ by minimizing validation MAE.
LightGBM uses a fixed configuration with 100 trees, a learning
rate of $0.05$, 31 leaves, a minimum leaf size of 20,
an $L_2$ penalty of $0.1$, and a maximum bin count of 63,
without additional hyperparameter tuning.

For tabular datasets, MAE is first averaged within each material
or engine and then across groups, ensuring that groups with
more observations do not dominate the evaluation.
For time-series forecasting, each target position receives
equal weight.

\subsection{Raw inputs and random Fourier features}
Raw tabular features and lag windows retain their input dimension.
For images we flatten deterministically resized, normalized RGB pixels.
The random feature map approximates an RBF kernel \citep{lit07},
\begin{equation}
 z_j(x)=\sqrt{2/D}\cos\bigl(\sqrt{2\gamma}\,w_j^\top x+b_j\bigr),
 \quad w_j\sim\mathcal N(0,I),\quad b_j\sim\mathrm{Uniform}(0,2\pi).
\end{equation}
We use $D=64$ for regression and $D\in\{64,128,192,256,512\}$ for images.
The image widths are prefixes of the same 512-column Gaussian draw and
phase vector within each seed. Three bandwidth multipliers
$\{0.25,1,4\}$ are applied to the inverse median positive squared
distance of 1,024 training-only random pairs. Each width and probe selects
bandwidth using validation anomaly AP for images or overall group-weighted
validation MAE for regression. The seed IDs match the corresponding
three vision or five regression seed IDs, but Fourier and neural draws
are different random mechanisms. Raw regression probes are deterministic
and fitted once. All baselines reuse the original splits and probe grids;
RFF adds bandwidth search and therefore an additional validation-search
budget. The image input-baseline fits use LightGBM 4.5.0, whereas the
supplied neural-image protocol records 4.6.0; they are not bitwise
reproductions despite matching grids and selection rules.

\subsection{Event-sequence experiments}

\paragraph{Datasets and SSL objectives.}
We use the event-sequence models, datasets, and downstream targets
from \citet{surkov2026universalsequenceembeddingmultidomain} and
follow their training and validation protocols, including their
choice of SSL objectives and procedure for hyperparameter selection.
We evaluate three datasets: 30Music, AGE, and Taobao, using five
SSL methods: NTP-GRU, NTP-GPT, JEPA, CoLES, and SimCLR with
masked views. These methods cover different approaches to
representation learning, including next-event prediction,
joint-embedding prediction, and contrastive learning.
We consider classification and anomaly detection, with
separate model configurations selected for each downstream task.

\paragraph{Model selection and training.}
Following the benchmark protocol, encoder hyperparameter
optimization considers learning rate, weight decay, network width
and depth, categorical and numerical embedding dimensions, and
mean versus last-state pooling.
Training uses SSL-validation-based early stopping for CoLES,
SimCLR, and next-event prediction methods, while JEPA follows
a fixed training budget.

Consequently, training horizons vary across methods, datasets,
and configurations. Table~\ref{tab:technical-sequence-epochs}
summarizes the observed ranges of final training epochs.

\begin{table}[t]
\centering
\caption{Ranges of final training epochs across event-sequence
datasets and SSL methods, accounting for classification and
anomaly-detection configurations, pooling strategies, and repetitions.}
\label{tab:technical-sequence-epochs}
\small
\begin{tabular}{lrrrrr}
\toprule
Dataset & NTP-GRU & NTP-GPT & JEPA & SimCLR & CoLES \\
\midrule
30Music & 22--25 & 25--26 & 105--109 & 27--53 & 25--33 \\
AGE     & 23     & 25--54 & 105      & 25--27 & 21--27 \\
Taobao  & 13--30 & 20--25 & 105      & 13--25 & 25--28 \\
\bottomrule
\end{tabular}
\end{table}

\paragraph{Downstream evaluation.}
We evaluate frozen representations using LightGBM probes. Downstream performance is measured using macro-F1 for
classification and ROC-AUC for anomaly detection.
Unlike the other domains, the event-sequence results report
downstream validation performance.
Results are aggregated over three repetitions; the corresponding
variability should not be interpreted as variability across
independent SSL pretraining runs.

\paragraph{Checkpoint selection.}
To assess the benefit of SSL pretraining, we compare randomly
initialized encoders with the final checkpoint and the checkpoint
selected by SSL loss. Rank-based checkpoint selection is not
evaluated for event-sequence data.

\subsection{Single-cell classification}
\label{app:cell-classification}
We evaluate cell classification on a 50-class subset of Tabula
Sapiens v2, a human single-cell transcriptomic atlas~\citep{tabulasapiens2026},
and on a nine-class task using RNA measurements from bone marrow
mononuclear cells (BMMC)~\citep{luecken2021sandbox}
(GEO accession \href{https://www.ncbi.nlm.nih.gov/geo/query/acc.cgi?acc=GSE194122}{GSE194122}).
For Tabula Sapiens, the three
test cohorts contain five, four, and five donors, respectively.
For BMMC, we evaluate nine held-out donors individually.

We use a multilayer perceptron (MLP) to map each cell's gene
expression vector to a fixed-dimensional representation. At each
epoch, we freeze the encoder and use its output as input to a
supervised cell classification probe.

For each dataset, we compare SimCLR, VICReg, Barlow
Twins~\citep{zbontar2021barlow}, and masked autoencoding (MAE)
using seeds 2027, 2028, and 2029. We subtract test balanced accuracy
at initialization (epoch zero) from that at each recorded epoch
(1--4), pairing observations by objective, seed, and donor or cohort.
Within each seed, we give equal weight to each test cohort for
Tabula Sapiens and to each held-out donor for BMMC.
Figure~\ref{fig:polina-epoch-gains} reports the mean gain (\%) and the sample standard deviation across the three seeds.
These trajectories do not enter the checkpoint-selection counts
in Table~\ref{tab:grouped-main}.

\subsection{CIFAR-100 class-count experiments}
\label{app:cifar-class-count}

\paragraph{Experimental setup.}
To investigate how the usefulness of random features changes
with the number of downstream classes, we construct classification
tasks from CIFAR-100 using subsets of its original classes.
For each class, we use 400 images for training, 100 for validation,
and the official 100 test images. At each reduced class count,
we sample five class subsets and evaluate three random feature
initializations per subset. The full 100-class task uses one subset.
All comparisons share the same data splits and class subsets.

\paragraph{Random representations.}
We compare a randomly initialized ResNet-18 adapted to
CIFAR-sized images with random Fourier features (RFF).
Both produce 512-dimensional representations.
Images are normalized using training-set statistics without
additional augmentation. ResNet-18 uses a $3\times3$ stride-one
stem without max pooling and global average pooling.
RFF maps flattened normalized images into a nonlinear feature
space, with the kernel bandwidth selected on the validation set.

\paragraph{Downstream evaluation.}
We evaluate frozen representations using logistic regression
and LightGBM. Logistic regression uses standardized features
and validation-selected regularization
$C\in\{0.01,0.1,1,10\}$, while LightGBM uses a fixed configuration
with 100 trees, 31 leaves, and a learning rate of $0.05$.
We report mean test accuracy and standard deviation across
class subsets and random feature initializations.

\subsection{Text class-count experiments}
\label{app:text-class-count}

\paragraph{Experimental setup.}
We extend the class-count analysis to text intent classification
using CLINC150 and BANKING77. CLINC150 follows the official
in-scope partitions, while BANKING77 uses a stratified $20\%$
validation split from the official training set.
We vary the number of classes from two to the full set of intents,
following the same class-subset and initialization protocol
as in the CIFAR-100 experiments.

\paragraph{Random representations.}
We compare randomly initialized GRU and Transformer encoders
using mean and last-state pooling, alongside mean-pooled random
token embeddings and TF--IDF. All random neural representations
have dimension 256. The GRU and causal Transformer each contain
one layer, with the latter using four attention heads and fixed
sinusoidal positional encodings.
The neural encoders and token-averaging baseline share the same
random token embeddings. All neural representations remain frozen.
TF--IDF uses word unigrams and bigrams and serves as a lexical
rather than a dimension-matched baseline.

\paragraph{Downstream evaluation.}
We train logistic regression probes using the same regularization
grid as in the CIFAR-100 experiments.
Vocabulary construction, feature standardization, and model
selection use only the corresponding training or validation
partitions. We report mean test accuracy and standard deviation
across class subsets and random initializations.
TF--IDF is deterministic, so its variability reflects only
differences between class subsets.

\FloatBarrier

\section{Frozen language models: checkpoints and evaluation details}
\label{app:frozen-language-models}

\paragraph{Checkpoints and initialization.}
Table~\ref{tab:frozen-language-checkpoints} lists the seven checkpoints.
For each, we evaluate one released pretrained model and five independent
random initializations (seeds 6101--6105) using the same configuration and
pretrained tokenizer. Random initialization includes all learned encoder
weights and token embeddings, with framework-defined constants such as
LayerNorm initialization retained. All encoders remain frozen in evaluation
mode; no encoder training or fine-tuning is performed.
We use Transformers 4.48.3 and PyTorch 2.5.1, FP32 parameters with FP16
autocast for inference, and FP32 pooling and feature exports.

\begin{table}[htbp]
\centering
\caption{Released checkpoints for the frozen text-representation comparison.
Model identifiers refer to Hugging Face repositories; revisions are shown
as the first 12 characters of the pinned commit.}
\label{tab:frozen-language-checkpoints}
\small
\setlength{\tabcolsep}{4pt}
\resizebox{\linewidth}{!}{%
\begin{tabular}{lll}
\toprule
Model & Checkpoint & Revision \\
\midrule
BERT~\citep{devlin2019bert} & \texttt{google-bert/bert-base-uncased} & \texttt{86b5e0934494} \\
RoBERTa~\citep{liu2019roberta} & \texttt{FacebookAI/roberta-base} & \texttt{e2da8e2f811d} \\
ModernBERT~\citep{warner2024modernbert} & \texttt{answerdotai/ModernBERT-base} & \texttt{8949b909ec90} \\
DistilBERT~\citep{sanh2019distilbert} & \texttt{distilbert/distilbert-base-uncased} & \texttt{12040accade4} \\
ELECTRA~\citep{clark2020electra} & \texttt{google/electra-small-discriminator} & \texttt{fa8239aadc09} \\
DeBERTa-v3~\citep{he2023debertav3} & \texttt{microsoft/deberta-v3-base} & \texttt{8ccc9b6f3619} \\
SmolLM2~\citep{benallal2025smollm2} & \texttt{HuggingFaceTB/SmolLM2-135M} & \texttt{93efa2f097d5} \\
\bottomrule
\end{tabular}}
\end{table}

\paragraph{Data splits and input construction.}
CLINC150 uses all 150 in-scope classes and official training, validation,
and test partitions. BANKING77 uses its official test set, with a fixed
approximately $20\%$ per-class validation holdout from training
(seed 20261122). For GLUE, the official labeled validation sets are held out
for final evaluation; probe-validation examples are drawn only from the
original training split (seed 20261206), stratified for classification.
Retained probe-training and validation sets are capped at 20,000 and
5,000 examples, respectively; final evaluation is not subsampled.
Table~\ref{tab:frozen-language-splits} gives the resulting counts.
These are frozen-probe evaluations, not official GLUE test-server scores
or full-data fine-tuning results.

\begin{table}[htbp]
\centering
\caption{Split sizes for frozen language-model probing. GLUE final evaluation
uses the official labeled validation split, including matched MNLI.}
\label{tab:frozen-language-splits}
\small
\begin{tabular}{lrrr}
\toprule
Dataset & Probe training & Probe validation & Final evaluation \\
\midrule
CLINC150 & 15000 & 3000 & 4500 \\
BANKING77 & 8005 & 1998 & 3080 \\
SST-2 & 20000 & 5000 & 872 \\
CoLA & 6840 & 1711 & 1043 \\
MNLI matched & 20000 & 5000 & 9815 \\
STS-B & 4599 & 1150 & 1500 \\
\bottomrule
\end{tabular}
\end{table}

Inputs are truncated to 128 tokens. MNLI jointly encodes premise and
hypothesis using each encoder's native paired-input format; SmolLM2 uses
\texttt{Premise: \{premise\}} followed by a newline and
\texttt{Hypothesis: \{hypothesis\}}. STS-B sentences are encoded separately;
for representations $u$ and $v$, the Ridge input concatenates
$[u,v,|u-v|,u\odot v]$. Pretrained and random encoders share all preprocessing.
Mean pooling averages final-layer content-token states, excluding special
tokens and padding. Special-token extraction uses the final hidden state
at \texttt{[CLS]} or RoBERTa's \texttt{<s>}, without an additional pooler.
For the causal SmolLM2 model, we instead use the last content token,
with right padding, attention masking, and no appended EOS token.

\paragraph{Probes, selection, and reporting.}
Dense features are standardized using probe-training statistics only.
Classification uses L2-regularized logistic regression with
$C\in\{0.01,0.1,1,10\}$, selected by validation accuracy except on CoLA,
which uses validation MCC. STS-B uses Ridge regression with
$\alpha\in\{0.01,0.1,1,10,100,1000\}$, selected by minimum validation MAE.
Ties select the first, smallest regularization-grid value.
The two main figures use fixed extraction methods, without test-based
pooling selection. Accuracy and MCC are multiplied by 100 for display;
STS-B heatmaps display unscaled negative MAE so that larger values are
better in every column; numerical MAEs elsewhere retain their original sign.
Negation leaves the SD unchanged. Random scores report the mean and sample SD over five
initializations; a single pretrained checkpoint supplies no pretrained-seed SD.
A descriptive random win requires the seed-averaged random score to exceed
the pretrained score by more than $0.01$ for accuracy or MCC. For MAE, we
compute $100(1-\mathrm{MAE}_{\rm pretrained}/\mathrm{MAE}_{\rm random})$
for each random seed and require its average to be below $-1\%$.
Comparisons across model families also reflect different tokenizers,
pretraining corpora, parameter counts, and training budgets.

\FloatBarrier

\section{Extended empirical results}
\paragraph{Reporting conventions.}
Unless stated otherwise, we use the same splits and evaluation protocols as in the main paper. Vision and event-sequence experiments use three seeds, and regression experiments use five. Standard deviations describe variability across the indicated seeds or settings, not confidence intervals. Rare-target MAE for time series measures forecasting error within marked intervals rather than anomaly-detection performance.

\subsection{Expanded loss counts}
\label{app:expanded-counts}
Tables~\ref{tab:vision-expanded} and~\ref{tab:regression-expanded} break down the main-text counts by category, encoder, and dataset. The left block reports classification or common targets and the right block anomaly or rare targets.

\begin{table}[t]
\centering
\caption{Expanded VisA loss counts for balanced accuracy (left)
and anomaly AP (right). Cells report $n/N$ settings where random
features outperform SSL by more than $1\%$,
after averaging three seeds. ValBest selects by validation score and
Oracle by test score. ERank and CER maximize rank over
checkpoints at epochs $\geq10$.
Light blue marks cells with at least one random win.}

\label{tab:vision-expanded}
\small\setlength{\tabcolsep}{3pt}
\resizebox{\linewidth}{!}{%
\begin{tabular}{llrrrrrrrrrrrr}
\toprule
 &  & \multicolumn{6}{c}{Balanced accuracy} & \multicolumn{6}{c}{Anomaly AP} \\
\cmidrule(lr){3-8}\cmidrule(lr){9-14}
Category & Encoder & Final & ValBest & Oracle & Loss & Rank & CER & Final & ValBest & Oracle & Loss & Rank & CER \\
\midrule
\multicolumn{14}{c}{\textbf{Linear}} \\
\midrule
candle & ResNet-18 & \cellcolor{randomLossHighlight} 3/9 & \cellcolor{randomLossHighlight} 1/9 & 0/9 & \cellcolor{randomLossHighlight} 3/9 & \cellcolor{randomLossHighlight} 2/9 & \cellcolor{randomLossHighlight} 6/9 & \cellcolor{randomLossHighlight} 6/9 & \cellcolor{randomLossHighlight} 2/9 & \cellcolor{randomLossHighlight} 1/9 & \cellcolor{randomLossHighlight} 3/9 & \cellcolor{randomLossHighlight} 3/9 & \cellcolor{randomLossHighlight} 2/9 \\
capsules & ResNet-18 & \cellcolor{randomLossHighlight} 9/9 & \cellcolor{randomLossHighlight} 7/9 & 0/9 & \cellcolor{randomLossHighlight} 9/9 & \cellcolor{randomLossHighlight} 7/9 & \cellcolor{randomLossHighlight} 8/9 & \cellcolor{randomLossHighlight} 9/9 & \cellcolor{randomLossHighlight} 7/9 & \cellcolor{randomLossHighlight} 3/9 & \cellcolor{randomLossHighlight} 9/9 & \cellcolor{randomLossHighlight} 8/9 & \cellcolor{randomLossHighlight} 8/9 \\
cashew & ResNet-18 & \cellcolor{randomLossHighlight} 6/9 & 0/9 & 0/9 & \cellcolor{randomLossHighlight} 6/9 & \cellcolor{randomLossHighlight} 6/9 & \cellcolor{randomLossHighlight} 5/9 & \cellcolor{randomLossHighlight} 4/9 & \cellcolor{randomLossHighlight} 4/9 & 0/9 & \cellcolor{randomLossHighlight} 4/9 & \cellcolor{randomLossHighlight} 4/9 & 0/9 \\
chewinggum & ResNet-18 & \cellcolor{randomLossHighlight} 2/9 & \cellcolor{randomLossHighlight} 1/9 & 0/9 & \cellcolor{randomLossHighlight} 2/9 & \cellcolor{randomLossHighlight} 1/9 & \cellcolor{randomLossHighlight} 1/9 & \cellcolor{randomLossHighlight} 2/9 & 0/9 & 0/9 & \cellcolor{randomLossHighlight} 1/9 & 0/9 & 0/9 \\
fryum & ResNet-18 & 0/9 & 0/9 & 0/9 & 0/9 & 0/9 & 0/9 & 0/9 & 0/9 & 0/9 & 0/9 & 0/9 & 0/9 \\
pcb1 & ResNet-18 & 0/9 & 0/9 & 0/9 & \cellcolor{randomLossHighlight} 1/9 & 0/9 & 0/9 & 0/9 & 0/9 & 0/9 & 0/9 & 0/9 & 0/9 \\
All categories & ResNet-18 & \cellcolor{randomLossHighlight} 20/54 & \cellcolor{randomLossHighlight} 9/54 & 0/54 & \cellcolor{randomLossHighlight} 21/54 & \cellcolor{randomLossHighlight} 16/54 & \cellcolor{randomLossHighlight} 20/54 & \cellcolor{randomLossHighlight} 21/54 & \cellcolor{randomLossHighlight} 13/54 & \cellcolor{randomLossHighlight} 4/54 & \cellcolor{randomLossHighlight} 17/54 & \cellcolor{randomLossHighlight} 15/54 & \cellcolor{randomLossHighlight} 10/54 \\
candle & DeiT-Tiny & \cellcolor{randomLossHighlight} 5/9 & 0/9 & 0/9 & \cellcolor{randomLossHighlight} 6/9 & \cellcolor{randomLossHighlight} 6/9 & \cellcolor{randomLossHighlight} 6/9 & \cellcolor{randomLossHighlight} 5/9 & 0/9 & 0/9 & \cellcolor{randomLossHighlight} 4/9 & \cellcolor{randomLossHighlight} 4/9 & \cellcolor{randomLossHighlight} 4/9 \\
capsules & DeiT-Tiny & \cellcolor{randomLossHighlight} 1/9 & 0/9 & 0/9 & \cellcolor{randomLossHighlight} 2/9 & \cellcolor{randomLossHighlight} 2/9 & \cellcolor{randomLossHighlight} 1/9 & \cellcolor{randomLossHighlight} 4/9 & \cellcolor{randomLossHighlight} 2/9 & 0/9 & \cellcolor{randomLossHighlight} 5/9 & \cellcolor{randomLossHighlight} 3/9 & \cellcolor{randomLossHighlight} 3/9 \\
cashew & DeiT-Tiny & \cellcolor{randomLossHighlight} 3/9 & 0/9 & 0/9 & \cellcolor{randomLossHighlight} 1/9 & \cellcolor{randomLossHighlight} 2/9 & \cellcolor{randomLossHighlight} 5/9 & 0/9 & 0/9 & 0/9 & 0/9 & 0/9 & 0/9 \\
chewinggum & DeiT-Tiny & \cellcolor{randomLossHighlight} 8/9 & \cellcolor{randomLossHighlight} 8/9 & 0/9 & \cellcolor{randomLossHighlight} 8/9 & \cellcolor{randomLossHighlight} 8/9 & \cellcolor{randomLossHighlight} 6/9 & \cellcolor{randomLossHighlight} 8/9 & \cellcolor{randomLossHighlight} 8/9 & \cellcolor{randomLossHighlight} 3/9 & \cellcolor{randomLossHighlight} 8/9 & \cellcolor{randomLossHighlight} 8/9 & \cellcolor{randomLossHighlight} 6/9 \\
fryum & DeiT-Tiny & \cellcolor{randomLossHighlight} 3/9 & 0/9 & 0/9 & \cellcolor{randomLossHighlight} 4/9 & \cellcolor{randomLossHighlight} 6/9 & \cellcolor{randomLossHighlight} 5/9 & \cellcolor{randomLossHighlight} 6/9 & 0/9 & 0/9 & \cellcolor{randomLossHighlight} 3/9 & \cellcolor{randomLossHighlight} 7/9 & \cellcolor{randomLossHighlight} 5/9 \\
pcb1 & DeiT-Tiny & 0/9 & 0/9 & 0/9 & 0/9 & 0/9 & 0/9 & \cellcolor{randomLossHighlight} 1/9 & 0/9 & 0/9 & 0/9 & \cellcolor{randomLossHighlight} 1/9 & 0/9 \\
All categories & DeiT-Tiny & \cellcolor{randomLossHighlight} 20/54 & \cellcolor{randomLossHighlight} 8/54 & 0/54 & \cellcolor{randomLossHighlight} 21/54 & \cellcolor{randomLossHighlight} 24/54 & \cellcolor{randomLossHighlight} 23/54 & \cellcolor{randomLossHighlight} 24/54 & \cellcolor{randomLossHighlight} 10/54 & \cellcolor{randomLossHighlight} 3/54 & \cellcolor{randomLossHighlight} 20/54 & \cellcolor{randomLossHighlight} 23/54 & \cellcolor{randomLossHighlight} 18/54 \\
All categories & All encoders & \cellcolor{randomLossHighlight} 40/108 & \cellcolor{randomLossHighlight} 17/108 & 0/108 & \cellcolor{randomLossHighlight} 42/108 & \cellcolor{randomLossHighlight} 40/108 & \cellcolor{randomLossHighlight} 43/108 & \cellcolor{randomLossHighlight} 45/108 & \cellcolor{randomLossHighlight} 23/108 & \cellcolor{randomLossHighlight} 7/108 & \cellcolor{randomLossHighlight} 37/108 & \cellcolor{randomLossHighlight} 38/108 & \cellcolor{randomLossHighlight} 28/108 \\
\midrule
\multicolumn{14}{c}{\textbf{LightGBM}} \\
\midrule
candle & ResNet-18 & \cellcolor{randomLossHighlight} 4/9 & 0/9 & 0/9 & \cellcolor{randomLossHighlight} 4/9 & \cellcolor{randomLossHighlight} 3/9 & \cellcolor{randomLossHighlight} 5/9 & \cellcolor{randomLossHighlight} 9/9 & \cellcolor{randomLossHighlight} 7/9 & \cellcolor{randomLossHighlight} 2/9 & \cellcolor{randomLossHighlight} 9/9 & \cellcolor{randomLossHighlight} 8/9 & \cellcolor{randomLossHighlight} 8/9 \\
capsules & ResNet-18 & \cellcolor{randomLossHighlight} 9/9 & \cellcolor{randomLossHighlight} 6/9 & \cellcolor{randomLossHighlight} 1/9 & \cellcolor{randomLossHighlight} 9/9 & \cellcolor{randomLossHighlight} 9/9 & \cellcolor{randomLossHighlight} 9/9 & \cellcolor{randomLossHighlight} 9/9 & \cellcolor{randomLossHighlight} 7/9 & \cellcolor{randomLossHighlight} 1/9 & \cellcolor{randomLossHighlight} 9/9 & \cellcolor{randomLossHighlight} 8/9 & \cellcolor{randomLossHighlight} 7/9 \\
cashew & ResNet-18 & \cellcolor{randomLossHighlight} 3/9 & 0/9 & 0/9 & \cellcolor{randomLossHighlight} 2/9 & \cellcolor{randomLossHighlight} 2/9 & 0/9 & \cellcolor{randomLossHighlight} 4/9 & 0/9 & 0/9 & \cellcolor{randomLossHighlight} 3/9 & \cellcolor{randomLossHighlight} 2/9 & 0/9 \\
chewinggum & ResNet-18 & \cellcolor{randomLossHighlight} 2/9 & \cellcolor{randomLossHighlight} 2/9 & 0/9 & \cellcolor{randomLossHighlight} 2/9 & \cellcolor{randomLossHighlight} 3/9 & \cellcolor{randomLossHighlight} 2/9 & 0/9 & 0/9 & 0/9 & \cellcolor{randomLossHighlight} 2/9 & 0/9 & 0/9 \\
fryum & ResNet-18 & \cellcolor{randomLossHighlight} 1/9 & 0/9 & 0/9 & \cellcolor{randomLossHighlight} 1/9 & \cellcolor{randomLossHighlight} 2/9 & 0/9 & 0/9 & 0/9 & 0/9 & 0/9 & 0/9 & 0/9 \\
pcb1 & ResNet-18 & \cellcolor{randomLossHighlight} 2/9 & 0/9 & 0/9 & \cellcolor{randomLossHighlight} 2/9 & 0/9 & 0/9 & \cellcolor{randomLossHighlight} 3/9 & 0/9 & 0/9 & \cellcolor{randomLossHighlight} 3/9 & 0/9 & 0/9 \\
All categories & ResNet-18 & \cellcolor{randomLossHighlight} 21/54 & \cellcolor{randomLossHighlight} 8/54 & \cellcolor{randomLossHighlight} 1/54 & \cellcolor{randomLossHighlight} 20/54 & \cellcolor{randomLossHighlight} 19/54 & \cellcolor{randomLossHighlight} 16/54 & \cellcolor{randomLossHighlight} 25/54 & \cellcolor{randomLossHighlight} 14/54 & \cellcolor{randomLossHighlight} 3/54 & \cellcolor{randomLossHighlight} 26/54 & \cellcolor{randomLossHighlight} 18/54 & \cellcolor{randomLossHighlight} 15/54 \\
candle & DeiT-Tiny & \cellcolor{randomLossHighlight} 3/9 & 0/9 & 0/9 & \cellcolor{randomLossHighlight} 2/9 & \cellcolor{randomLossHighlight} 2/9 & \cellcolor{randomLossHighlight} 5/9 & \cellcolor{randomLossHighlight} 6/9 & \cellcolor{randomLossHighlight} 4/9 & 0/9 & \cellcolor{randomLossHighlight} 6/9 & \cellcolor{randomLossHighlight} 7/9 & \cellcolor{randomLossHighlight} 6/9 \\
capsules & DeiT-Tiny & \cellcolor{randomLossHighlight} 7/9 & \cellcolor{randomLossHighlight} 5/9 & 0/9 & \cellcolor{randomLossHighlight} 6/9 & \cellcolor{randomLossHighlight} 7/9 & \cellcolor{randomLossHighlight} 8/9 & \cellcolor{randomLossHighlight} 2/9 & 0/9 & 0/9 & \cellcolor{randomLossHighlight} 1/9 & \cellcolor{randomLossHighlight} 2/9 & \cellcolor{randomLossHighlight} 1/9 \\
cashew & DeiT-Tiny & \cellcolor{randomLossHighlight} 8/9 & \cellcolor{randomLossHighlight} 2/9 & 0/9 & \cellcolor{randomLossHighlight} 8/9 & \cellcolor{randomLossHighlight} 8/9 & \cellcolor{randomLossHighlight} 9/9 & 0/9 & \cellcolor{randomLossHighlight} 1/9 & 0/9 & 0/9 & 0/9 & 0/9 \\
chewinggum & DeiT-Tiny & 0/9 & 0/9 & 0/9 & 0/9 & 0/9 & 0/9 & \cellcolor{randomLossHighlight} 3/9 & 0/9 & 0/9 & \cellcolor{randomLossHighlight} 1/9 & 0/9 & 0/9 \\
fryum & DeiT-Tiny & \cellcolor{randomLossHighlight} 6/9 & \cellcolor{randomLossHighlight} 2/9 & 0/9 & \cellcolor{randomLossHighlight} 5/9 & \cellcolor{randomLossHighlight} 7/9 & \cellcolor{randomLossHighlight} 7/9 & \cellcolor{randomLossHighlight} 9/9 & \cellcolor{randomLossHighlight} 3/9 & 0/9 & \cellcolor{randomLossHighlight} 9/9 & \cellcolor{randomLossHighlight} 9/9 & \cellcolor{randomLossHighlight} 9/9 \\
pcb1 & DeiT-Tiny & \cellcolor{randomLossHighlight} 1/9 & 0/9 & 0/9 & \cellcolor{randomLossHighlight} 1/9 & \cellcolor{randomLossHighlight} 3/9 & \cellcolor{randomLossHighlight} 1/9 & \cellcolor{randomLossHighlight} 2/9 & \cellcolor{randomLossHighlight} 1/9 & 0/9 & \cellcolor{randomLossHighlight} 1/9 & \cellcolor{randomLossHighlight} 3/9 & \cellcolor{randomLossHighlight} 2/9 \\
All categories & DeiT-Tiny & \cellcolor{randomLossHighlight} 25/54 & \cellcolor{randomLossHighlight} 9/54 & 0/54 & \cellcolor{randomLossHighlight} 22/54 & \cellcolor{randomLossHighlight} 27/54 & \cellcolor{randomLossHighlight} 30/54 & \cellcolor{randomLossHighlight} 22/54 & \cellcolor{randomLossHighlight} 9/54 & 0/54 & \cellcolor{randomLossHighlight} 18/54 & \cellcolor{randomLossHighlight} 21/54 & \cellcolor{randomLossHighlight} 18/54 \\
All categories & All encoders & \cellcolor{randomLossHighlight} 46/108 & \cellcolor{randomLossHighlight} 17/108 & \cellcolor{randomLossHighlight} 1/108 & \cellcolor{randomLossHighlight} 42/108 & \cellcolor{randomLossHighlight} 46/108 & \cellcolor{randomLossHighlight} 46/108 & \cellcolor{randomLossHighlight} 47/108 & \cellcolor{randomLossHighlight} 23/108 & \cellcolor{randomLossHighlight} 3/108 & \cellcolor{randomLossHighlight} 44/108 & \cellcolor{randomLossHighlight} 39/108 & \cellcolor{randomLossHighlight} 33/108 \\
\bottomrule
\end{tabular}
}
\end{table}

\begin{table}[t]
\centering
\caption{Expanded regression loss counts for common targets (left)
and rare targets (right), using plain encoders. Cells report $n/N$
settings where random features outperform SSL by more than 1\%
in relative MAE, after averaging five paired seeds.
ValBest minimizes overall validation MAE.
Oracle minimizes test MAE separately for each target group.
ERank and CER maximize rank over checkpoints at epochs $\geq10$.
Light blue marks cells with at least one random win.}

\label{tab:regression-expanded}
\small\setlength{\tabcolsep}{3pt}
\resizebox{\linewidth}{!}{%
\begin{tabular}{lrrrrrrrrrrrr}
\toprule
 & \multicolumn{6}{c}{Normal/common targets} & \multicolumn{6}{c}{Anomaly/rare targets} \\
\cmidrule(lr){2-7}\cmidrule(lr){8-13}
Dataset & Final & ValBest & Oracle & Loss & Rank & CER & Final & ValBest & Oracle & Loss & Rank & CER \\
\midrule
\multicolumn{13}{c}{\textbf{Linear}} \\
\midrule
Superconductivity & \cellcolor{randomLossHighlight} 1/6 & 0/6 & 0/6 & \cellcolor{randomLossHighlight} 1/6 & \cellcolor{randomLossHighlight} 1/6 & \cellcolor{randomLossHighlight} 1/6 & \cellcolor{randomLossHighlight} 1/6 & 0/6 & 0/6 & \cellcolor{randomLossHighlight} 1/6 & \cellcolor{randomLossHighlight} 1/6 & \cellcolor{randomLossHighlight} 1/6 \\
FD001 & \cellcolor{randomLossHighlight} 1/6 & 0/6 & 0/6 & \cellcolor{randomLossHighlight} 1/6 & \cellcolor{randomLossHighlight} 1/6 & \cellcolor{randomLossHighlight} 1/6 & \cellcolor{randomLossHighlight} 2/6 & 0/6 & 0/6 & \cellcolor{randomLossHighlight} 2/6 & \cellcolor{randomLossHighlight} 2/6 & \cellcolor{randomLossHighlight} 2/6 \\
UCR001 & \cellcolor{randomLossHighlight} 4/6 & \cellcolor{randomLossHighlight} 4/6 & \cellcolor{randomLossHighlight} 4/6 & \cellcolor{randomLossHighlight} 4/6 & \cellcolor{randomLossHighlight} 4/6 & \cellcolor{randomLossHighlight} 4/6 & \cellcolor{randomLossHighlight} 3/6 & \cellcolor{randomLossHighlight} 3/6 & 0/6 & \cellcolor{randomLossHighlight} 3/6 & \cellcolor{randomLossHighlight} 3/6 & \cellcolor{randomLossHighlight} 3/6 \\
UCR150 & \cellcolor{randomLossHighlight} 4/6 & 0/6 & 0/6 & \cellcolor{randomLossHighlight} 4/6 & \cellcolor{randomLossHighlight} 4/6 & \cellcolor{randomLossHighlight} 4/6 & \cellcolor{randomLossHighlight} 5/6 & \cellcolor{randomLossHighlight} 5/6 & 0/6 & \cellcolor{randomLossHighlight} 5/6 & \cellcolor{randomLossHighlight} 6/6 & \cellcolor{randomLossHighlight} 5/6 \\
All primary & \cellcolor{randomLossHighlight} 10/24 & \cellcolor{randomLossHighlight} 4/24 & \cellcolor{randomLossHighlight} 4/24 & \cellcolor{randomLossHighlight} 10/24 & \cellcolor{randomLossHighlight} 10/24 & \cellcolor{randomLossHighlight} 10/24 & \cellcolor{randomLossHighlight} 11/24 & \cellcolor{randomLossHighlight} 8/24 & 0/24 & \cellcolor{randomLossHighlight} 11/24 & \cellcolor{randomLossHighlight} 12/24 & \cellcolor{randomLossHighlight} 11/24 \\
\midrule
\multicolumn{13}{c}{\textbf{LightGBM}} \\
\midrule
Superconductivity & \cellcolor{randomLossHighlight} 4/6 & \cellcolor{randomLossHighlight} 1/6 & 0/6 & \cellcolor{randomLossHighlight} 4/6 & \cellcolor{randomLossHighlight} 4/6 & \cellcolor{randomLossHighlight} 4/6 & \cellcolor{randomLossHighlight} 4/6 & \cellcolor{randomLossHighlight} 2/6 & 0/6 & \cellcolor{randomLossHighlight} 4/6 & \cellcolor{randomLossHighlight} 4/6 & \cellcolor{randomLossHighlight} 4/6 \\
FD001 & \cellcolor{randomLossHighlight} 1/6 & 0/6 & 0/6 & \cellcolor{randomLossHighlight} 1/6 & \cellcolor{randomLossHighlight} 1/6 & \cellcolor{randomLossHighlight} 1/6 & 0/6 & 0/6 & 0/6 & 0/6 & \cellcolor{randomLossHighlight} 1/6 & \cellcolor{randomLossHighlight} 1/6 \\
UCR001 & \cellcolor{randomLossHighlight} 4/6 & \cellcolor{randomLossHighlight} 4/6 & \cellcolor{randomLossHighlight} 3/6 & \cellcolor{randomLossHighlight} 4/6 & \cellcolor{randomLossHighlight} 4/6 & \cellcolor{randomLossHighlight} 4/6 & \cellcolor{randomLossHighlight} 1/6 & \cellcolor{randomLossHighlight} 1/6 & 0/6 & \cellcolor{randomLossHighlight} 1/6 & \cellcolor{randomLossHighlight} 1/6 & \cellcolor{randomLossHighlight} 1/6 \\
UCR150 & \cellcolor{randomLossHighlight} 4/6 & \cellcolor{randomLossHighlight} 2/6 & 0/6 & \cellcolor{randomLossHighlight} 4/6 & \cellcolor{randomLossHighlight} 4/6 & \cellcolor{randomLossHighlight} 4/6 & \cellcolor{randomLossHighlight} 5/6 & \cellcolor{randomLossHighlight} 5/6 & 0/6 & \cellcolor{randomLossHighlight} 5/6 & \cellcolor{randomLossHighlight} 5/6 & \cellcolor{randomLossHighlight} 5/6 \\
All primary & \cellcolor{randomLossHighlight} 13/24 & \cellcolor{randomLossHighlight} 7/24 & \cellcolor{randomLossHighlight} 3/24 & \cellcolor{randomLossHighlight} 13/24 & \cellcolor{randomLossHighlight} 13/24 & \cellcolor{randomLossHighlight} 13/24 & \cellcolor{randomLossHighlight} 10/24 & \cellcolor{randomLossHighlight} 8/24 & 0/24 & \cellcolor{randomLossHighlight} 10/24 & \cellcolor{randomLossHighlight} 11/24 & \cellcolor{randomLossHighlight} 11/24 \\
\bottomrule
\end{tabular}
}
\end{table}

\FloatBarrier
\subsection{Absolute random baselines and SSL gains}
\label{app:performance}
Tables~\ref{tab:vision-performance} and~\ref{tab:regression-performance} report absolute random-feature performance alongside gains from SSL. Vision gains are absolute score differences (\%); regression gains are relative MAE reductions. Positive values favor SSL.

\begin{table}[t]
\centering
\caption{Vision performance: absolute random-feature scores (\%) and SSL gains (\%). Balanced accuracy and anomaly AP are reported separately. Entries are mean $\pm$ sample SD across six category means; each category averages nine recipes and three seeds. SD describes category heterogeneity, not a confidence interval. ValBest selects by validation score and Oracle by test score; CER is centered RankMe.}
\label{tab:vision-performance}
\small\setlength{\tabcolsep}{3pt}
\resizebox{\linewidth}{!}{%
\begin{tabular}{llrrrrrrr}
\toprule
Encoder & Metric & Random & $\Delta$ final & $\Delta$ ValBest & $\Delta$ Oracle & $\Delta$ loss & $\Delta$ RankMe & $\Delta$ CER \\
\midrule
\multicolumn{9}{c}{\textbf{Linear}} \\
\midrule
ResNet-18 & Balanced accuracy & $73.00 \pm 7.75$ & $+1.01 \pm 6.20$ & $+5.03 \pm 5.52$ & $+9.07 \pm 6.10$ & $+0.99 \pm 6.04$ & $+1.68 \pm 5.17$ & $+0.67 \pm 4.71$ \\
ResNet-18 & Anomaly AP & $64.51 \pm 18.65$ & $+1.97 \pm 10.58$ & $+5.81 \pm 8.88$ & $+10.99 \pm 9.37$ & $+2.52 \pm 10.99$ & $+4.57 \pm 9.04$ & $+3.64 \pm 8.47$ \\
DeiT-Tiny & Balanced accuracy & $70.24 \pm 6.96$ & $+0.64 \pm 4.31$ & $+4.64 \pm 4.55$ & $+8.70 \pm 4.03$ & $+0.87 \pm 3.94$ & $+0.43 \pm 3.63$ & $-0.17 \pm 3.81$ \\
DeiT-Tiny & Anomaly AP & $62.30 \pm 16.57$ & $-0.22 \pm 4.37$ & $+4.63 \pm 5.74$ & $+9.46 \pm 5.61$ & $+1.35 \pm 4.26$ & $-0.03 \pm 3.61$ & $+0.48 \pm 3.14$ \\
\midrule
\multicolumn{9}{c}{\textbf{LightGBM}} \\
\midrule
ResNet-18 & Balanced accuracy & $69.67 \pm 6.34$ & $+0.70 \pm 5.29$ & $+5.86 \pm 6.56$ & $+10.39 \pm 6.30$ & $+0.76 \pm 5.29$ & $+1.74 \pm 4.17$ & $+1.68 \pm 4.46$ \\
ResNet-18 & Anomaly AP & $59.56 \pm 20.65$ & $+0.67 \pm 10.38$ & $+6.20 \pm 8.95$ & $+11.51 \pm 9.21$ & $+1.19 \pm 10.02$ & $+3.23 \pm 8.72$ & $+3.88 \pm 8.01$ \\
DeiT-Tiny & Balanced accuracy & $69.60 \pm 9.52$ & $-1.02 \pm 3.97$ & $+3.69 \pm 3.26$ & $+8.37 \pm 3.41$ & $-0.89 \pm 4.18$ & $-1.15 \pm 4.14$ & $-1.08 \pm 5.27$ \\
DeiT-Tiny & Anomaly AP & $56.88 \pm 21.62$ & $-3.24 \pm 9.01$ & $+3.06 \pm 2.94$ & $+10.38 \pm 3.22$ & $-0.60 \pm 6.29$ & $-2.09 \pm 6.34$ & $-0.70 \pm 6.97$ \\
\bottomrule
\end{tabular}
}
\end{table}

\begin{table}[t]
\centering
\begingroup
\let\normalsize\small
\caption{Random-feature MAE and relative SSL gains (\%) for plain
encoders, evaluated separately for common and rare targets.
Results show mean $\pm$ SD across five seeds, averaging six
SSL recipes per seed. Gains are computed relative to each
seed's random baseline; positive values favor SSL.
ValBest minimizes overall validation MAE.
Oracle minimizes test MAE separately for each target group.}

\label{tab:regression-performance}
\endgroup
\small\setlength{\tabcolsep}{3pt}
\resizebox{\linewidth}{!}{%
\begin{tabular}{llrrrrrrr}
\toprule
Dataset & Group & Random & $\Delta$ final & $\Delta$ ValBest & $\Delta$ Oracle & $\Delta$ loss & $\Delta$ ERank & $\Delta$ CER \\
\midrule
\multicolumn{9}{c}{\textbf{Linear}} \\
\midrule
Superconductivity & Common & $13.7 \pm 0.3$ & $+6.92 \pm 2.14$ & $+9.08 \pm 1.92$ & $+9.23 \pm 2.04$ & $+6.92 \pm 2.14$ & $+5.54 \pm 2.21$ & $+5.54 \pm 2.21$ \\
Superconductivity & Rare & $31 \pm 1.7$ & $+8.53 \pm 4.94$ & $+11.16 \pm 4.57$ & $+13.07 \pm 4.16$ & $+8.53 \pm 4.94$ & $+7.63 \pm 4.19$ & $+7.63 \pm 4.19$ \\
FD001 & Common & $13.6 \pm 0.13$ & $+5.69 \pm 1.04$ & $+9.15 \pm 0.66$ & $+9.49 \pm 0.51$ & $+5.69 \pm 1.04$ & $+0.97 \pm 0.65$ & $+1.50 \pm 0.50$ \\
FD001 & Rare & $11 \pm 1.4$ & $+8.84 \pm 11.96$ & $+19.13 \pm 8.01$ & $+22.45 \pm 7.43$ & $+8.84 \pm 11.96$ & $-0.95 \pm 9.97$ & $+0.30 \pm 9.10$ \\
UCR001 & Common & $22.8 \pm 1.2$ & $-23.16 \pm 7.49$ & $-0.02 \pm 2.86$ & $+0.52 \pm 3.13$ & $-23.16 \pm 7.49$ & $-23.16 \pm 7.49$ & $-23.16 \pm 7.49$ \\
UCR001 & Rare & $88.4 \pm 32$ & $-6.17 \pm 52.23$ & $+5.77 \pm 55.15$ & $+36.51 \pm 30.70$ & $-6.17 \pm 52.23$ & $-6.17 \pm 52.23$ & $-6.17 \pm 52.23$ \\
UCR150 & Common & $0.0106 \pm 0.00086$ & $-8.42 \pm 8.50$ & $+5.48 \pm 3.78$ & $+5.98 \pm 3.57$ & $-8.42 \pm 8.50$ & $-7.23 \pm 4.81$ & $-7.62 \pm 3.27$ \\
UCR150 & Rare & $0.00477 \pm 0.00096$ & $-36.76 \pm 53.29$ & $-3.33 \pm 11.04$ & $+9.52 \pm 8.13$ & $-36.76 \pm 53.29$ & $-20.17 \pm 24.71$ & $-17.40 \pm 19.86$ \\
\midrule
\multicolumn{9}{c}{\textbf{LightGBM}} \\
\midrule
Superconductivity & Common & $8.43 \pm 0.14$ & $-1.13 \pm 1.95$ & $+0.69 \pm 1.65$ & $+1.28 \pm 1.41$ & $-1.13 \pm 1.95$ & $-0.37 \pm 1.80$ & $-0.37 \pm 1.80$ \\
Superconductivity & Rare & $17.3 \pm 0.73$ & $-5.40 \pm 4.10$ & $+1.63 \pm 3.62$ & $+3.88 \pm 3.68$ & $-5.40 \pm 4.10$ & $-2.12 \pm 4.04$ & $-2.12 \pm 4.04$ \\
FD001 & Common & $12.1 \pm 0.13$ & $+1.69 \pm 1.07$ & $+2.74 \pm 1.39$ & $+3.56 \pm 0.93$ & $+1.69 \pm 1.07$ & $+1.64 \pm 0.60$ & $+1.67 \pm 0.81$ \\
FD001 & Rare & $7.77 \pm 0.53$ & $+6.01 \pm 5.18$ & $+9.49 \pm 7.03$ & $+14.32 \pm 5.29$ & $+6.01 \pm 5.18$ & $+2.85 \pm 4.50$ & $+3.11 \pm 4.53$ \\
UCR001 & Common & $23 \pm 1.2$ & $-7.84 \pm 3.53$ & $-1.26 \pm 4.59$ & $-0.38 \pm 3.84$ & $-7.84 \pm 3.53$ & $-7.84 \pm 3.53$ & $-7.84 \pm 3.53$ \\
UCR001 & Rare & $154 \pm 29$ & $+5.02 \pm 14.12$ & $+21.83 \pm 11.46$ & $+46.62 \pm 8.12$ & $+5.02 \pm 14.12$ & $+5.02 \pm 14.12$ & $+5.02 \pm 14.12$ \\
UCR150 & Common & $0.00987 \pm 0.00025$ & $-4.46 \pm 2.06$ & $+3.06 \pm 0.47$ & $+3.96 \pm 0.93$ & $-4.46 \pm 2.06$ & $-2.43 \pm 1.23$ & $-3.33 \pm 0.81$ \\
UCR150 & Rare & $0.00706 \pm 0.0019$ & $-23.44 \pm 32.01$ & $-8.63 \pm 24.93$ & $+10.40 \pm 17.74$ & $-23.44 \pm 32.01$ & $-7.99 \pm 18.36$ & $-8.17 \pm 11.74$ \\
\bottomrule
\end{tabular}
}
\end{table}

\FloatBarrier
\section{Baseline and probe comparisons}
\subsection{Comparison with raw and random Fourier features}
\label{sec:input-baselines}
\label{app:raw-rff-comparison}
\label{app:input-baselines}
We compare random neural features with RFF and, for regression, raw inputs using the same splits and probe families. VisA images are resized to $224\times224$ with fixed channel normalization; all 4,709 selected images match the supplied SHA-256 hashes. RFF bandwidth is selected from three multipliers of a training-only median-distance estimate, using validation AP for vision and group-weighted validation MAE for regression. Probe settings and threshold selection follow the original protocols. RFF uses three feature seeds for vision and five for regression. The RFF comparisons use LightGBM 4.5.0, whereas the supplied vision protocol reports 4.6.0; the prescribed image grids and selection rules match.

\begin{figure*}[t]
\centering
\includegraphics[width=\textwidth]{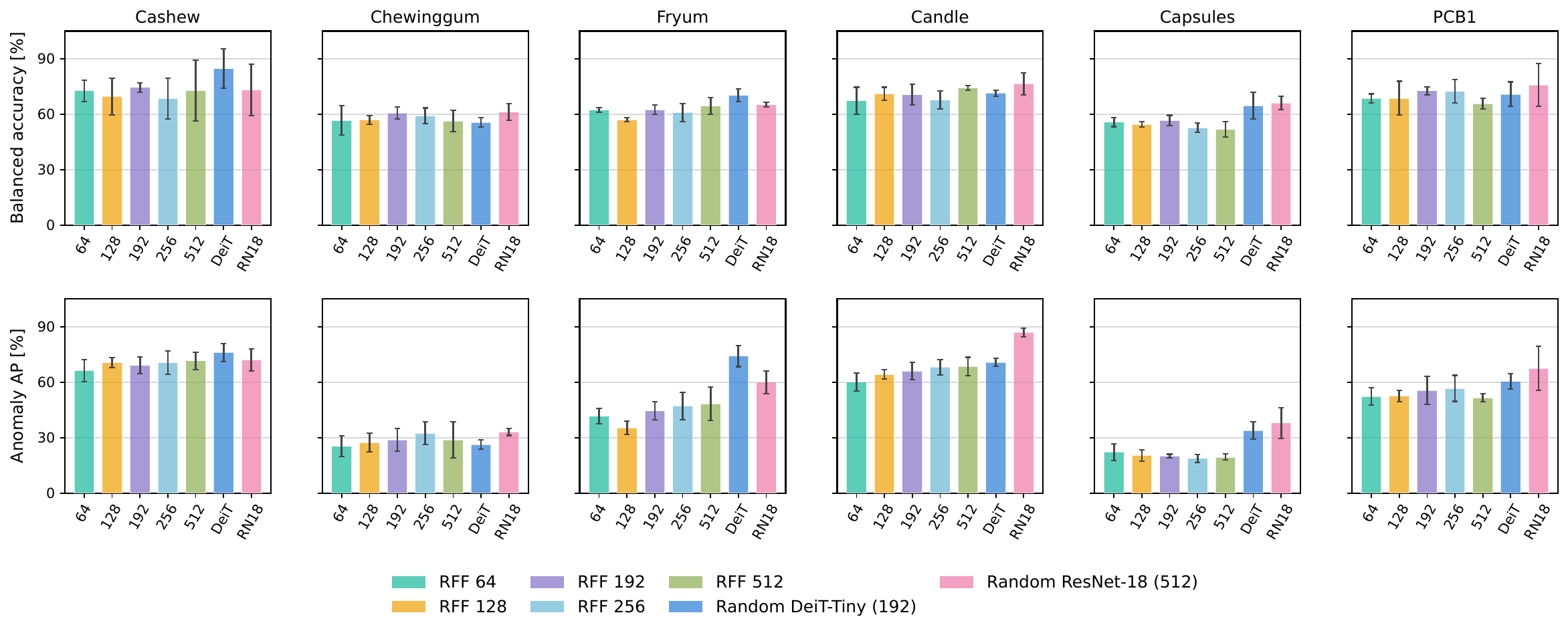}
\caption{RFF versus random image encoders with LightGBM probes on six VisA categories. Rows show balanced accuracy and anomaly AP. RFF widths are 64, 128, 192, 256, and 512; DeiT-Tiny and ResNet-18 have 192 and 512 features. Bars show mean test scores with $\pm1$ sample SD across three seeds. RFF widths share projection draws within each seed; bandwidth and probe hyperparameters are validation-selected.}
\label{fig:vision-random-bars-lightgbm}
\end{figure*}

Figure~\ref{fig:vision-random-bars-lightgbm} repeats the dimensionality
comparison from Section~\ref{sec:feature-dimensionality} with LightGBM
probes. For regression, Table~\ref{tab:input-baselines-absolute} shows that raw inputs are particularly competitive in forecasting, while the relative performance of RFF and random neural features varies across datasets and probes. No feature family is consistently superior.

\begin{table}[t]
\centering
\begingroup
\let\normalsize\small
\caption{Absolute test MAE for the raw-input, RFF, and random neural features used in Appendix~\ref{app:raw-rff-comparison}. Lower is better. RFF and random-encoder entries give means $\pm$ sample SD across five feature/training seeds; raw-input probes have one deterministic result and therefore no seed SD. FD001 errors are averaged within engine before averaging engines; other datasets retain the original evaluation weighting. Splits, common/rare groups, and validation selection follow the existing controlled experiment. Dimensions differ only for raw tabular inputs. These results concern regression, including forecasting inside marked rare intervals.}
\label{tab:input-baselines-absolute}
\endgroup
\small\setlength{\tabcolsep}{5pt}
\begin{tabular}{llrrr}
\toprule
Dataset & Features & $D$ & Common MAE & Rare MAE \\
\midrule
\multicolumn{5}{c}{\textbf{Linear probing}} \\
\midrule
Superconductivity & Raw & 81 & $12.669$ & $25.03$ \\
Superconductivity & RFF & 64 & $13.577 \pm 0.134$ & $29.547 \pm 2.04$ \\
Superconductivity & Random plain & 64 & $13.698 \pm 0.301$ & $30.954 \pm 1.71$ \\
Superconductivity & Random residual & 64 & $13.154 \pm 0.12$ & $29.191 \pm 1.98$ \\
FD001 & Raw & 17 & $16.645$ & $17.847$ \\
FD001 & RFF & 64 & $13.468 \pm 0.31$ & $10.554 \pm 1.03$ \\
FD001 & Random plain & 64 & $13.627 \pm 0.134$ & $10.969 \pm 1.35$ \\
FD001 & Random residual & 64 & $14.187 \pm 0.437$ & $10.977 \pm 1.34$ \\
UCR001 & Raw & 64 & $7.9673$ & $8.5044$ \\
UCR001 & RFF & 64 & $17.871 \pm 1.27$ & $78.329 \pm 11.5$ \\
UCR001 & Random plain & 64 & $22.816 \pm 1.21$ & $88.357 \pm 31.8$ \\
UCR001 & Random residual & 64 & $18.373 \pm 1.01$ & $52.338 \pm 15.8$ \\
UCR150 & Raw & 64 & $0.0067779$ & $0.0021053$ \\
UCR150 & RFF & 64 & $0.0096894 \pm 0.000577$ & $0.0044254 \pm 0.00174$ \\
UCR150 & Random plain & 64 & $0.010621 \pm 0.000857$ & $0.0047667 \pm 0.000962$ \\
UCR150 & Random residual & 64 & $0.009724 \pm 0.000571$ & $0.0037346 \pm 0.000861$ \\
\midrule
\multicolumn{5}{c}{\textbf{LightGBM probing}} \\
\midrule
Superconductivity & Raw & 81 & $7.2086$ & $13.604$ \\
Superconductivity & RFF & 64 & $8.3187 \pm 0.0588$ & $16.878 \pm 1.12$ \\
Superconductivity & Random plain & 64 & $8.4319 \pm 0.136$ & $17.328 \pm 0.734$ \\
Superconductivity & Random residual & 64 & $8.1706 \pm 0.0861$ & $16.408 \pm 0.403$ \\
FD001 & Raw & 17 & $11.613$ & $7.6019$ \\
FD001 & RFF & 64 & $11.955 \pm 0.209$ & $7.3486 \pm 0.319$ \\
FD001 & Random plain & 64 & $12.143 \pm 0.131$ & $7.77 \pm 0.535$ \\
FD001 & Random residual & 64 & $11.859 \pm 0.109$ & $7.7313 \pm 0.471$ \\
UCR001 & Raw & 64 & $9.8718$ & $33.335$ \\
UCR001 & RFF & 64 & $19.477 \pm 0.82$ & $96.094 \pm 40$ \\
UCR001 & Random plain & 64 & $22.972 \pm 1.18$ & $154.22 \pm 28.9$ \\
UCR001 & Random residual & 64 & $20.092 \pm 0.513$ & $114.23 \pm 22.2$ \\
UCR150 & Raw & 64 & $0.0056034$ & $0.0035291$ \\
UCR150 & RFF & 64 & $0.0092098 \pm 0.000255$ & $0.0067452 \pm 0.000678$ \\
UCR150 & Random plain & 64 & $0.0098728 \pm 0.000252$ & $0.0070597 \pm 0.00186$ \\
UCR150 & Random residual & 64 & $0.0089674 \pm 0.000129$ & $0.0059854 \pm 0.000397$ \\
\bottomrule
\end{tabular}
\end{table}

\FloatBarrier
\subsection{Sensitivity to downstream probe choice}
\label{sec:probing-mechanisms}
\label{sec:probes}
\begin{figure}[t]
\centering
\includegraphics[width=0.8\linewidth]{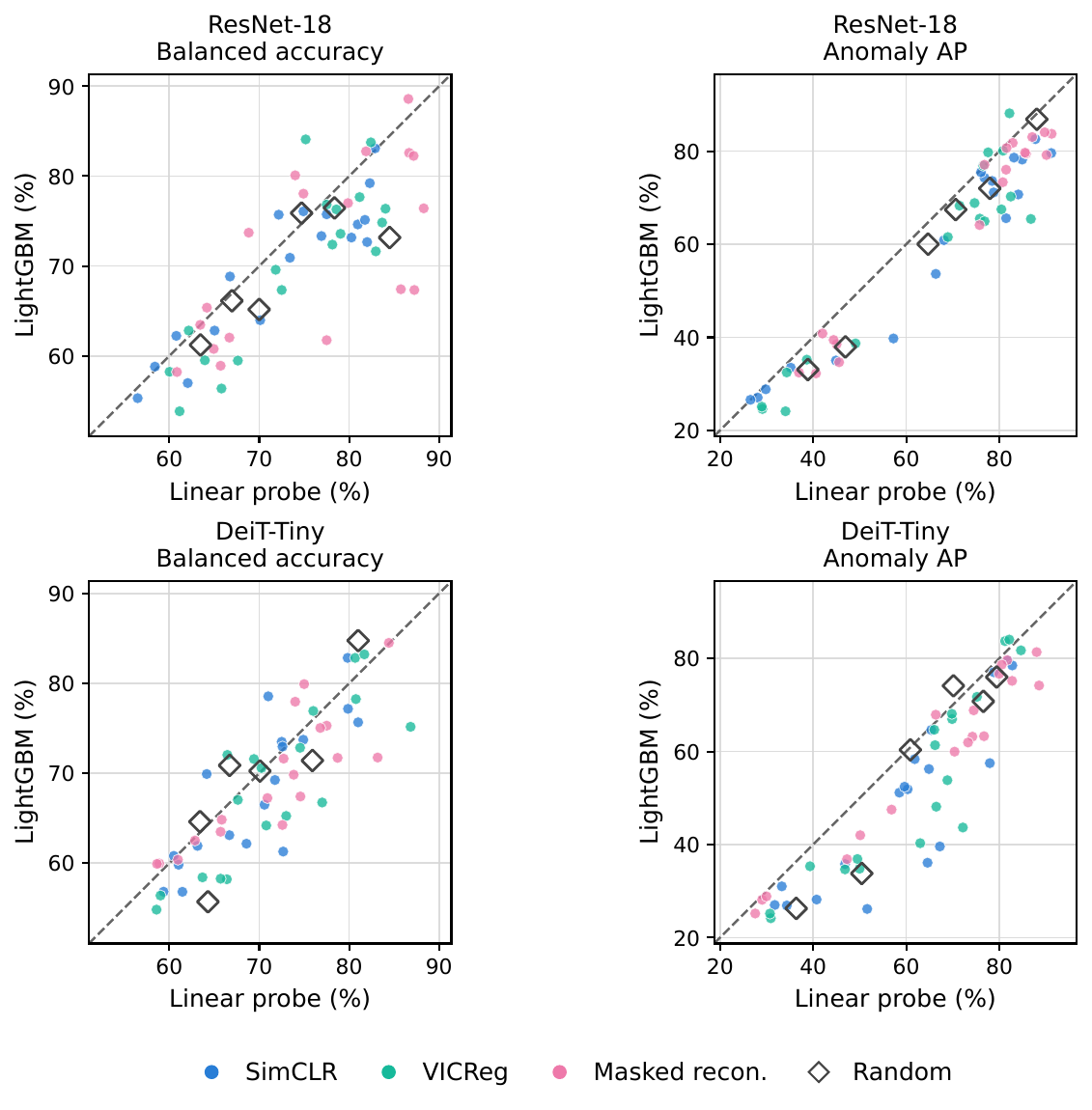}
\caption{Comparison of linear and LightGBM probes on VisA.
Rows separate backbones; columns show balanced accuracy and anomaly AP.
Colored circles represent final SSL checkpoints, and hollow diamonds
represent random encoders. Each point averages three paired seeds.
Points above the diagonal favor LightGBM, those below favor
linear probing.}

\label{fig:probe-diagonal-vision}
\end{figure}

Figure~\ref{fig:probe-diagonal-vision}
compares linear and LightGBM probes on matched random and final SSL representations. 
The diagonal indicates equal performance. 
The comparisons reveal how closely the probes agree and where their performance differs. 
Linear probes generally perform better on the evaluated vision tasks.

\FloatBarrier
\section{Additional skip-connection results}
\label{app:skip-absolute}
\begin{figure}[t]
\centering
\includegraphics[width=\linewidth]{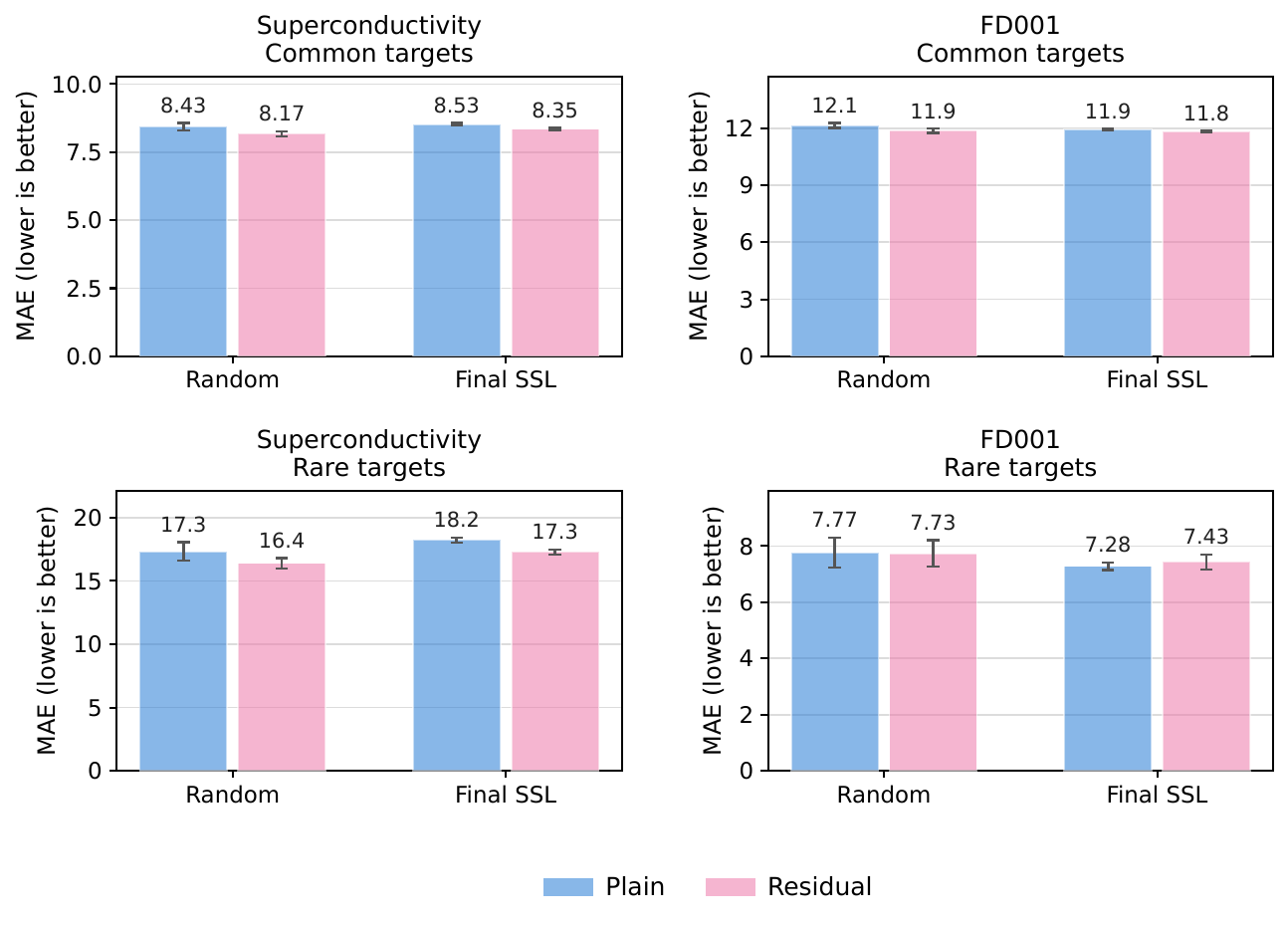}
\caption{Absolute LightGBM test MAE for plain and residual encoders on Superconductivity and FD001, before and after SSL. Bars show mean $\pm1$ sample SD across five seeds, averaging six SSL recipes within each seed and counting shared random baselines once. Lower is better.}
\label{fig:skip-absolute-tabular}
\end{figure}

Table~\ref{tab:skip-absolute} compares residual and plain encoders directly, while Table~\ref{tab:skip-random-counts-expanded} compares each architecture against its own random baseline. A stronger residual baseline can lead to smaller SSL gains without implying worse absolute performance. Figure~\ref{fig:skip-absolute-tabular} complements the time-series results in the main paper.

\begin{table}[t]
\centering
\caption{Relative MAE reduction of residual versus plain encoders
at random initialization and epoch 100, computed as
$100(1-\mathrm{MAE}_{\mathrm{residual}}/\mathrm{MAE}_{\mathrm{plain}})$.
Positive values favor residual encoders.
Results show mean $\pm$ SD across five paired seeds, averaging
six SSL recipes per seed.}

\label{tab:skip-absolute}
\small\setlength{\tabcolsep}{4pt}
\resizebox{0.8\linewidth}{!}{%
\begin{tabular}{lrrrr}
\toprule
Dataset & Common: random & Common: final & Rare: random & Rare: final \\
\midrule
\multicolumn{5}{c}{\textbf{LightGBM}} \\
\midrule
Superconductivity & $+3.08 \pm 1.67$ & $+1.95 \pm 0.74$ & $+5.16 \pm 5.02$ & $+4.74 \pm 1.49$ \\
FD001 & $+2.33 \pm 1.28$ & $+0.93 \pm 0.41$ & $+0.40 \pm 3.64$ & $-2.28 \pm 3.81$ \\
UCR001 & $+12.33 \pm 5.35$ & $+9.10 \pm 2.63$ & $+24.77 \pm 15.75$ & $+0.76 \pm 30.82$ \\
UCR150 & $+9.13 \pm 2.08$ & $+6.40 \pm 0.61$ & $+9.49 \pm 27.61$ & $+19.62 \pm 1.71$ \\
\bottomrule
\end{tabular}
}
\end{table}

\begin{table}[t]
\centering
\begingroup
\let\normalsize\small
\caption{Frequency of random encoder features outperforming final SSL, comparing plain and residual encoders. Cells are $n/N$ settings with mean paired SSL gain below $-1\%$ relative MAE reduction, after averaging five seeds within each dataset--objective--augmentation setting. Final is epoch 100; each architecture uses its own random baseline. Both target blocks report regression MAE: common targets on the left and rare targets on the right, not classification F1 or anomaly-detection AUC. Only LightGBM is reported. Counts are descriptive, and lower counts indicate fewer losses to random, not direct residual-versus-plain wins. Each dataset has six settings (three SSL objectives and two augmentations); all-dataset rows combine 24 settings. UCR200 is excluded.
Light blue marks cells with at least one random win.}
\label{tab:skip-random-counts-expanded}
\endgroup
\small\setlength{\tabcolsep}{4pt}
\resizebox{0.80\linewidth}{!}{%
\begin{tabular}{lrrrr}
\toprule
 & \multicolumn{2}{c}{Normal/common targets} & \multicolumn{2}{c}{Anomaly/rare targets} \\
\cmidrule(lr){2-3}\cmidrule(lr){4-5}
Dataset & Plain & Residual & Plain & Residual \\
\midrule
\multicolumn{5}{c}{\textbf{LightGBM}} \\
\midrule
Superconductivity & \cellcolor{randomLossHighlight} 4/6 & \cellcolor{randomLossHighlight} 4/6 & \cellcolor{randomLossHighlight} 4/6 & \cellcolor{randomLossHighlight} 5/6 \\
FD001 & \cellcolor{randomLossHighlight} 1/6 & \cellcolor{randomLossHighlight} 2/6 & 0/6 & \cellcolor{randomLossHighlight} 1/6 \\
UCR001 & \cellcolor{randomLossHighlight} 4/6 & \cellcolor{randomLossHighlight} 5/6 & \cellcolor{randomLossHighlight} 1/6 & \cellcolor{randomLossHighlight} 4/6 \\
UCR150 & \cellcolor{randomLossHighlight} 4/6 & \cellcolor{randomLossHighlight} 4/6 & \cellcolor{randomLossHighlight} 5/6 & \cellcolor{randomLossHighlight} 4/6 \\
All datasets & \cellcolor{randomLossHighlight} 13/24 & \cellcolor{randomLossHighlight} 15/24 & \cellcolor{randomLossHighlight} 10/24 & \cellcolor{randomLossHighlight} 14/24 \\
\bottomrule
\end{tabular}
}
\end{table}

\FloatBarrier
\section{Training dynamics and checkpoint selection}
The following trajectories are retrospectively selected examples illustrating the relationship between downstream performance and checkpoint-selection proxies. They are not representative estimates across all runs.

\begin{figure}[t]
\centering
\includegraphics[width=\linewidth]{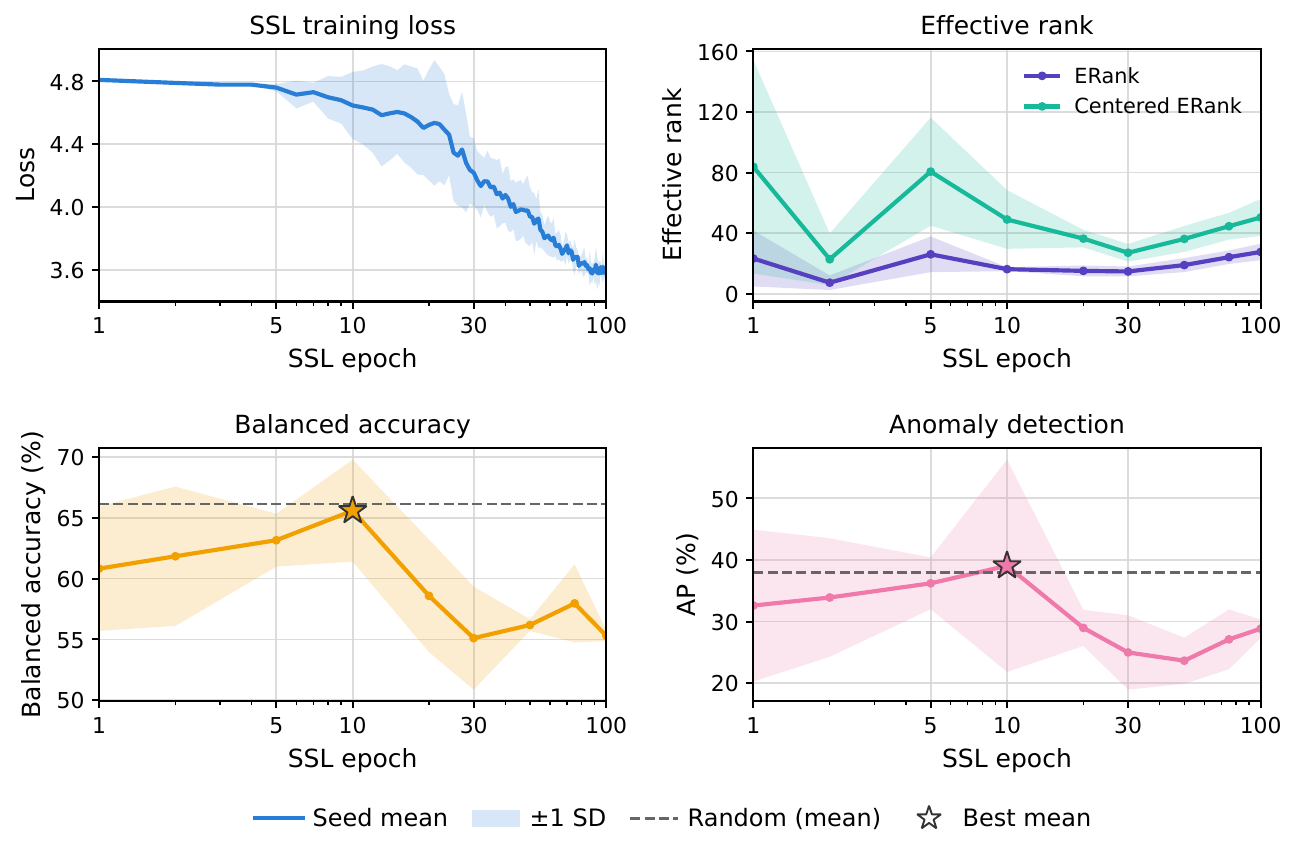}
\caption{Training dynamics on VisA capsules with ResNet-18, SimCLR, CutPaste, and LightGBM probing. Dashed lines indicate mean random-feature performance; stars mark best observed values.}
\label{fig:vision-dynamics}
\end{figure}

\begin{figure}[t]
\centering
\includegraphics[width=\linewidth]{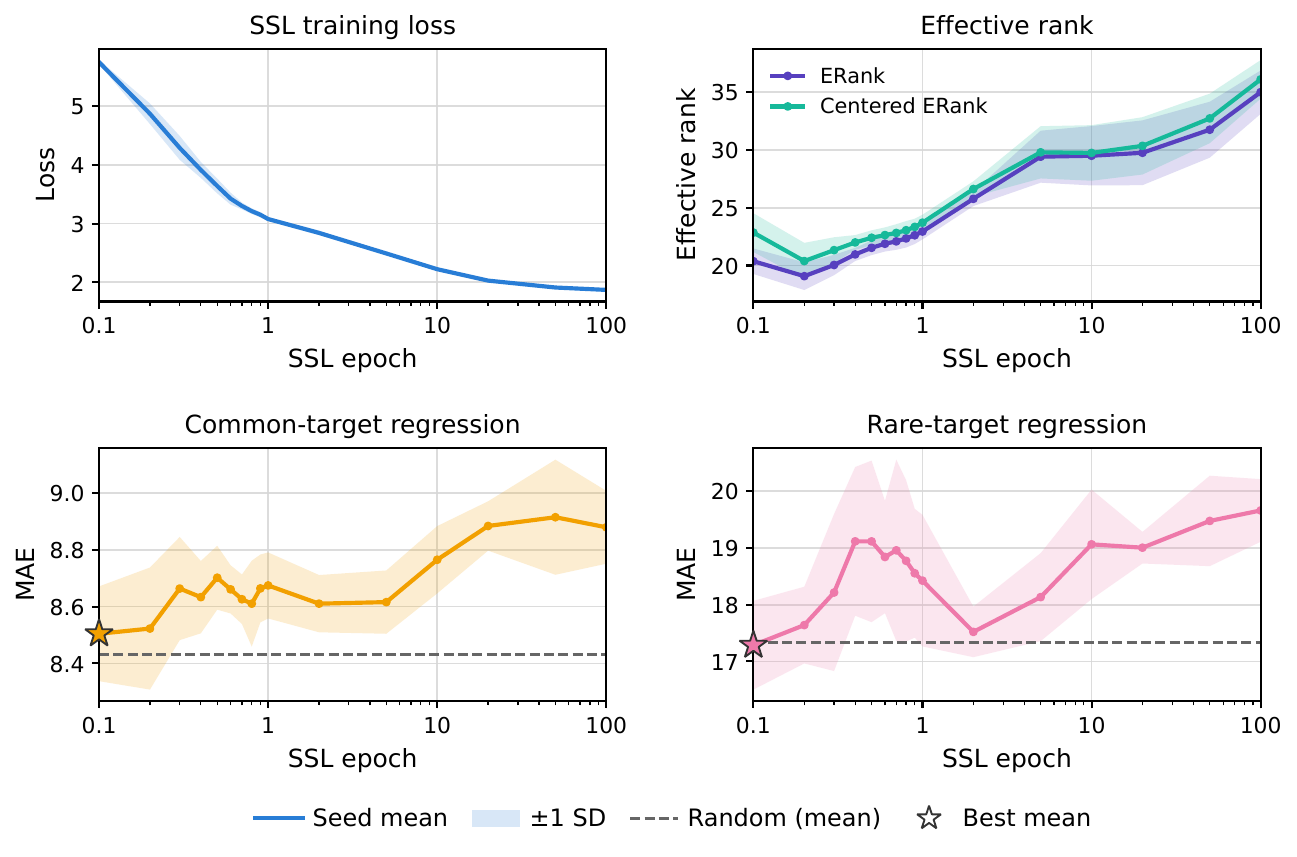}
\caption{Training dynamics on Superconductivity with SimCLR, Gaussian-noise augmentation, and LightGBM probing. Dashed lines and stars follow Figure~\ref{fig:vision-dynamics}.}
\label{fig:tabular-dynamics}
\end{figure}

\begin{figure}[t]
\centering
\includegraphics[width=\linewidth]{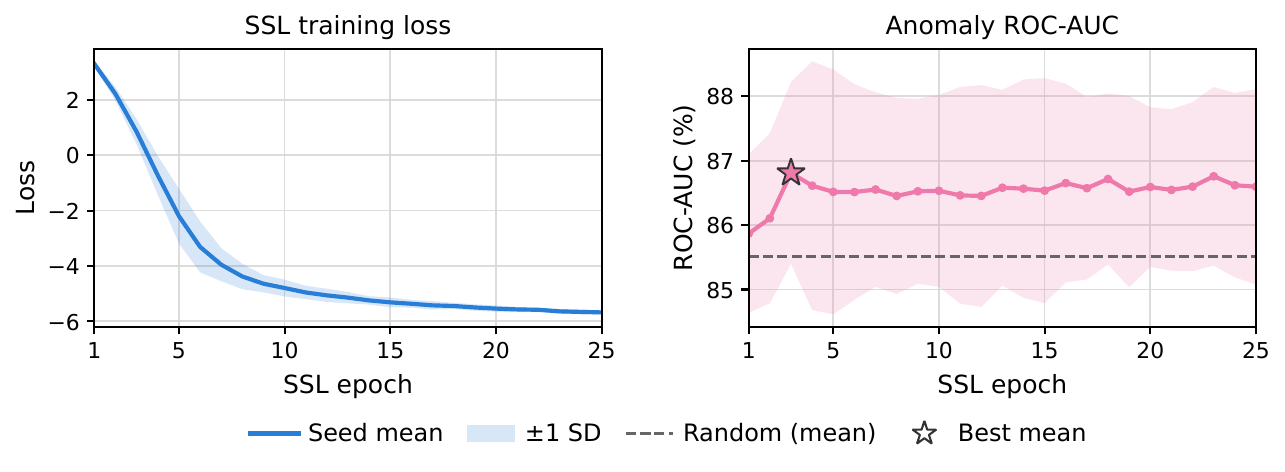}
\caption{Training dynamics on Taobao with SimCLR and LightGBM probing. The dashed line indicates mean random-feature performance; the star marks the best observed value.}
\label{fig:sequential-dynamics}
\end{figure}

\FloatBarrier
\section{Additional synthetic experiments}
\subsection{Linear recovery of suppressed coordinates}
\label{sec:coordinate-recovery}
We examine whether skip connections preserve access to the first distractor in the synthetic construction of Section~\ref{sec:synthetic-construction}. The six-dimensional input contains a ten-cluster signal and two independently sampled 16-code distractors. SSL views redraw each distractor independently with probability $0.5$. SimCLR and VICReg train on 6,000 normal points for 200 epochs with five paired seeds. We compare four-layer, width-64 GELU encoders with and without identity skips on hidden layers 2--4. At each checkpoint, a new Ridge probe predicts the two raw distractor coordinates from frozen features, using 1,500 normal points for training and 1,500 independent normal points for evaluation.

\begin{figure}[t]
\centering
\includegraphics[width=\linewidth]{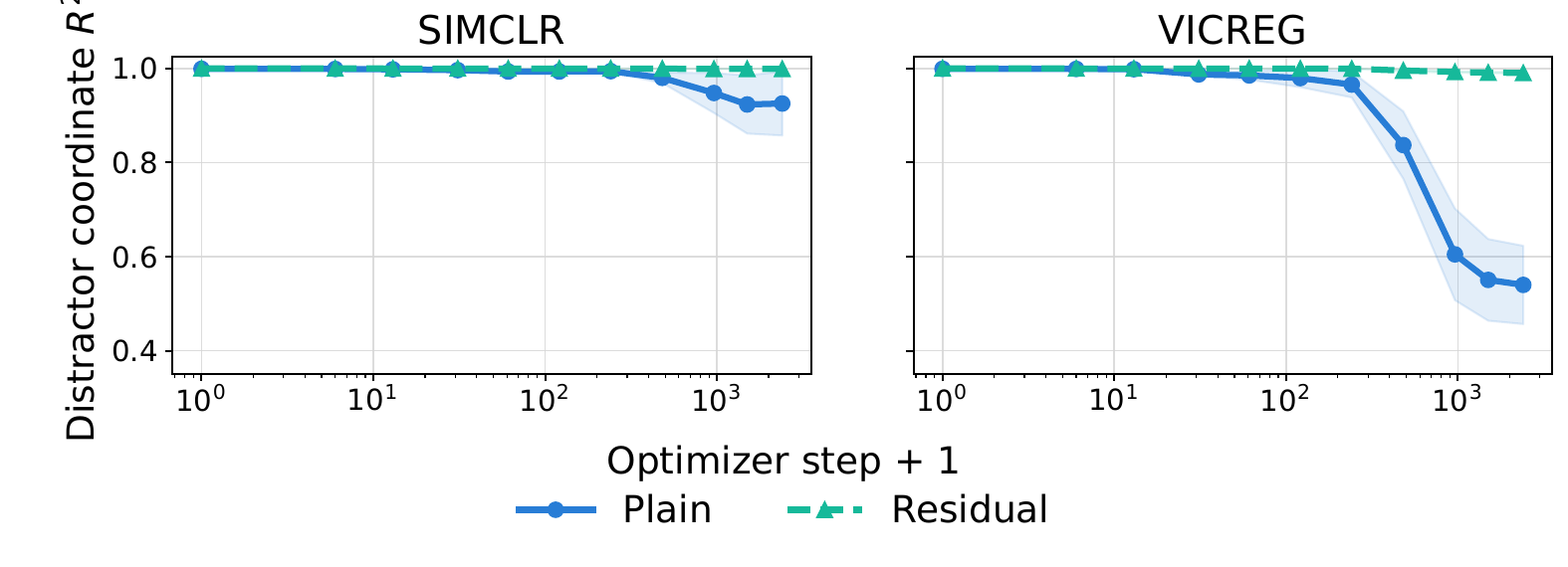}
\caption{Linear recovery of the first distractor's two coordinates
from frozen SSL representations throughout training.
Blue and green denote plain and residual encoders, respectively.
Points and shading show mean $\pm$ SD across five paired seeds.
Epoch zero corresponds to random initialization.
A Ridge probe is fitted at each checkpoint.}

\label{fig:synthetic-skip-recovery}
\end{figure}

Figure~\ref{fig:synthetic-skip-recovery} shows that residual features retain high linear recoverability. Final $R^2$ is $0.999$ versus $0.925$ for residual and plain SimCLR, and $0.991$ versus $0.540$ for VICReg. These results suggest that identity paths can preserve access to input factors the SSL view rule encourages the encoder to ignore. They measure linear coordinate recovery, not anomaly detection.

\FloatBarrier
\end{document}